%% file: main_arxiv.tex
\documentclass[10pt,twocolumn,letterpaper]{article}

\usepackage[pagenumbers]{cvpr}

\input{preamble}
\newcommand{\cvprtablelayout}{}
\renewcommand{\submissiontablebox}[1]{\adjustbox{max width=\columnwidth}{#1}}

\usepackage{bm}
\usepackage{placeins}
\usepackage[skins]{tcolorbox}
\newtcolorbox{findingbox}{%
    enhanced, colback=black!4, colframe=black, boxrule=0.6pt,
    arc=7pt, boxsep=0pt, left=8pt, right=8pt, top=5pt, bottom=5pt,
    before skip=8pt, after skip=8pt,
    shadow={2pt}{-2pt}{0pt}{black!12}}
\newdimen\labelindent\labelindent=0pt
\graphicspath{{arxiv/figures/}{./}}

\definecolor{cvprblue}{rgb}{0.21,0.49,0.74}
\usepackage[pagebackref,breaklinks,colorlinks,allcolors=cvprblue]{hyperref}

\def\confName{CVPR}
\def\confYear{2027}

\title{JoLI: Boosting Driving World Models with LiDAR Supervision}

\author{%
  Stéphane Eilles-Chan Way$^{1,2}$ \quad Nicolas Sereyjol-Garros$^{1,3}$ \quad Renaud Marlet$^{1,3}$\\
  Nermin Samet$^{1,\ddagger}$ \quad Victor Besnier$^{1,\ddagger}$\\[3pt]
  {\small $^{1}$ Valeo.ai, Paris, France}\\
  {\small $^{2}$ École Polytechnique, Institut Polytechnique de Paris, France}\\
  {\small $^{3}$ LIGM, CNRS, Univ Gustave Eiffel, ENPC, Institut Polytechnique de Paris, France}%
}

\begin{document}
\addtocontents{toc}{\protect\setcounter{tocdepth}{-1}}
\maketitle
\begingroup
  \renewcommand{\thefootnote}{\ensuremath{\ddagger}}
  \footnotetext{Equal contribution for senior authorship.}
\endgroup
\suppressfloats[t] %

\AddToHookNext{env/abstract/end}{\unskip\hphantom{.}\space Code is available at \url{https://github.com/stephecw/JoLI}.}
\input{arxiv/0_abstract}

\begin{figure}[t]
  \centering
  \includegraphics[width=0.98\linewidth]{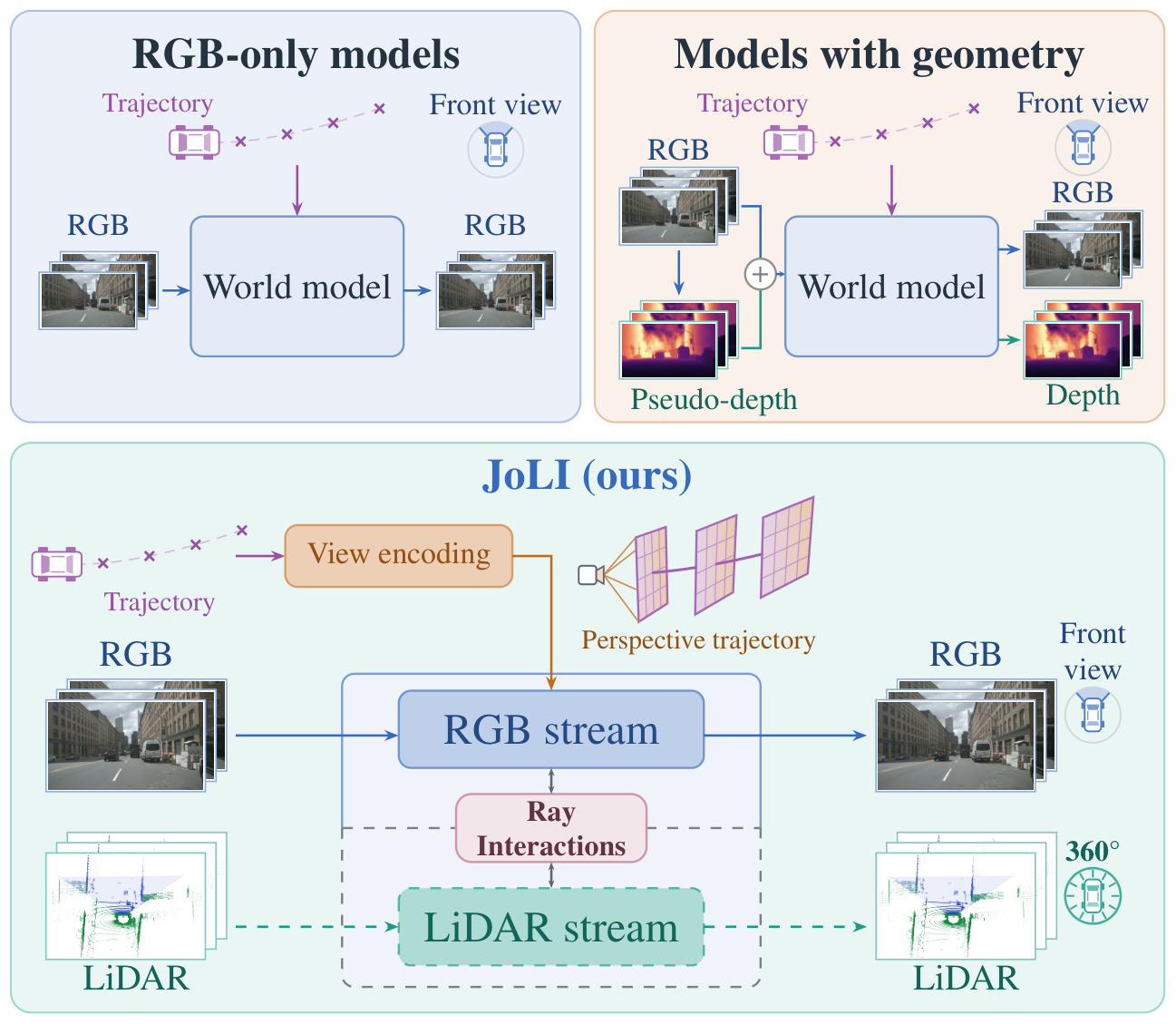}
  \caption{\textbf{Geometry-aware video world models.}
  Existing models generate RGB videos alone or with front-view pseudo-depth supervision while JoLI uses 360° LiDAR geometry to improve video generation via joint RGB-LiDAR modeling, perspective-aligned trajectory conditioning, and ray-based cross-modal interactions.
  \stephane{The dashed LiDAR stream is optional at inference.}
  }
  \label{fig:teaser}
  \vspace{-2mm}
\end{figure}

\input{arxiv/1_intro}

\input{arxiv/2_rw}

\input{arxiv/3_method}

\input{arxiv/4_experiments}

\input{arxiv/5_conclusion}

\section*{LLM Usage Statement}
We used generative AI tools (Claude and ChatGPT) to implement and debug code, including training and evaluation scripts; to edit parts of the paper for readability; and to create and edit figures.
The authors reviewed all AI-assisted work and take responsibility for the content of this paper.

{\small
\bibliographystyle{ieeenat_fullname}
\bibliography{refs}
}

\clearpage
\appendix
\maketitlesupplementary
\input{arxiv/6_supplementary}

\end{document}

%% file: preamble.tex
\AtEndPreamble{%
  \crefname{figure}{Fig.}{Figs.}%
  \Crefname{figure}{Fig.}{Figs.}%
  \crefname{table}{Tab.}{Tabs.}%
  \Crefname{table}{Tab.}{Tabs.}%
  \crefname{supplement}{Supp.}{Supp.}%
  \Crefname{supplement}{Supp.}{Supp.}%
}

\usepackage{graphicx}
\usepackage{booktabs}
\usepackage{threeparttable}
\usepackage{xspace}
\usepackage[dvipsnames]{xcolor}
\usepackage{comment}
\usepackage{adjustbox}
\providecommand{\submissiontablebox}[1]{#1}
\usepackage{array}
\usepackage{makecell}
\usepackage{pifont}
\usepackage{multirow}
\usepackage{flushend}
\usepackage{colortbl}
\let\labelindent\relax
\usepackage{enumitem}
\usepackage{pgf}
\usepackage{pgfplots}
\pgfplotsset{compat=1.18}
\usepackage{import}
\usepackage{subcaption}
\usepackage{comment}
\usepackage[normalem]{ulem}
\usepackage{sidecap}
\usepackage{siunitx}

\usepackage{xcolor}
\usepackage{tabularray}
\UseTblrLibrary{booktabs}

\usepackage{etoolbox}
\robustify\bfseries
\newcommand{\tblunder}[1]{\underline{\tablenum{#1}}}
\makeatletter
\newcommand\myparagraph{\@startsection{paragraph}{4}{\z@}%
    {-6\p@ \@plus -3\p@ \@minus -3\p@}%
    {-0.5em \@plus -0.22em \@minus -0.1em}%
    {\normalfont\normalsize\itshape}}
\makeatother

\definecolor{myblue}{rgb}{0.19, 0.55, 0.91}
\definecolor{myred}{rgb}{0.82, 0.1, 0.26}
\definecolor{MyGreen}{RGB}{0, 104, 55} 
\definecolor{MyRed}{RGB}{248, 3, 7} 
\definecolor{MyYellow}{RGB}{180, 180, 0} 
\newcommand{\cmark}{{\textcolor{MyGreen}{\ding{51}}}}%
\newcommand{\xmark}{{\textcolor{MyRed}{\ding{55}}}}%
\newcommand\oursname{JoLI}
\newcommand\ours{\oursname\xspace}
\newbool{showcolors}
\booltrue{showcolors} 
\ifbool{showcolors}{
    \newcommand{\nermin}[1]{\textcolor{black}{#1}}
    
    \newcommand{\stephane}[1]{\textcolor{black}{#1}}

    \newcommand{\supp}[1]{\textcolor{black}{#1}}
}{
\newcommand{\nermin}[1]{\textcolor{black}{#1}}

\newcommand{\stephane}[1]{\textcolor{black}{#1}}

}
\newcommand\na{\mbox{\scriptsize\color{gray} n/a}}
\def\oursltx{\oursname\textsubscript{LTX}\xspace}
\def\ourswan{\oursname\textsubscript{WAN}\xspace}
\def\ourspai{\oursname\textsuperscript{PAI}\xspace}
\def\oursmw{\oursname\textsuperscript{MV}\xspace}
\newcommand\gobblezs[1]{}

\makeatletter
\renewcommand{\myparagraph}{%
  \@startsection{paragraph}{4}%
  {\z@}{1.0ex \@plus 0.5ex \@minus 0.2ex}{-1em}%
  {\normalfont\normalsize\bfseries}%
}
\makeatother



%% file: arxiv/0_abstract.tex
\begin{abstract}
Driving world models have made significant progress in generating realistic future frames conditioned on ego vehicle actions. Effective %
approaches rely on image-derived geometric supervision, however, overlook accurate $360^\circ$ LiDAR measurements available in many autonomous driving settings. %
We introduce \ours, to the best of our knowledge, the first open driving world model that jointly generates RGB videos and LiDAR range images. Our dual-stream architecture uses ray-based cross-modal attention to leverage LiDAR measurements for improved video generation, without requiring LiDAR observations at inference. We further propose trajectory-aligned AdaLN with raxel-based conditioning for spatially explicit motion guidance and a ray-local coordinate system for cross-modal geometric alignment. Extensive experiments show %
state-of-the-art video quality and trajectory adherence 
on nuScenes, achieving an FVD of 59 and reducing mean ADE by 43\% compared with the strongest competing baseline. Our method also demonstrates strong zero-shot generalization across driving datasets, and competitive LiDAR generation\rlap.%
\end{abstract}

%% file: arxiv/1_intro.tex
\section{Introduction}
\label{sec:intro}

Driving world models predict future observations given past frames and planned ego-vehicle actions \cite{Hassan_2025_CVPR,NEURIPS2024_a6a066fb}. Unlike general video generation models, they aim to generate future scenes that are consistent with the specified actions and the underlying scene geometry. This makes them useful for several driving-oriented tasks, including driving policy evaluation \cite{NEURIPS2025_f502981c,yan2026causaldriverealtimecausalworld}, synthetic data generation for both expert and non-expert behaviors \cite{Wang_2024_CVPR,NEURIPS2025_f502981c}, representation learning for downstream tasks \cite{bartoccioni2025vavimvavamautonomousdriving}, and motion planning \cite{Wang_2024_CVPR,Xia_2026_CVPR}. 

In recent years, driving world models have made significant progress in generating realistic videos with control over ego-vehicle motion. 
Much of this progress builds on general-purpose video generation models trained on large-scale video datasets \cite{blattmann2023stablevideodiffusionscaling,hacohen2024ltxvideorealtimevideolatent,wan2025wanopenadvancedlargescale}. Driving world models adapt these pretrained models by fine-tuning them on driving videos \cite{NEURIPS2024_a6a066fb,Hassan_2025_CVPR,Rahimi_2026_CVPR}.
Incorporating explicit geometric
information has gained attention more recently. Some methods jointly predict RGB frames and pseudo-depth maps \cite{Hassan_2025_CVPR,DBLP:conf/icra/LiangZZTFLZDTB26}. Others align intermediate video features with those of a frozen 3D encoder \cite{ICLR2026_c196239c}. These approaches introduce a geometric inductive bias that encourages models to understand physical space rather than just visual patterns.

Despite this progress, two important limitations remain. Geometric supervision remains camera-derived, often restricted to the front view, and relies mainly on pretrained models’ pseudo-labels or features. They thus %
lack direct geometric supervision for areas %
outside the camera field of view and suffer from noisy geometric pseudo-annotations. %
This becomes particularly important during turns and overtaking, 
when a previously seen area re-enters the camera view.
Yet, %
many %
driving systems are equipped with LiDAR sensors that provide ground-truth 360-degree geometric coverage. This is %
reflected in widely used driving datasets, which contain synchronized camera and LiDAR observations~\cite{Caesar_2020_CVPR,Sun_2020_CVPR}. 

To address these limitations, we propose \ours \stephane{(stands for \underline{Jo}int \underline{L}iDAR-\underline{I}mages)}, a two-stream, action-conditioned driving world model that jointly generates RGB videos and LiDAR range images (\cref{fig:teaser}). To the best of our knowledge, this is the first open\begingroup\renewcommand{\thefootnote}{\arabic{footnote}}\footnote[1]{\stephane{Our method \ours builds on openly available components and datasets. Code and model weights will be released upon acceptance.}}\endgroup{} driving world model to jointly generate both modalities conditioned on future ego-vehicle actions, without requiring future scene layouts. Our model exchanges information between the two streams with cross-modal attention. %
Accurate %
geometric information from LiDAR  then improves RGB generation, including in regions outside %
the front camera's field of view. As a result, our model generates high-quality videos with improved adherence to the specified trajectories. %
We observe %
significant improvements in challenging turning and counterfactual scenarios (see \cref{tab:lidar} and \cref{tab:ade-comparison}).

Jointly generating these modalities, however, introduces new challenges. Unlike image-derived depth maps, LiDAR range images cover a wider field of view and follow a different sampling pattern. Their measurements do not correspond directly to RGB pixels, making it difficult to share geometric information between the two streams. Besides, %
effective trajectory conditioning requires more than a global description of ego-vehicle motion and uniform token conditioning. %
We tackle both challenges through ray-based representations. Specifically, we use raxel maps \cite{pmlr-v306-jang26f} to describe the future viewing geometry at each pixel. Each raxel is a 3D %
vector obtained by adding the camera center to its viewing direction. This provides spatially explicit motion guidance at every future frame. To enable information exchange across modalities, we further design a new ray-local coordinate system inspired by UCPE \cite{Zhang_2026_CVPR}. 
It provides a consistent encoding of viewing directions across RGB and LiDAR, without relying on camera-specific coordinate axes.

Our contributions are as follows:
\begin{itemize} 
\item We introduce \ours, a driving world model that jointly generates RGB videos and LiDAR range images through a dual-stream architecture with cross-modal %
exchange. Leveraging LiDAR geometry improves visual quality by 13\% and reduces trajectory adherence error by 31\%, compared with an RGB-only baseline, while not requiring observed LiDAR at inference. Substantial benefits persist even when the LiDAR stream is removed for generation.
\item We propose a spatially explicit trajectory conditioning mechanism with VAE-encoded raxel maps to modulate video tokens through our trajectory-aligned AdaLN. Preserving spatial and temporal alignment between trajectory information and video tokens improves trajectory adherence compared to usual global waypoint conditioning.
\item We propose a ray-local coordinate system that provides a consistent representation of RGB and LiDAR viewing directions, enabling information exchange across modalities with different fields of view and spatial layouts.
\end{itemize}

We extensively evaluate \ours on nuScenes \cite{Caesar_2020_CVPR}, OpenDV \cite{Yang_2024_CVPR}, and WOD \cite{Sun_2020_CVPR} through ablations and state-of-the-art (SOTA) comparisons.
Compared with SOTA driving world models, \ours reduces ADE by 43\% on nuScenes and 22\% on WOD, and FVD by 34\% on nuScenes.
Training on large-scale PhysicalAI~\cite{nvidia2025physicalaiav} demonstrates strong zero-shot generalization across all three datasets.
We also evaluate the generated LiDAR quality on nuScenes, achieving competitive performance against dedicated LiDAR world models.
Finally, we extend \ours to six-camera generation, outperforming existing multi-view world models in FVD.

%% file: arxiv/2_rw.tex
\section{Related Work}

\myparagraph{Video foundation diffusion models.}
\label{sec:related:video}
Video foundation models learn appearance and motion from large collections
of images and videos, performing generation in the latent space of a learned
autoencoder \cite{blattmann2023stablevideodiffusionscaling,polyak2025moviegencastmedia,hacohen2024ltxvideorealtimevideolatent,wan2025wanopenadvancedlargescale}. These models provide visual and motion priors that can be
transferred to driving through fine-tuning. Their general video training,
however, does not directly enforce adherence to a metric ego trajectory, or
consistency with measured geometry. 

\myparagraph{Driving world models.}
\label{sec:related:dwm}
Some driving world models predict future camera observations
conditioned on ego motion such as Vista~\cite{NEURIPS2024_a6a066fb}, Drive-WM~\cite{Wang_2024_CVPR}, MAD~\cite{Rahimi_2026_CVPR}, Epona~\cite{Zhang_2025_ICCV} and CausalDrive~\cite{yan2026causaldriverealtimecausalworld}.
They %
differ in how they represent motion and generate future frames,
but do not explicitly predict the scene's 3D geometry
alongside %
visual appearance.

Geometry can support video prediction through learned features or explicit
scene representations. As a complementary training approach,
Geometry Forcing~\cite{ICLR2026_c196239c} aligns video
diffusion features with those of VGGT~\cite{Wang_2025_CVPR}.
GEM~\cite{Hassan_2025_CVPR} and
UniFuture~\cite{DBLP:conf/icra/LiangZZTFLZDTB26} predict RGB and
camera-aligned depth, using video-derived pseudo-labels.
Other methods leverage richer scene representations,
such as occupancy volumes
\cite{DBLP:conf/eccv/LuHYZZ24,Yang_2026_CVPR},
RGB-D keyframes
\cite{chen2025autoscapegeometryconsistentlonghorizonscene},
or structured scene attributes
\cite{Wu_2025_CVPR}, sometimes requiring additional scene information at inference.
In contrast, we generate RGB video and LiDAR, leveraging measured 360° geometry during training while requiring only an initial RGB frame and an ego trajectory at inference.

LiDAR-specific world models, e.g., U4D~\cite{Xu_2026_CVPR} and GEM \cite{Wu_2026_CVPR}, focus on generating realistic and temporally consistent LiDAR sequences. In contrast, our primary goal is to improve RGB video world modeling by leveraging LiDAR as extra %
supervision through joint RGB–LiDAR generation.

A related line of work synthesizes
driving observations conditioned on explicit scene descriptions, including future agent layouts and road maps. MagicDrive-V2 \cite{Gao_2025_ICCV} and InfiniCube \cite{Lu_2025_ICCV} generate driving videos under such conditions, while UniScene \cite{Li_2025_CVPR}, Genesis \cite{NEURIPS2025_571082ea} and UniDriveDreamer \cite{DBLP:conf/eccv/ZhaoWWZYHZJXWYZW26} extend scene-conditioned synthesis to both RGB and LiDAR. Unlike our setting, they %
rely on richer scene-level conditioning, particularly information about future surrounding agents.

\myparagraph{Trajectory conditioning.}
\label{sec:related:traj}
\stephane{For driving,} GEM~\cite{Hassan_2025_CVPR} encodes ego waypoints
as a global condition.
\stephane{In general video generation,} CameraCtrl~\cite{ICLR2025_f98fd73d} represents
camera motion through dense per-pixel Pl\"ucker ray maps\stephane{, while}
Rays as Pixels~\cite{pmlr-v306-jang26f} introduces
three-channel \emph{raxel} maps that encode ray origins and directions and
can be compressed with the pretrained video VAE and modeled jointly with video.
Complementary approaches encode camera geometry directly within attention through relative transformations such as GTA~\cite{ICLR2024_20e6b4dd},
PRoPE~\cite{NEURIPS2025_17a70750},
and UCPE~\cite{Zhang_2026_CVPR}. Building on these works, we introduce trajectory-aligned AdaLN for spatially aligned motion conditioning and extend ray-local geometric attention to cross-modal RGB–LiDAR interactions.

%% file: arxiv/3_method.tex
\begin{figure*}[t]
  \centering
  \includegraphics[width=0.9\textwidth]{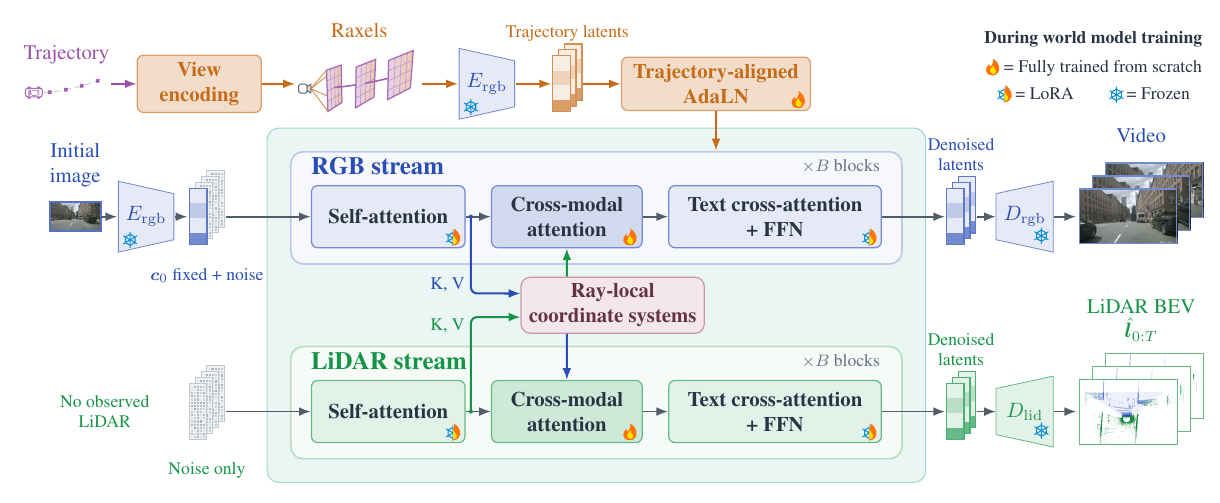}
  \vspace{-3mm}

  \caption{\textbf{Joint RGB-LiDAR generation at inference.}
Two LoRA-adapted streams of the same video backbone denoise RGB latents, conditioned on the initial-frame latent $\bm{c}_0$, and noisy LiDAR latents. Trajectory-aligned AdaLN injects the encoded raxel maps into the RGB stream, and cross-modal attention couples both streams using ray-local coordinate systems.}
  \vspace{-1mm}
\label{fig:joint_generation}
\end{figure*}

\section{Method}

\label{sec:method}

\subsection{Problem formulation}
\myparagraph{Driving world model.}
A world model predicts future environmental
states given past observations $\bm{w}_{\le t}$ and future actions $\bm{a}$:
$\bm{w}_{t+1:T} \sim p_{\bm{\theta}}\left(\cdot \mid \bm{w}_{\le t}, \bm{a}\right)$,
where $p_{\bm{\theta}}$ is a learned conditional distribution and $T$ the prediction horizon.
In autonomous driving, states typically correspond to sensor observations, such as camera images, and actions, to planned ego-vehicle motion.

\myparagraph{Joint RGB-LiDAR generation.}
Given an initial RGB frame $\bm{x}_0$ and a planned ego-vehicle trajectory $\bm{\tau}$, we jointly predict RGB frames and LiDAR scans as $(\bm{x}_{1:T}, \bm{l}_{0:T})\sim p_{\bm{\theta}}\left(\cdot \mid \bm{x}_0, \bm{\tau}\right)$, where $\bm{\tau}$ specifies future ego poses relative to the initial pose. We train on paired RGB-LiDAR sequences and require no observed LiDAR at inference. A caption of $\bm{x}_0$ conditions generation too but is omitted in the notation.

After converting LiDAR scans into range images, we use separate autoencoders to obtain compressed spatiotemporal latents: $\bm{z}_{\mathrm{rgb}} = E_{\mathrm{rgb}}(\bm{x}_{0:T})$ and $\bm{z}_{\mathrm{lid}} = E_{\mathrm{lid}}(\bm{l}_{0:T})$.

The causal RGB encoder provides an initial latent slice $\bm{c}_0 = E_{\mathrm{rgb}}(\bm{x}_0)$ that depends only on $\bm{x}_0$ and conditions joint sampling:
$(\hat{\bm{z}}_{\mathrm{rgb}}, \hat{\bm{z}}_{\mathrm{lid}})\sim p_{\bm{\theta}}\left(\cdot \mid \bm{c}_0, \bm{\tau}\right)$.
The respective decoders produce RGB frames and LiDAR range images: $\hat{\bm{x}}_{0:T} = D_{\mathrm{rgb}}(\hat{\bm{z}}_{\mathrm{rgb}})$ and $\hat{\bm{l}}_{0:T} = D_{\mathrm{lid}}(\hat{\bm{z}}_{\mathrm{lid}})$.

\subsection{Trajectory-aligned conditioning}
\label{sec:method:trajectory}

Driving world models typically encode future ego-vehicle trajectories into a single global conditioning vector and apply it uniformly across video tokens.
We instead represent the viewing geometry induced by ego motion at each spatial and temporal position, and introduce trajectory-aligned AdaLN to incorporate this information.

\myparagraph{Raxel representation.}
Following~\cite{pmlr-v306-jang26f} we build %
3-channel \emph{raxel} maps from the planned trajectory $\bm{\tau}$ and known camera intrinsics and extrinsics. At each future frame $t$, we compute the camera pose and define the raxel at pixel $p$ as $\bm{r}_{t,p} = \bm{o}_t + \bm{d}_{t,p}$, where $\bm{o}_t$ is the camera center and $\bm{d}_{t,p}$ the unit viewing direction, both expressed in the initial ego vehicle coordinate system. These maps encode motion-induced viewing geometry across space and time without requiring scene depth.
We encode the raxel maps with the frozen RGB VAE, $\bm{z}_{\mathrm{traj}} = E_{\mathrm{rgb}}(\bm{r}_{0:T})$.
They %
match the RGB video's spatial resolution and temporal length, yielding a shared spatiotemporal latent grid and direct trajectory-video token correspondence preserved during %
generation.

\myparagraph{Trajectory-aligned AdaLN.}
We propose \emph{trajectory-aligned adaptive layer normalization} (AdaLN), extending conventional AdaLN~\cite{Peebles_2023_ICCV} by modulating each RGB token using its corresponding trajectory token rather than sharing modulation parameters across tokens. At each transformer block, we compute:
{\small
\begin{equation*}
\begin{gathered}(\bm{\alpha}_i,\bm{\beta}_i,\bm{\gamma}_i)=f(\bm{z}_{\mathrm{traj},i}),\\
\begin{adjustbox}{max width=\columnwidth}
$\displaystyle
\bm{h}'_i=\bm{h}_i+\bm{\gamma}_i\odot
\mathcal{F}\!\left((1+\bm{\alpha}_i)\odot\operatorname{LN}(\bm{h}_i)+\bm{\beta}_i\right)
$
\end{adjustbox}
\end{gathered}
\label{eq:method}
\end{equation*}%
}%
where $\bm{h}_i$ and $\bm{h}'_i$ denote the RGB hidden token before and after the gated residual update; $\bm{\alpha}_i$ and $\bm{\beta}_i$ are channel-wise scale and bias; $\bm{\gamma}_i$ is the residual gate; $f$ is a learned, block-specific mapping; and $\mathcal{F}$ is an attention or feed-forward layer.
It %
provides spatially and temporally aligned motion guidance to each video token without extra %
cross-attention.
 
\subsection{Joint RGB-LiDAR generation}
\myparagraph{LiDAR representation.}
For joint RGB video and LiDAR scan generation, we represent each LiDAR sweep as a three-channel range image containing range, return intensity, and a mask indicating return presence. Rows index laser beams ordered by elevation, while columns discretize the $360^\circ$ azimuth. This regular grid preserves full-surround geometry and supports latent encoding.
\myparagraph{LiDAR latent encoding.}
Range images form regular grids with a periodic azimuth axis: the first and last columns represent adjacent viewing directions. Their intensity and validity channels also differ from RGB color channels. We therefore initialize a dedicated LiDAR VAE from the pretrained video RGB VAE and fine-tune its encoder and decoder on range-image sequences. Spatial convolutions use circular padding instead of zero padding along the azimuth axis to preserve continuity across the $0^\circ/360^\circ$ boundary.

\myparagraph{Dual-stream generation.}
We jointly model RGB and LiDAR with a dual-stream transformer (\cref{fig:joint_generation}), using separate LoRA~\cite{hu2022lora} adapters on the same pretrained video backbone to learn modality-specific representations. Bidirectional cross-modal attention lets each stream attend to the other's keys and values. Since differing spatial resolutions and viewing settings of modalities %
prevent direct token-wise alignment, we introduce a shared positional representation based on sensor rays to establish geometric correspondence.

\subsection{Ray-based cross-modal attention}
\label{sec:method:attention}

RGB and LiDAR represent the same scene through different viewing geometries, perspective images and panoramic range images, with no
direct pixel-wise correspondence. 
To enable geometrically consistent information exchange, we introduce a ray-based positional representation that encodes the relative viewing geometry of tokens across modalities.

\myparagraph{Ray-local coordinate system.}
We assign each RGB and LiDAR latent token $i$ a representative ray with origin $\bm{o}_i$ and unit viewing direction $\bm{d}_i$. Camera rays derive from calibration, while LiDAR rays use beam elevations, azimuths, and the sensor position supplied by conditioning. Using the conditioning trajectory, we construct all rays in the initial ego-vehicle coordinate system, providing a common reference independent of sensor resolution or field of view.

Inspired by UCPE~\cite{Zhang_2026_CVPR}, we propose a ray-local coordinate system assigning %
an orthonormal basis to each viewing ray. Unlike camera-dependent coordinate systems, %
we use a shared vertical reference $\bm{e}_0=(0,0,1)^\top$ to define the basis: 
{\small $\bm{e}_3^{(i)}{=}\bm{d}_i$, $\bm{e}_1^{(i)}{=}\frac{\bm{e}_0\times\bm{e}_3^{(i)}}{\|\bm{e}_0\times\bm{e}_3^{(i)}\|_2}$, $\bm{e}_2^{(i)}{=}\bm{e}_3^{(i)}\times\bm{e}_1^{(i)}$, %
$\bm{B}_i{=}[\bm{e}_1^{(i)}\;\bm{e}_2^{(i)}\;\bm{e}_3^{(i)}]$}.

This construction ensures that identical viewing directions receive the same basis orientation, regardless of the sensor. Together with the ray origin, the basis defines a transformation from the initial ego coordinate system to the ray-local frame: {\small $ \footnotesize   \bm{P}_i =
    \begin{bmatrix}
        \bm{B}_i^\top & -\bm{B}_i^\top\bm{o}_i\\[1pt]
        \bm{0}^\top & 1
    \end{bmatrix}
    \in \mathrm{SE}(3).$}

\myparagraph{Geometry-aware cross-modal attention.}
We incorporate these ray-local transformations into cross-modal attention using GTA~\cite{ICLR2024_20e6b4dd}, with the block-diagonal formulation of PRoPE~\cite{NEURIPS2025_17a70750}. For each token $i$, we construct an operator $\bm{G}_i$ that combines its ray geometry and temporal position
$
    \bm{G}_i = \operatorname{diag}(
        \underbrace{\bm{P}_i,\ldots,\bm{P}_i}_{m\text{ copies}},
        \bm{T}(t_i)),
$
where $m=d_h/8$ for attention head dimension $d_h$, and $\bm{T}(t_i)$ is a temporal RoPE rotation matrix with $d_h/4$ frequencies, where $t_i$ is the discrete latent time index of token $i$. This allocates half of the attention channels to ray geometry and half to temporal position.
For a query token $i$ in one modality and a key-value token $j$ in the other, geometric attention is computed as:
{
\small
\begin{equation*}
\begin{adjustbox}{max width=\columnwidth}
$\displaystyle
\omega_{ij}=\operatorname{softmax}_j\left(\frac{\bm{q}_i^\top\bm{G}_i\bm{G}_j^{-1}\bm{k}_j}{\sqrt{d_h}}\right),\quad
\bm{h}^{\mathrm{attn}}_i=\bm{G}_i\sum_j\omega_{ij}\bm{G}_j^{-1}\bm{v}_j.
$
\end{adjustbox}
\label{eq:method:geometric_attention}
\end{equation*}
\vspace{-1mm}
}%
The relative transformation $\bm{G}_i\bm{G}_j^{-1}$ allows attention to account for the geometric relationship between RGB and LiDAR rays, both when computing attention scores and aggregating values. We apply this mechanism bidirectionally between the two streams.

\subsection{Training and Inference}
\label{sec:method:training}

\myparagraph{Joint training objective.}
We jointly train the RGB and LiDAR streams with flow matching~\cite{pmlr-v235-esser24a}. For a clean latent $\bm{z}$ from either modality and Gaussian noise $\bm{\epsilon}\sim\mathcal{N}(\bm{0},\bm{I})$, we define $\bm{z}_s=(1-s)\bm{\epsilon}+s\bm{z}$ at continuous flow time $s\in[0,1]$.
The velocity field $\bm{v}_{\bm{\theta}}(\bm{z}_s,s,\bm{c})$, with conditioning $\bm{c}$, is trained to predict $\bm{z}-\bm{\epsilon}$ by minimizing
$
\mathcal{L}=\mathcal{L}_{\mathrm{rgb}}+\lambda_{\mathrm{lid}}\mathcal{L}_{\mathrm{lid}},
$
where each term averages the squared velocity error over its modality's latent tokens, and $\lambda_{\mathrm{lid}}$ balances RGB and LiDAR supervision.
The initial RGB latent frame $\bm{c}_0$ is excluded from noise interpolation and the RGB loss. 

\myparagraph{Intermodal drop.}
During training, we randomly disable LiDAR-to-RGB cross-modal attention while retaining both streams' flow-matching objectives. This trains the RGB stream to generate videos with or without LiDAR guidance, allowing the entire LiDAR branch to be removed at inference without retraining.

\myparagraph{Joint sampling and guidance.}
At inference, we initialize both latent streams with independent Gaussian noise at $s=0$ and jointly integrate their learned velocity fields to $s=1$ using Euler sampling, keeping the initial RGB latent slice $\bm{c}_0$ fixed.
Inspired by CFG~\cite{ho2021classifierfree}, LiDAR guidance combines predictions with and without LiDAR-to-RGB attention.

The denoised latents are decoded into RGB frames and LiDAR range images by their respective decoders. LiDAR guidance comes from the jointly generated latent stream, requiring no observed LiDAR at inference.

%% file: arxiv/4_experiments.tex
\section{Experiments}
\label{sec:exps}

We present the experimental setup (\cref{sec:exps:setup}), followed by state-of-the-art comparisons on video quality, trajectory adherence, robustness, zero-shot generalization, multi-view generation and LiDAR generation (\cref{sec:exps:sota}). We then ablate trajectory conditioning, geometric supervision, inference guidance, and architectural choices (\cref{sec:exps:ablation}).
\input{tables/singleview_comparison}

\subsection{Experimental setup}
\label{sec:exps:setup}

\myparagraph{Datasets.}
We follow the literature and evaluate \ours on widely used autonomous driving datasets. We use nuScenes \cite{Caesar_2020_CVPR} as our primary benchmark for comparisons with state-of-the-art methods, ablation studies, LiDAR generation, and multi-view video generation. To assess zero-shot generalization, we train on the large-scale NVIDIA PhysicalAI Autonomous Vehicles (PAI) dataset~\cite{nvidia2025physicalaiav} and following \cite{Hassan_2025_CVPR,Rahimi_2026_CVPR,mittal2026orbis2hierarchicalworld,DBLP:conf/icra/LiangZZTFLZDTB26} we evaluate on Waymo Open Dataset (WOD) \cite{Sun_2020_CVPR} and OpenDV \cite{Yang_2024_CVPR} without further fine-tuning.

For nuScenes~\cite{Caesar_2020_CVPR}, we follow the official training and validation splits of $700$ and $150$ scenes, respectively. We extract front-camera clips of $57$ frames at $12$Hz with a stride of $21$ frames, yielding $6,288$ training and $1,348$ validation clips. Each clip spans approximately $4.75$s, and RGB frames are resized to $448\times768$. We pair each frame with the nearest sweep from the $32$-beam LiDAR sensor, preserving the poses associated with their respective timestamps.
For PAI~\cite{nvidia2025physicalaiav}, we use a subset of $62\,880$ clips covering approximately $81.6$ hours of unique driving videos. PAI~\cite{nvidia2025physicalaiav} uses a $128$-beam LiDAR sensor.

\myparagraph{Implementation Details.}

Following prior work~\cite{Hassan_2025_CVPR,NEURIPS2024_a6a066fb,Rahimi_2026_CVPR,Yang_2026_CVPR}, we build \ours on two general-purpose video generation models: LTX-Video 2B~\cite{hacohen2024ltxvideorealtimevideolatent} and Wan2.1-T2V-1.3B~\cite{wan2025wanopenadvancedlargescale}. We use LTX~\cite{hacohen2024ltxvideorealtimevideolatent} for ablation studies due to its faster training, while Wan~\cite{wan2025wanopenadvancedlargescale} allows us to evaluate the generalizability of our approach across different backbones. We adapt the pretrained models using LoRA~\cite{hu2022lora} with rank $512$, while training the newly introduced trajectory-conditioning and cross-modal attention modules from scratch.

During evaluation, we generate one video per validation clip, conditioned on the initial RGB frame, the recorded ego trajectory, and the first-frame caption.
No observed LiDAR is required at inference time. We use a guidance scale of $1.5$. We set the LiDAR loss weight to $\lambda_{\mathrm{lid}}=0.5$. \supp{Full implementation details are provided in \cref{sec:supp:implementation}.
}

\myparagraph{Evaluation metrics.}
We evaluate trajectory adherence using average displacement error (ADE), measured in meters. 
\nermin{We use the recent state-of-the-art method OccAny+~\cite{Cao_2026_CVPR} to recover ego-vehicle trajectories from generated RGB videos. It achieves high accuracy on driving scenes and estimates metric-scale poses without scale alignment.}
For visual quality comparisons with state-of-the-art methods, we report standard FID~\cite{NIPS2017_8a1d6947} and FVD~\cite{unterthiner2019fvd} metrics.

\myparagraph{\ours variants.}
We denote the LTX-based~\cite{hacohen2024ltxvideorealtimevideolatent} and Wan-based~\cite{wan2025wanopenadvancedlargescale} variants as \oursltx and \ourswan, respectively.
The LTX-based model trained on PAI~\cite{nvidia2025physicalaiav} for generalization is denoted by \ourspai.
Finally, \oursmw refers to the \oursltx model fine-tuned for multi-view generation.

\input{tables/ADE_results_nuscenes}
\subsection{Comparison to state-of-the-art}
\label{sec:exps:sota}

\subsubsection{Single-view generation}
\label{sec:exps:sotasingleview}

\myparagraph{Generation quality.}
We compare the visual quality of videos generated by \ours against state-of-the-art methods on nuScenes~\cite{Caesar_2020_CVPR} in \cref{tab:singleview-comparison}. 
For existing methods, we report results directly from their respective papers. Since not all methods provide evaluations for both short- and long-horizon generation, we leave the corresponding entries blank when results are unavailable. 
\ourswan achieves state-of-the-art performance, outperforming even methods that leverage longer temporal context, such as Epona~\cite{Zhang_2025_ICCV}. \oursltx also delivers competitive performance. We attribute the superior performance of \ourswan partly to its lower spatial and temporal compression.
\input{tables/ade_comparison}
\myparagraph{Trajectory adherence and robustness.}
\cref{tab:ade-nuscenes} reports trajectory adherence on nuScenes~\cite{Caesar_2020_CVPR} validation set. 
Since existing methods use different evaluation clips, we reproduce their results using publicly available checkpoints. We evaluate all methods on the validation clips and use OccAny+~\cite{Cao_2026_CVPR} to recover ego-vehicle trajectories from the generated videos.
Under this unified protocol, \ours achieves state-of-the-art ADE, despite conditioning on only a single observed frame.

To further assess robustness, we follow~\cite{mittal2026orbis2hierarchicalworld} and evaluate counterfactual trajectories with varying ego-vehicle speed and yaw rate in \cref{tab:ade-comparison}, testing adherence to actions deviating from recorded behavior. \ours achieves lower ADE across all counterfactual scenarios.
\supp{We repeat this evaluation using MapAnything~\cite{keetha2026mapanything}, as in~\cite{Rahimi_2026_CVPR}, in \cref{sec:supp:trajectory-recovery}.}

\myparagraph{Generalization.}
We evaluate the zero-shot generalization of \ourspai across nuScenes~\cite{Caesar_2020_CVPR}, WOD%
~\cite{Sun_2020_CVPR}, and OpenDV~\cite{Yang_2024_CVPR}, as reported in \cref{tab:singleview-comparison}, \cref{tab:waymo-comparison} and \cref{tab:opendv-comparison}, respectively. On WOD%
, a widely used benchmark for zero-shot evaluation, \ourspai outperforms all compared methods across the evaluated metrics at short horizon.
On OpenDV, \ourspai achieves the best short-horizon results, even outperforming methods trained directly on the dataset. For long-horizon generation, our model remains competitive with MAD~\cite{Rahimi_2026_CVPR}, despite the latter being trained directly on OpenDV at a higher frame rate (24 FPS versus 12 FPS). These results demonstrate the strong generalization capabilities of \ours across datasets and generation horizons.

\supp{For the comprehensive comparison of all methods in terms of architectures, training data and generation settings, please refer to \cref{sec:supp:competitors}.}

\input{tables/waymo_comparison}
\input{tables/opendv_comparison}

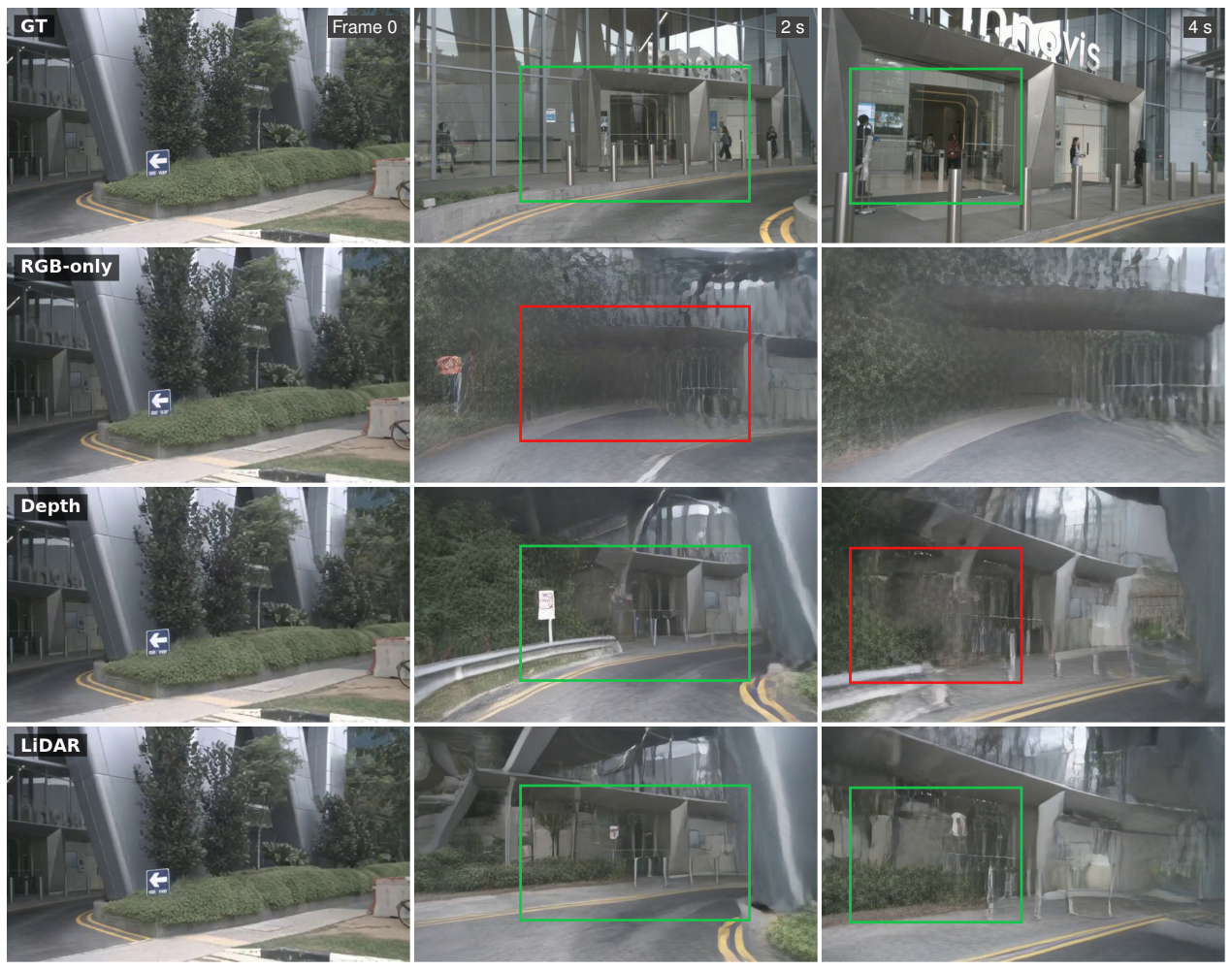
\begin{figure}[t]
    \centering
    \input{figures/layout_geometry_time_labels}
    \caption{\textbf{Effect of geometric supervision.}
Red boxes show distortions; green boxes highlight well-preserved counterparts.}
\label{fig:geometry_qualitative}
\end{figure}

\subsubsection{Multi-view generation}
\label{sec:exps:mw}
To assess whether LiDAR supervision benefits multi-view generation, we extend \oursltx to six cameras by adding inter-camera attention after RGB self-attention in each transformer block, while preserving per-view self-attention. A local attention mask limits interactions to the current and two adjacent cameras across the current and neighboring latent time steps.

Under a common action-conditioned setting using only initial observations and future ego trajectories, without future scene layouts, \oursmw achieves the lowest FVD among multi-view world models (\cref{tab:multiview-comparison}). It also outperforms GenieDrive~\cite{Yang_2026_CVPR}, despite its additional conditioning on initial 3D occupancy. These results show that geometric guidance from joint RGB-LiDAR modeling benefits multi-view generation without requiring a specialized architecture.

\input{tables/multiview_comparison}

\subsubsection{LiDAR Generation} 
\label{sec:exps:lidar}

Although LiDAR generation is not our primary objective, \cref{tab:lidar-bev-sota} evaluates the quality and temporal consistency of generated scans on the nuScenes~\cite{Caesar_2020_CVPR} validation set. 
In addition to our standard evaluation without observed LiDAR at inference, we also report results using the initial LiDAR scan as an additional condition, following LaGen~\cite{DBLP:journals/corr/abs-2511-21256} and GEM~\cite{Wu_2026_CVPR}, without any retraining.

We compare \oursmw against LiDAR world models that predict future scans without future scene layouts, while including layout-conditioned synthesis methods as additional reference points. \oursmw achieves the best MMD and CTC among LiDAR world models, outperforming even several layout-conditioned synthesis methods on these metrics, while maintaining competitive JSD and TTCE.

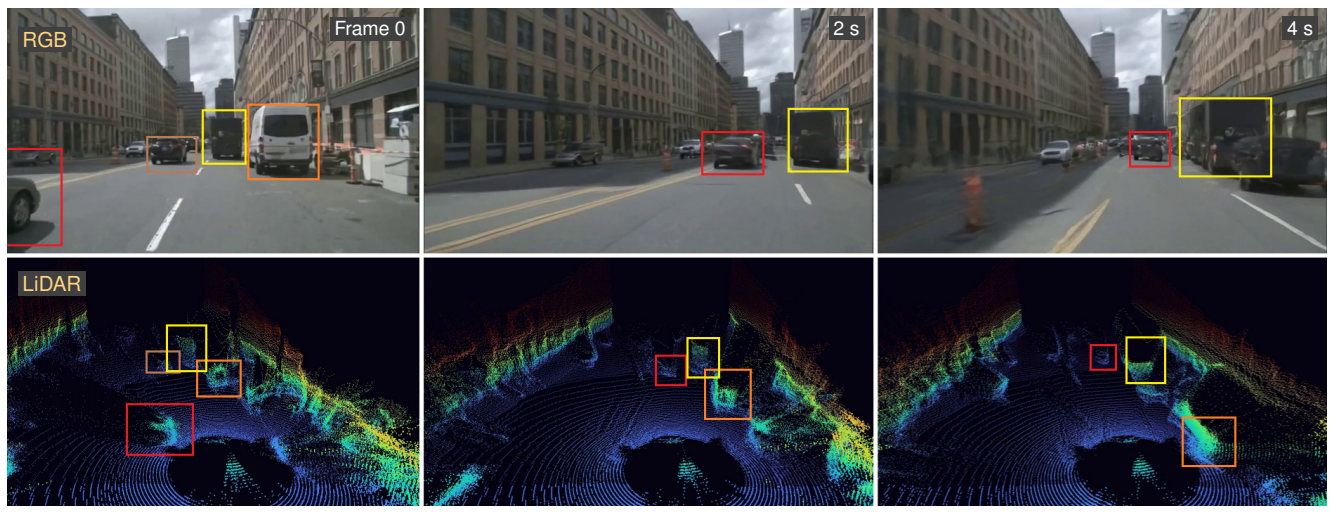
\begin{figure}[t]
  \centering
  \input{figures/qualitative/layout_pai_two_rows}
  \vspace{-3mm}
  \caption{\textbf{Joint RGB–LiDAR generation by \ourspai on nuScenes~\cite{Caesar_2020_CVPR}.} Colored boxes indicate corresponding vehicles across modalities and are added for visualization only. \supp{More qualitative samples for \oursltx, \ourswan and zero-shot evaluations on other datasets are provided in \cref{sec:supp:rgb_lidar_consistency}.}}
  \label{fig:rgb_lidar_consistency}
  \vspace{-3mm}
\end{figure}

\input{tables/lidar_bev_comparaison}
\myparagraph{Qualitative results.}
We present a qualitative example of \ourspai on nuScenes~\cite{Caesar_2020_CVPR} in \cref{fig:rgb_lidar_consistency}. The generated RGB frames and LiDAR scans consistently depict the same vehicles and scene structures over time. 

\subsection{Ablation Experiments}
\label{sec:exps:ablation}

For ablations, we evaluate long-horizon (4.75\,s) videos generated by \oursltx using normalized multi-representation Fréchet distance (FD), following~\cite{yang2026representationfrechetlossvisual}. It combines four feature spaces: Inception-v3~\cite{szegedy2016rethinking} (FID) and DINOv2~\cite{oquab2024dinov} (FDD~\cite{NEURIPS2023_0bc795af}) for image-level quality, and I3D~\cite{carreira2017quovadis} (FVD) and VideoMAE-v2~\cite{wang2023videomaev2} (cd-FVD~\cite{Ge_2024_CVPR}) for video-level quality. To balance scales, FD averages the four distances after normalizing each by the corresponding distance between real training and validation samples. 
\supp{Generation time and peak GPU memory of our models are reported in \cref{sec:supp:efficiency}, while further analyses and experiments are presented in \cref{sec:supp:ablations}.}

\myparagraph{Trajectory representation and conditioning.}
\label{sec:experiments:trajectory}

\cref{tab:traj-full} evaluates how trajectory representation and conditioning in the video transformer affect adherence, comparing Fourier features of four ground-plane waypoints with dense Pl\"ucker and raxel maps. Raxels achieve the lowest ADEs.
\input{tables/trajectory_injection}
With raxel conditioning, cross-attention and our trajectory-aligned AdaLN achieve comparable ADE, both outperforming direct feature addition. We use VAE-encoded raxel maps with trajectory-aligned AdaLN in all subsequent experiments, as it leverages spatial and temporal correspondence between trajectory and video tokens without additional cross-attention.

\myparagraph{Effect of geometric supervision.}
\cref{tab:lidar} progressively evaluates the effect of geometric supervision. Starting from an RGB-only baseline, we add a second branch matching capacity with noise as input but no geometric loss, then introduce supervision from predicted front-camera depth, measured LiDAR within the same camera frustum, and finally full $360^\circ$ LiDAR. For fair comparison, predicted depth and front-view LiDAR use the same frozen RGB VAE.
\input{tables/lidar_co_generation}

The \emph{No geometry} control improves FD and trajectory adherence in turns but degrades other maneuvers. Predicted depth further improves both visual quality and adherence.
Replacing predicted depth with front-view measured LiDAR further improves adherence.
Interestingly, predicted depth achieves lower turn FD despite higher ADE, potentially because less accurate turns induce smaller viewpoint changes, yielding visually more appealing videos.

Extending LiDAR coverage to $360^\circ$ yields the best overall 
results,
with particularly strong gains during turns, where wider geometric coverage helps preserve scene structure while following the specified motion.

\myparagraph{Effect of LiDAR guidance at inference.}
\label{sec:experiments:guidance} 
We evaluate LiDAR guidance at inference with and without first-frame guidance (\cref{tab:lidar-guidance} (a)), using the same model trained with intermodal dropout (\oursltx). LiDAR guidance improves both FD and ADE in both settings, with larger gains in ADE. We hypothesize that LiDAR guidance helps preserve geometric consistency as the scene evolves, thereby improving ego-vehicle trajectory adherence.

\input{tables/ablations_vertical}

\myparagraph{RGB-only inference after joint training.} 
\cref{tab:lidar-removal} (b) assesses whether the benefits of joint RGB-LiDAR training persist without the LiDAR branch at inference. Even with the branch removed, the jointly trained model outperforms the RGB-only baseline in both FD and ADE, while joint inference with LiDAR achieves the best overall results.

\myparagraph{Shared vs. Dual-Stream Architecture.}
\label{sec:experiments}
\cref{tab:arch} (c) compares our dual-stream architecture with a single shared transformer using common LoRA~\cite{hu2022lora} adapters and intermodal attention weights. The dual-stream design improves both video quality and trajectory adherence, demonstrating the benefit of modality-specific adaptations.

%% file: tables/singleview_comparison.tex
\begin{table}[t]
\caption{
\textbf{Single-view results on nuScenes~\cite{Caesar_2020_CVPR}.}
Short-horizon evaluations use 5,369 clips of 25 frames each (2.08\,s for \ours at 12 FPS and 2.5\,s for GEM~\cite{Hassan_2025_CVPR}/Vista~\cite{NEURIPS2024_a6a066fb} at 10 FPS). Our models are evaluated on the same clips as GEM~\cite{Hassan_2025_CVPR} and Vista~\cite{NEURIPS2024_a6a066fb}. For long-horizon evaluation, we generate 1,348 clips of 4.75\,s, while Epona~\cite{Zhang_2025_ICCV} reports results on 1,646 clips and AutoScape~\cite{chen2025autoscapegeometryconsistentlonghorizonscene} on 150 clips of 20\,s each.
\underline{\emph{GM:}} \cmark~= uses geometric information during training; \xmark~= does not. 
}
\vspace{-2mm}
\label{tab:singleview-comparison}
\centering
\footnotesize
\setlength{\tabcolsep}{4pt}
\resizebox{\linewidth}{!}{%
\begin{tabular}{l c c S[table-format=2.1] S[table-format=2.1] S[table-format=2.1] S[table-format=2.1]}
\toprule
 & & \multirow{3}{*}{\shortstack{\textbf{\# of cond.}\\\textbf{frames}}} 
& \multicolumn{2}{c}{\makebox[0pt][c]{\textbf{Short horizon}}}
& \multicolumn{2}{c}{\makebox[0pt][c]{\textbf{Longer horizon}}} \\
\cmidrule(lr){4-5}\cmidrule(lr){6-7}
\textbf{Model} & \textbf{GM} & 
& \textbf{FID} $\downarrow$ & \textbf{FVD} $\downarrow$ 
& \textbf{FID} $\downarrow$ & \textbf{FVD} $\downarrow$ \\
\midrule
Vista~\cite{NEURIPS2024_a6a066fb}
& \xmark & 1  & 6.90 & 89.40  & {\na} & {\na} \\
Epona~\cite{Zhang_2025_ICCV}
& \xmark & 10  & {\na} & {\na} & {\tblunder{7.50}} & {\tblunder{82.80}} \\
\midrule
GEM~\cite{Hassan_2025_CVPR}
& \cmark & 1  & 10.50 & 158.50 & {\na} & {\na} \\
UniFuture~\cite{DBLP:conf/icra/LiangZZTFLZDTB26}
& \cmark & 1 & 11.80 & 99.90 & {\na} & {\na} \\
AutoScape~\cite{chen2025autoscapegeometryconsistentlonghorizonscene}
& \cmark & 1  & {\na} & {\na} & 35.10 & 359.00 \\
\rowcolor{myblue!10}
\oursltx &  \cmark & 1 & {\tblunder{6.18}} & {\tblunder{69.86}} & 8.59 & 93.10 \\
\rowcolor{myblue!10}
\rowcolor{myblue!10}
\ourswan & \cmark & 1  & \bfseries 3.76 & \bfseries 59.24 & \bfseries 6.20 & \bfseries 81.32 \\
\midrule
\rowcolor{myblue!10}
\ourspai & \cmark & 1  & 6.74 & 73.52 & 9.65 & 111.45  \\
\bottomrule
\end{tabular}%
}
\end{table}

%% file: tables/ADE_results_nuscenes.tex
\begin{table}[t]
\small
\centering
\caption{\textbf{Long horizon trajectory adherence results on the nuScenes~\cite{Caesar_2020_CVPR} validation set.}
$^{*}$ indicates conditioning on 10 observed frames instead of one. Due to insufficient temporal context, Orbis 2 and Epona are evaluated on 1,017 and 1,212 of the 1,348 validation clips, respectively. \emph{MAD and \ourspai evaluate zero-shot.}
}
\vspace{-2mm}
\label{tab:ade-nuscenes}
\resizebox{0.98\linewidth}{!}{%
\setlength{\tabcolsep}{4pt}
\begin{tabular}{@{}l ccccc cc|c}
\toprule
 & {VISTA} & {GEM} & {MAD$^{\gobblezs{ZS}}$} & {Epona$^{*}$} & {Orbis 2$^{*}$} & \cellcolor{myblue!10} \oursltx & \cellcolor{myblue!10} \ourswan & \cellcolor{myblue!10} \ourspai \\
\midrule
\textbf{ADE (m)} & 3.01 & 4.91 & 5.62 & 1.59 & 1.35 & \cellcolor{myblue!10} \underline{1.07} & \cellcolor{myblue!10}   \textbf{0.98} & \cellcolor{myblue!10} 1.28\\
\bottomrule
\end{tabular}
}
\vspace{-1mm}
\end{table}

%% file: tables/ade_comparison.tex
\begin{table}[t]
\caption{\textbf{Trajectory robustness under counterfactual perturbations.}
Following~\cite{mittal2026orbis2hierarchicalworld}, we evaluate on 100 turning clips. The \emph{Org.} column reports ADE (m) against the original recorded trajectories.
\emph{Zero-shot evaluation for all on WOD, for MAD and \ourspai.}
}
\vspace{-2mm}
\label{tab:ade-comparison}
\centering
\footnotesize
\setlength{\tabcolsep}{3pt}
\resizebox{\linewidth}{!}{%
\begin{tabular}{@{}c l c c cc cc c}
\toprule
 & & \multirow{3}{*}{\shortstack{\textbf{\# of cond.}\\\textbf{frames}}}  & & \multicolumn{2}{c}{\textbf{Speed}} & \multicolumn{2}{c}{\textbf{Yaw rate}} & \textbf{Mean} \\
\cmidrule(lr){5-6}\cmidrule(lr){7-8}
& \textbf{Model} & & \textbf{Org.} &  {\boldmath$\times 0.5$} & {\boldmath$\times 1.5$} & {\boldmath$\times 0.5$} & {\boldmath$\times 1.5$} & \textbf{ADE(m)} \\
\midrule
\multirow{9}{*}{\rotatebox{90}{\relax{nuScenes~\cite{Caesar_2020_CVPR}}}}
& VISTA~\cite{NEURIPS2024_a6a066fb} & 1 & 4.50 & 2.25 & 6.36 & 4.65 & 4.43 & 4.44 \\
& GEM~\cite{Hassan_2025_CVPR} & 1  & 3.61 & 4.18 & 5.40 & 4.24 & 4.32 & 4.35 \\
& UniFuture~\cite{DBLP:conf/icra/LiangZZTFLZDTB26} & 1 & 3.28 & 2.18 & 5.23 & 3.09 & 4.11 & 3.58 \\
& MAD$^{\mathrm{\gobblezs{ZS}}}$~\cite{Rahimi_2026_CVPR} & 1 & 5.79 & 4.73 & 8.03 & 5.93 & 6.03 & 6.10 \\
& Epona~\cite{Zhang_2025_ICCV} & 10 & 1.41 & {\underline{0.79}} & 2.82 & 2.16 & {\underline{1.21}} & 1.68 \\
& Orbis 2~\cite{mittal2026orbis2hierarchicalworld} & $5+5$ & 1.59 & 1.95 & 2.94 & 1.75 & 2.20 & 2.09 \\
\rowcolor{myblue!10} &  \oursltx & 1 & {\underline{1.06}} & 1.16 & {\underline{1.44}} & {\underline{1.12}} & 1.55 & {\underline{1.27}} \\
\rowcolor{myblue!10} & \ourswan & 1 &  \textbf{0.84} &  \textbf{0.77}  &  \textbf{1.10} &  \textbf{0.90} &  \textbf{1.18} &  \textbf{0.96} \\
\arrayrulecolor{gray!50}
\midrule
\arrayrulecolor{black}
\rowcolor{myblue!10} & \ourspai & 1 & 1.08 & 0.73 & 1.45 & 1.07 & 1.31 & 1.13 \\
\midrule
\multirow{7}{*}{\rotatebox{90}{\relax{WOD
~\cite{Sun_2020_CVPR}}}}
&VISTA$^{\mathrm{\gobblezs{ZS}}}$~\cite{NEURIPS2024_a6a066fb} & 1 & 5.22 & 2.84 & 8.29 & 5.44 & 5.19 & 5.40 \\
&GEM$^{\mathrm{\gobblezs{ZS}}}$~\cite{Hassan_2025_CVPR} & 1  & 4.97 & 3.80 & 6.67 & 4.87 & 4.74 & 5.01 \\
& UniFuture$^{\mathrm{\gobblezs{ZS}}}$~\cite{DBLP:conf/icra/LiangZZTFLZDTB26} & 1 & 4.34 & 2.82 & 6.68 & 4.43 & 4.32 & 4.52 \\
&MAD$^{\mathrm{\gobblezs{ZS}}}$~\cite{Rahimi_2026_CVPR} & 1 & 5.42 & 4.89 & 8.13 & 5.85 & 6.84 & 6.23 \\
&Epona$^{\mathrm{\gobblezs{ZS}}}$~\cite{Zhang_2025_ICCV} & 10 & 3.22 & 2.10 & \underline{3.61} & 3.48 & 3.13 & 3.11 \\
&Orbis 2$^{\mathrm{\gobblezs{ZS}}}$~\cite{mittal2026orbis2hierarchicalworld} & $5+5$ & {\underline{2.42}} & {\underline{1.61}} & 4.67 & {\underline{2.89}} & {\underline{2.54}} & {\underline{2.83}} \\
\rowcolor{myblue!10} & \ourspai & 1 &  \textbf{2.31} &  \textbf{1.13} &  \textbf{3.07} &  \textbf{2.24} &  \textbf{2.33} &  \textbf{2.21}  \\
\bottomrule
\end{tabular}%
}

\end{table}

%% file: tables/waymo_comparison.tex
\begin{table}[t]
\caption{
\textbf{Single-view generalization results on Waymo~\cite{Sun_2020_CVPR}.}
\emph{All methods are evaluated in a zero-shot setting.}
\ourspai generates $4.75$\,s videos for long-horizon evaluation, while the results marked with $^\dagger$ correspond to $6$\,s videos. Evaluations use $400$ Waymo~\cite{Sun_2020_CVPR} clips, except for UniFuture~\cite{DBLP:conf/icra/LiangZZTFLZDTB26}, whose evaluation sample count is not reported.
$^{*}$ indicates short-horizon FID/FVD results taken from UniFuture~\cite{DBLP:conf/icra/LiangZZTFLZDTB26}.
$^{\dagger}$ indicates long-horizon FVD results 
taken from the $6$s evaluation in Orbis 2~\cite{mittal2026orbis2hierarchicalworld}. \underline{\emph{GM:}} \cmark~= uses geometric information during training; \xmark~= does not. 
}
\vspace{-2mm}
\label{tab:waymo-comparison}
\centering
\footnotesize
\setlength{\tabcolsep}{4pt}
\resizebox{\linewidth}{!}{%
\begin{tabular}{l c c S[table-format=2.1] S[table-format=2.1] S[table-format=2.1] S[table-format=2.1]}
\toprule
 & & \multirow{3}{*}{\shortstack{\textbf{\# of cond.}\\\textbf{frames}}} 
& \multicolumn{2}{c}{\makebox[0pt][c]{\textbf{Short horizon}}}
& \multicolumn{2}{c}{\makebox[0pt][c]{\textbf{Longer horizon}}} \\
\cmidrule(lr){4-5}\cmidrule(lr){6-7}
\textbf{Model} & \textbf{GM} & 
& \textbf{FID} $\downarrow$ & \textbf{FVD} $\downarrow$ 
& \textbf{FID} $\downarrow$ & \textbf{FVD} $\downarrow$ \\
\midrule
Vista$^{*,\dagger}$~\cite{NEURIPS2024_a6a066fb} 
& \xmark & 1 / 5  & 23.80 & 238.40 & {\na} & 351.42  \\
Epona$^{\dagger}$~\cite{Zhang_2025_ICCV} 
& \xmark & 10 & {\na} & {\na} & {\na} & 373.03  \\
Orbis$^{\dagger}$~\cite{mousakhan2025overcoming} & \xmark & 5  & {\na} & {\na} & {\na} & 180.54 \\
Orbis 2$^{\dagger}$~\cite{mittal2026orbis2hierarchicalworld} 
& \xmark & 5+5  & {\na} & {\na} & {\na} & \bfseries 98.01 \\
\midrule
GEM$^{\dagger}$~\cite{Hassan_2025_CVPR} 
& \cmark & - & {\na} & {\na} & {\na} & 218.61  \\
UniFuture~\cite{DBLP:conf/icra/LiangZZTFLZDTB26} 
& \cmark & 1  & {\tblunder{16.30}} & {\tblunder{227.60}} & {\na} & {\na} \\
\rowcolor{myblue!10}
\ourspai
& \cmark & 1  & \bfseries 11.75 & \bfseries 164.76 & \bfseries 14.05 & {\tblunder{161.25}}\\
\bottomrule
\end{tabular}%
}
\end{table}

%% file: tables/opendv_comparison.tex
\begin{table}[t]
\caption{\textbf{Single-view generalization results on OpenDV~\cite{Yang_2024_CVPR}.}
For long-horizon evaluation, \ourspai generates 57 frames over 4.75s at 12 FPS, while MAD~\cite{Rahimi_2026_CVPR} generates 120 frames over 5s at 24 FPS. All methods are evaluated on roughly 5k clips.
$^{\dagger}$ indicates results taken from GEM~\cite{Hassan_2025_CVPR}.
\underline{\emph{GM:}} \cmark~= uses geometric information during training; \xmark~= does not.
}
\vspace{-2mm}
\label{tab:opendv-comparison}
\centering
\footnotesize
\setlength{\tabcolsep}{4pt}
\begin{tabular}{l c c S[table-format=2.1] S[table-format=2.1] S[table-format=2.1] S[table-format=2.1]}
\toprule
 & & \multirow{3}{*}{\shortstack{\textbf{\# of cond.}\\\textbf{frames}}} 
& \multicolumn{2}{c}{\makebox[0pt][c]{\textbf{Short horizon}}}
& \multicolumn{2}{c}{\makebox[0pt][c]{\textbf{Longer horizon}}} \\
\cmidrule(lr){4-5}\cmidrule(lr){6-7}
\textbf{Model} & \textbf{GM} & 
& \textbf{FID} $\downarrow$ & \textbf{FVD} $\downarrow$ 
& \textbf{FID} $\downarrow$ & \textbf{FVD} $\downarrow$ \\
\midrule
Vista$^{\dagger}$~\cite{NEURIPS2024_a6a066fb} 
& \xmark & 1  & {\tblunder{5.50}} & 163.00 & {\na} & {\na} \\
MAD~\cite{Rahimi_2026_CVPR} 
& \xmark & 1  & {\na} & {\na} & \bfseries 3.72 & \bfseries 92.79 \\
\midrule
GEM~\cite{Hassan_2025_CVPR} 
& \cmark & 1  & 6.30 & {\tblunder{131.00}} & {\na} & {\na} \\
\rowcolor{myblue!10}
\ourspai
& \cmark & 1 & \bfseries 4.27 & \bfseries 117.49 & 5.27 & 135.76 \\
\bottomrule
\end{tabular}%

\vspace{-2mm}
\end{table}

%% file: figures/layout_geometry_time_labels.tex
\begingroup%
\ifdefined\pdfimageresolution\pdfimageresolution=72\fi%
\setlength{\unitlength}{1bp}%
\setlength{\fboxsep}{8bp}%
\resizebox{\linewidth}{!}{%
\begin{picture}(2328,1824)
\put(0,0){\clipbox{0bp 0bp 3104bp 0bp}{\includegraphics[width=3880bp,trim={0bp 0bp 0bp 70bp},clip]{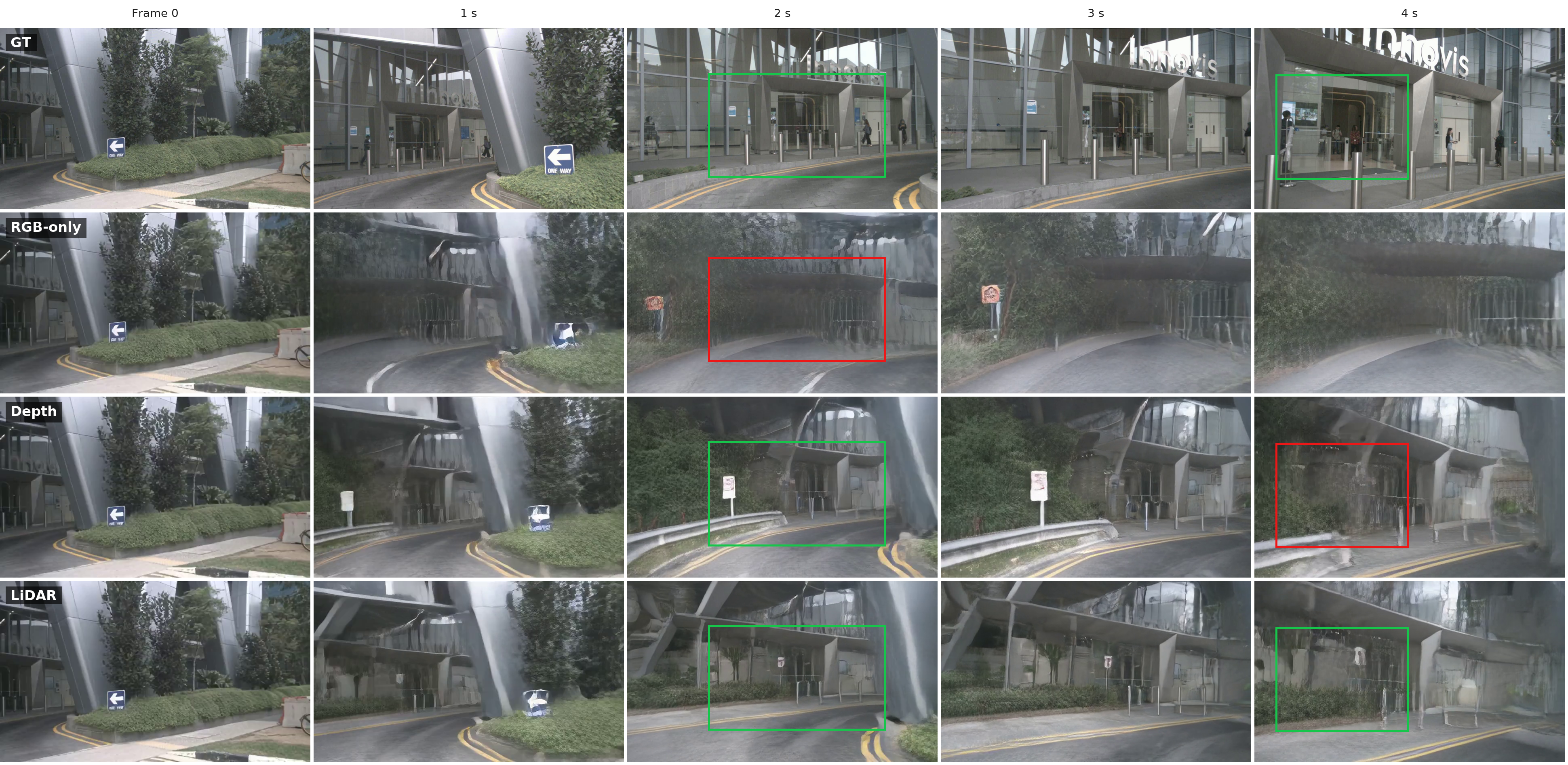}}}
\put(776,0){\clipbox{1552bp 0bp 1552bp 0bp}{\includegraphics[width=3880bp,trim={0bp 0bp 0bp 70bp},clip]{figures/geometry_qualitative.png}}}
\put(1552,0){\clipbox{3104bp 0bp 0bp 0bp}{\includegraphics[width=3880bp,trim={0bp 0bp 0bp 70bp},clip]{figures/geometry_qualitative.png}}}
\put(752,1808){\makebox(0,0)[tr]{\colorbox{black!75}{\color{white}\sffamily\fontsize{34}{38}\selectfont Frame 0}}}
\put(1528,1808){\makebox(0,0)[tr]{\colorbox{black!75}{\color{white}\sffamily\fontsize{34}{38}\selectfont 2 s}}}
\put(2304,1808){\makebox(0,0)[tr]{\colorbox{black!75}{\color{white}\sffamily\fontsize{34}{38}\selectfont 4 s}}}
\end{picture}%
}%
\endgroup%

%% file: tables/multiview_comparison.tex
\begin{table}[t]
\caption{\textbf{Multi-view generation results on the nuScenes~\cite{Caesar_2020_CVPR} validation set.}
Each sample contains six camera-view clips. We evaluate generation at different horizons to ensure fair comparisons with existing methods.
}
\vspace{-2mm}
\label{tab:multiview-comparison}
\centering
\footnotesize
\ifdefined\cvprtablelayout
\setlength{\tabcolsep}{2pt}
\else
\setlength{\tabcolsep}{5pt}
\fi
\submissiontablebox{%
\begin{tabular}{l c c S[table-format=2.1] S[table-format=2.1]}
\toprule
\textbf{Model} & \textbf{Frames} & \textbf{Horizon (s)} &\textbf{FID} $\downarrow$ & \textbf{FVD} $\downarrow$ \\
\midrule
WoVoGen~\cite{DBLP:conf/eccv/LuHYZZ24}
 & 6 & 3.00 &  {\na} & 417.70 \\
GenieDrive (S)~\cite{Yang_2026_CVPR}
 & 8 & 0.67  & {\na} & 55.93 \\
\rowcolor{myblue!10}
\oursmw & 8 & 0.67  & \bfseries 13.78 & \bfseries 44.26 \\
\midrule

GenieDrive (M)~\cite{Yang_2026_CVPR} & 37 & 3.08  & {\na} & 98.06  \\
\rowcolor{myblue!10}
\oursmw  & 36 & 3.00 & \bfseries 15.75 & \bfseries 71.17  \\
\midrule

\rowcolor{myblue!10}
\oursmw & 57 & 4.75  & 16.54 & 68.94  \\
\bottomrule
\end{tabular}
}


\end{table}

%% file: tables/lidar_bev_comparaison.tex
\begin{table}[t]
\caption{
\textbf{LiDAR generation quality and temporal consistency on the nuScenes~\cite{Caesar_2020_CVPR} validation set.}
GEM uses multiple historical LiDAR scans.
@1--@4 indicate temporal consistency measured between the initial scan ($t=0$) and scans at $t=0.5$, $1.0$, $1.5$, and $2.0$\,s, respectively.
$^\dagger$ indicates that the initial LiDAR scan is additionally provided as conditioning at inference time.
}
\vspace{-2mm}
\label{tab:lidar-bev-sota}
\label{tab:lidar-temporal-sota}
\centering
\footnotesize
\setlength{\tabcolsep}{2pt}
\renewcommand{\arraystretch}{1.12}
\begin{adjustbox}{max width=\columnwidth}
\begin{tabular}{lccccccccc}
\toprule
\multirow{2}{*}{\textbf{Method}} & \multirow{2}{*}{\makecell{\textbf{Future} \\\textbf{layout}}} & \multirow{2}{*}{\makecell{\textbf{MMD} $\downarrow$\\$\mathbf{(10^{-4})}$}} & \multirow{2}{*}{\makecell{\textbf{JSD} $\downarrow$\\$\mathbf{(10^{-2})}$}} & \multicolumn{2}{c}{\textbf{TTCE} \textbf{(m)} $\downarrow$} & \multicolumn{4}{c}{\textbf{CTC} \textbf{(m$^2$)} $\downarrow$} \\
\cmidrule(lr){5-6}\cmidrule(l){7-10}
& & & & \textbf{@3} & \textbf{@4} & \textbf{@1} & \textbf{@2} & \textbf{@3} & \textbf{@4} \\
\midrule
UniScene~\cite{Li_2025_CVPR} & \cmark & 2.40 & 10.80 & 2.74 & 3.69 & 0.90 & 1.84 & 3.64 & 3.90 \\
OpenDWM~\cite{opendwm2025} & \cmark & 2.21 & 5.54 & 2.68 & 3.65 & 1.02 & 2.02 & 3.37 & 5.05 \\
OpenDWM-DiT~\cite{opendwm2025} & \cmark & {\na} & {\na} & 2.71 & 3.66 & 0.89 & 1.79 & 3.06 & 4.64 \\
LiDARCrafter~\cite{Liang_Liu_Yang_Lu_Li_Kong_Zhao_Ooi_2026} & \cmark & 1.52 & 5.43 & 2.65 & 3.56 & 1.12 & 2.38 & 3.02 & 4.81 \\
UniDriveDreamer~\cite{DBLP:conf/eccv/ZhaoWWZYHZJXWYZW26} & \cmark & 0.27 & 3.90 & {\na} & {\na} & {\na} & {\na} & {\na} & {\na} \\
LaGen$^\dagger$~\cite{DBLP:journals/corr/abs-2511-21256} & \cmark & 0.11 & 2.77 & 2.71 & 3.62 & 0.60 & 0.97 & 1.46 & 2.22 \\
\midrule
DriveLiDAR4D~\cite{Cai_Liu_Zhou_Hu_Xiang_Zhang_Zhang_Zhan_Zhan_Lang_2026} & \xmark & 1.84 & 4.50 & {\na} & {\na} & {\na} & {\na} & {\na} & {\na} \\
U4D~\cite{Xu_2026_CVPR} & \xmark & 0.53 & \textbf{3.00} & \textbf{2.63} & \textbf{3.51} & 0.97 & 1.93 & 2.98 & 4.41 \\
GEM~\cite{Wu_2026_CVPR} & \xmark & {\na} & 9.50 & {\na} & {\na} & {\na} & {\na} & {\na} & {\na} \\
\rowcolor{myblue!10}
\oursltx & \xmark & 0.74 & 7.57 & \underline{2.83} & \underline{3.81} & \textbf{0.66} & \textbf{1.24} & \textbf{2.01} & \textbf{3.03} \\
\rowcolor{myblue!10}
\ourswan & \xmark & 1.19 & 7.56 & 2.84 & 3.83 & 0.72 & 1.39 & 2.33 & 3.56 \\
\rowcolor{myblue!10}
\oursmw & \xmark & \underline{0.31} & 6.34 & \underline{2.83} & 3.82 & \textbf{0.66} & \underline{1.25} & \textbf{2.01} & \underline{3.07} \\
\rowcolor{myblue!10}
\oursmw$^\dagger$ & \xmark & \textbf{0.30} & \underline{3.84} & \underline{2.83} & 3.82 & \underline{0.67} & 1.28 & \underline{2.07} & 3.18 \\
\bottomrule
\end{tabular}
\end{adjustbox}
\end{table}

%% file: figures/qualitative/layout_pai_two_rows.tex
\begingroup%
\ifdefined\pdfimageresolution\pdfimageresolution=72\fi%
\setlength{\unitlength}{1bp}%
\setlength{\fboxsep}{6.65bp}%
\resizebox{0.5\textwidth}{!}{%
\setbox0=\hbox{\clipbox{0bp 380bp 0bp -12bp}{%
\begin{picture}(3224,1089)
\put(0,0){\includegraphics[width=3224bp,trim={158bp 19bp 0bp 0bp},clip]{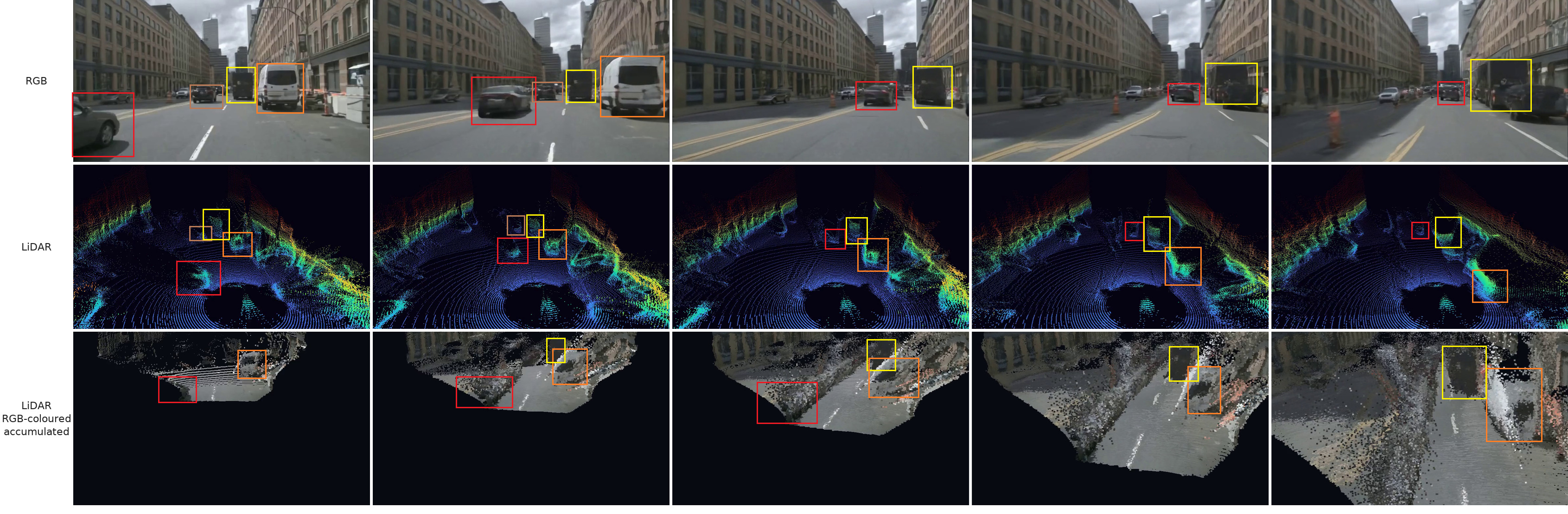}}
\put(16,1073){\makebox(0,0)[tl]{\colorbox{black!75}{\color[HTML]{FFD580}\sffamily\fontsize{30}{34}\selectfont RGB}}}
\put(16,719){\makebox(0,0)[tl]{\colorbox{black!75}{\color[HTML]{FFD580}\sffamily\fontsize{30}{34}\selectfont LiDAR}}}
\put(584,1088){\makebox(0,0)[tr]{\colorbox{black!75}{\color{white}\sffamily\fontsize{28.25}{31.6}\selectfont Frame 0}}}
\put(1241,1088){\makebox(0,0)[tr]{\colorbox{black!75}{\color{white}\sffamily\fontsize{28.25}{31.6}\selectfont 1 s}}}
\put(1898,1088){\makebox(0,0)[tr]{\colorbox{black!75}{\color{white}\sffamily\fontsize{28.25}{31.6}\selectfont 2 s}}}
\put(2554,1088){\makebox(0,0)[tr]{\colorbox{black!75}{\color{white}\sffamily\fontsize{28.25}{31.6}\selectfont 3 s}}}
\put(3211,1088){\makebox(0,0)[tr]{\colorbox{black!75}{\color{white}\sffamily\fontsize{28.25}{31.6}\selectfont 4 s}}}
\end{picture}%
}}%
\begin{picture}(1911,721)
\put(0,0){\clipbox{0bp 0bp 2624bp 0bp}{\copy0}}
\put(600,0){\clipbox{1257bp 0bp 1310bp 0bp}{\copy0}}
\put(1257,0){\clipbox{2570bp 0bp 0bp 0bp}{\copy0}}
\end{picture}%
}%
\endgroup%

%% file: tables/trajectory_injection.tex


\begin{table}[t]
\caption{\textbf{Trajectory representation and conditioning.}
ADE (m), lower is better.
For computational efficiency, all variants are trained for 5,000 steps. \emph{None} denotes direct fine-tuning of LTX~\cite{hacohen2024ltxvideorealtimevideolatent} on nuScenes~\cite{Caesar_2020_CVPR} without future trajectory conditioning.
}
\vspace{-2mm}
\label{tab:traj-full}
\centering
\footnotesize
\setlength{\tabcolsep}{3pt}
\setlength{\aboverulesep}{0pt}
\setlength{\belowrulesep}{0pt}
\begin{tabular}{l ccc|c}
\toprule
\multirow{2}{*}{\textbf{Representation}} & \multicolumn{3}{c|}{\textbf{Conditioning mechanism}} & \multirow{2}{*}{\textbf{None}} \\
\cline{2-4}
& \textbf{Addition} & \textbf{Cross-attention} & \textbf{AdaLN} & \\
\midrule
Fourier~\cite{fourier} & 5.98 & 6.30 & 4.91 & \multirow{3}{*}{7.39} \\
Pl\"ucker~\cite{ICLR2025_f98fd73d} & 6.62 & 7.33 & 6.91 & \\
Raxel~\cite{pmlr-v306-jang26f} & 4.63 & 3.36 & \textbf{3.30} & \\
\bottomrule
\end{tabular}

\end{table}

%% file: tables/lidar_co_generation.tex
\begin{table}[t]
\caption{\textbf{Effect of geometric supervision.}
Model names indicate geometric supervision sources. RGB-only is the single-stream baseline, while other variants use two streams. \emph{No geometry} is a capacity-matched two-stream control. Pseudo-depth maps are obtained from \cite{Cao_2026_CVPR}. 
Models are trained \emph{without} intermodal drop.
}
\vspace{-2mm}
\label{tab:lidar}
\centering
\footnotesize
\setlength{\tabcolsep}{4pt}
\resizebox{\ifdim\width>\columnwidth\columnwidth\else\width\fi}{!}{%
\begin{tabular}{ll cccc}
\toprule
& &  \multicolumn{2}{c}{\textbf{Total}} & \multicolumn{2}{c}{\textbf{Turns}} \\
\cmidrule(lr){3-4}\cmidrule(lr){5-6}
\textbf{Model} & \textbf{Coverage} &  \textbf{FD} $\downarrow$ & \textbf{ADE (m)} $\downarrow$ & \textbf{FD}  $\downarrow$ & \textbf{ADE (m)} $\downarrow$ \\
\midrule
RGB-only     & \na              & 0.950 & 1.39 & 1.272 & 1.84 \\
No geometry           & \na              & 0.775 & 1.53 & 0.990 & 1.45 \\
Depth & frustum &  0.744 & 1.38 & 0.921 & 1.29 \\
LiDAR  & frustum        & 0.731 & 1.36 & 0.953 & 1.14 \\
LiDAR  & $360^{\circ}$  & \textbf{0.704} & \textbf{1.31} & \textbf{0.910} & \textbf{1.10} \\
\bottomrule
\end{tabular}%
}
\vspace{-3mm}
\end{table}

%% file: tables/ablations_vertical.tex
\begin{table}[t]
\caption{
\textbf{Ablation studies on inference guidance, generation modalities, and architecture.}
(a) LiDAR guidance: The same model is evaluated with different combinations of first-frame and LiDAR guidance.
(b) RGB-only inference after joint training: RGB-only is trained solely on RGB, while \oursltx is jointly trained and evaluated with or without the LiDAR branch at inference.
(c) shared versus dual-stream architectures: Both architectures jointly generate RGB and $360^\circ$ LiDAR, using either shared transformer weights or modality-specific weights for each stream.
All models in (b) and (c) use first-frame guidance.
}
\vspace{-2mm}
\label{tab:ablation-vertical}
\label{tab:lidar-guidance}
\label{tab:lidar-removal}
\label{tab:arch}
\centering
\footnotesize
\setlength{\tabcolsep}{4pt}
\begin{adjustbox}{max width=\columnwidth}
\begin{tabular}{@{}cllcc@{}}
\toprule
\cellcolor{white} & \textbf{First-frame guidance} & \textbf{LiDAR guidance} & \textbf{FD} $\downarrow$ & \textbf{ADE (m)} $\downarrow$ \\
\cmidrule{2-5}
\cellcolor{white} & \xmark & \xmark & 0.732 & 1.32 \\
\cellcolor{white} & \textbf{\xmark} & \textbf{\cmark} & \textbf{0.717} & \textbf{1.20} \\
\cmidrule{2-5}
\cellcolor{white} & \cmark & \xmark & 0.751 & 1.13 \\
\rowcolor{green!15}
\cellcolor{white}\multirow{-5}{*}[4.891pt]{\textbf{(a)}} & \textbf{\cmark} & \textbf{\cmark} & \textbf{0.745} & \textbf{1.07} \\
\midrule
\cellcolor{white} & \textbf{Model} & \textbf{Inference} & \textbf{FD} $\downarrow$ & \textbf{ADE (m)} $\downarrow$ \\
\cmidrule{2-5}
\cellcolor{white} & RGB-only & RGB & 0.854 & 1.54 \\
\cellcolor{white} & \oursltx & RGB & 0.770 & 1.15 \\
\rowcolor{green!15}
\cellcolor{white}\multirow{-4}{*}[2.403pt]{\textbf{(b)}} & \oursltx & RGB + LiDAR & \textbf{0.745} & \textbf{1.07} \\
\midrule
\cellcolor{white} & \multicolumn{2}{l}{\textbf{Architecture}} & \textbf{FD} $\downarrow$ & \textbf{ADE (m) }$\downarrow$ \\
\cmidrule{2-5}
\cellcolor{white} & \multicolumn{2}{l}{Single shared transformer} & 0.816 & 1.21 \\
\rowcolor{green!15}
\cellcolor{white}\multirow{-3}{*}[2.328pt]{\textbf{(c)}} & \multicolumn{2}{l}{Dual-stream} & \textbf{0.745} & \textbf{1.07} \\
\bottomrule
\end{tabular}
\end{adjustbox}
\vspace{-3mm}
\end{table}

%% file: arxiv/5_conclusion.tex
\section{Conclusion}
\label{sec:conclusion}
We introduced \ours, a driving world model that leverages joint RGB-LiDAR generation to improve video quality and trajectory adherence. Our results demonstrate the benefits of explicit geometric supervision, which persist even when the LiDAR branch is removed, and extend to zero-shot and multi-view generation. More broadly, our findings suggest that learning to generate full geometry is a promising direction toward more realistic and controllable driving world models. Future work will explore longer-horizon consistency and closed-loop applications, including driving policy evaluation.

%% file: arxiv/6_supplementary.tex
\addtocontents{toc}{\protect\setcounter{tocdepth}{2}}
\renewcommand{\contentsname}{Supplementary contents}
\tableofcontents

\myparagraph{Openness and reproducibility.}
\nermin{To our knowledge, \ours and the Waymo World Model are the only driving world models that jointly generate camera videos and LiDAR sequences conditioned on ego actions without requiring future states of other road users. However, Waymo's model remains proprietary and is used internally to simulate the Waymo Driver. It has only been described in a blog post, without sufficient technical details, code, or weights for independent reproduction.\footnote{Chiyu Max Jiang, Xander Masotto, and Bo Sun, \href{https://waymo.com/blog/2026/02/the-waymo-world-model-a-new-frontier-for-autonomous-driving-simulation/}{\emph{The Waymo World Model: A New Frontier for Autonomous Driving Simulation}}, Waymo, February 6, 2026.}
In contrast, \ours builds on openly available components and is trained on a public dataset. We will release our code and trained model weights upon acceptance.}

\setcounter{section}{0}

\section{Limitations}
\label[supplement]{sec:supp:limitations}

FID~\cite{NIPS2017_8a1d6947} and FVD~\cite{unterthiner2019fvd} remain standard video generation metrics, despite relying on features from older image and action classification models, Inception-v3~\cite{szegedy2016rethinking} and I3D~\cite{carreira2017quovadis}, respectively. We retain them for comparability with prior work.
To mitigate this limitation, our ablations evaluate generation quality across four complementary feature spaces, additionally including DINOv2~\cite{oquab2024dinov} (FDD~\cite{NEURIPS2023_0bc795af}) and VideoMAE-v2~\cite{wang2023videomaev2} (cd-FVD~\cite{Ge_2024_CVPR}). We encourage future studies to adopt similarly comprehensive evaluations rather than relying solely on FID and FVD.

Our geometry-aware training relies on LiDAR. However, LiDAR provides sparse and incomplete coverage of the camera field of view, particularly for regions outside its vertical scanning range. Consequently, image regions without corresponding LiDAR observations receive no direct geometric supervision.

\section{Implementation details}
\label[supplement]{sec:supp:method}
\label[supplement]{sec:supp:implementation}

\subsection{Backbones and joint training}
\label[supplement]{sec:supp:training}

We expand on the backbone adaptations and training settings in \cref{sec:exps:setup} and the joint training objective in \cref{sec:method:training}.

\myparagraph{Adaptation settings.}
We adapt the pretrained backbones with LoRA~\cite{hu2022lora} rank $512$ and scaling
parameter $\alpha=512$.
LoRA is applied to the query, key, value, and output projections of
self-attention and text cross-attention, and to the feed-forward output
projection. LoRA dropout is zero. The pretrained backbone weights and
autoencoders remain frozen during joint training.
The trajectory MLP has a shared output width of $768$ for both backbones.

\myparagraph{Optimisation.}
We train all models using the AdamW~\cite{loshchilov2018decoupled} optimizer with a batch size of $32$. On nuScenes~\cite{Caesar_2020_CVPR}, the LTX-based model~\cite{hacohen2024ltxvideorealtimevideolatent} is trained for $30k$ steps at a resolution of $448\times768$, while the Wan-based model~\cite{wan2025wanopenadvancedlargescale} follows a two-stage schedule with $25k$ steps at $224\times384$ followed by $5k$ steps at $448\times768$. Both use a peak learning rate of $10^{-4}$. For multi-view generation, we initialize from the single-view LTX-based model and fine-tune for an additional $10k$ steps with a peak learning rate of $5\times10^{-5}$. On PAI~\cite{nvidia2025physicalaiav}, we train for $150k$ steps with a peak learning rate of $3\times10^{-5}$, followed by a $6k$-step cooldown phase.%

\cref{tab:supp:joint_training} gives the nuScenes~\cite{Caesar_2020_CVPR} training configurations.
The single-view nuScenes runs in this table use AdamW~\cite{loshchilov2018decoupled}, a $1\,000$-step linear warmup, and gradient-norm clipping
at $1$ on eight A100 40\,GB GPUs.
Training uses bfloat16, gradient checkpointing, and ZeRO-1~\cite{Rajbhandari_2020} optimiser-state
sharding.
The loss weight in \cref{sec:method:training} is
$\lambda_{\mathrm{lid}}=0.5$.

\begin{table}[htbp]
  \centering
  \footnotesize
  \setlength{\tabcolsep}{2pt}
  \renewcommand{\arraystretch}{1.2}
  \begin{adjustbox}{max width=\columnwidth}
  \begin{tabular}{@{}lccc@{}}
    \hline
    & LTX-Video 2B~\cite{hacohen2024ltxvideorealtimevideolatent} & \multicolumn{2}{c}{Wan2.1-T2V-1.3B~\cite{wan2025wanopenadvancedlargescale}} \\
    & & Phase 1 & Phase 2 \\
    \hline
    Optimiser-step interval & $0$--$30\,000$ & $0$--$25\,000$ & $25\,000$--$30\,000$ \\
    RGB resolution ($H\times W$) & $448\times768$ & $224\times384$ & $448\times768$ \\
    LiDAR resolution ($H\times W$) & $256\times1024$ & $64\times1024$ & $64\times1024$ \\
    Batch size per GPU & $2$ & $4$ & $2$ \\
    Gradient accumulation & $2$ & $1$ & $2$ \\
    Peak learning rate & $10^{-4}$ & $10^{-4}$ & $10^{-4}$ \\
    LR after warmup & Linear decay & Constant & Linear decay \\
    Final learning rate & $10^{-5}$ & $10^{-4}$ & $0$ \\
    \hline
  \end{tabular}
  \end{adjustbox}
  \caption{Joint-training budgets and settings on nuScenes~\cite{Caesar_2020_CVPR}. Wan~\cite{wan2025wanopenadvancedlargescale} phases
  form one continuous run; phase 2 resumes the optimiser state without
  a new warmup.}
  \label{tab:supp:joint_training}
\end{table}

For the PAI~\cite{nvidia2025physicalaiav} generalisation model, LTX~\cite{hacohen2024ltxvideorealtimevideolatent} is trained at $448\times768$,
with the same effective batch size and adaptation settings. After warmup, the learning rate stays at $3\times10^{-5}$
until step $150\,000$, then decreases linearly to zero over $6\,000$
additional steps. This model uses the PAI~\cite{nvidia2025physicalaiav} LiDAR autoencoder
described in \cref{sec:supp:lidar}.

\myparagraph{Text conditioning.}
Qwen2.5-VL-7B-Instruct~\cite{bai2025qwen25vltechnicalreport} produces a caption using only the initial image (frame $0$) of each real nuScenes~\cite{Caesar_2020_CVPR} clip.
The caption is then encoded by the backbone's frozen text encoder.

\myparagraph{Initial-image conditioning.}
\label[supplement]{sec:supp:initial_image}
For LTX~\cite{hacohen2024ltxvideorealtimevideolatent}, a $57$-frame clip at
$448\times768$ yields eight latent frames, with $14\times24$ tokens
in the conditioning latent frame $\bm{c}_0$.
These tokens receive per-token flow time $s=1$ (the clean endpoint).
Their hidden features evolve through the transformer blocks despite
the fixed input latents.

\myparagraph{Conditioning drop.}
In the final-model recipe, intermodal drop has probability $0.2$
when RGB is being denoised and is disabled in the clean-RGB regime.
With the mixture in \cref{sec:supp:noise_schedule}, this corresponds
to $14\%$ of training examples overall. Text conditioning is retained.
Initial-image conditioning is independently enabled with probability
$0.5$ in regimes where RGB is generated.

\myparagraph{Trajectory conditioning}
\label[supplement]{sec:supp:trajectory}

Before encoding, the raxel maps~\cite{pmlr-v306-jang26f} defined in \cref{sec:method:trajectory}
are divided by a fixed scale $S=50$, with camera positions expressed in
metres. This preprocessing is implicit in the trajectory-encoding notation in \cref{sec:method:trajectory}.

Each trajectory token is first mapped to a compact embedding by a single
MLP shared across all RGB transformer blocks. This embedding is computed
once per forward pass. Each block then applies its own learned linear
projection to obtain the modulation parameters described in
\cref{sec:method:trajectory}. Sharing the MLP avoids duplicating
its parameters in every block,
while the separate projections retain block-specific conditioning.
Trajectory conditioning modulates the same parameters as flow-time
conditioning on $s$.
The block-specific projections are initialised to zero, so the added
trajectory modulation is initially zero and preserves the pretrained
backbone's original modulation.

\myparagraph{Ray-local coordinate system and temporal positions.}
\label[supplement]{sec:supp:ray_geometry}
Ray geometry uses each sensor's ego pose at its acquisition time,
composed with its sensor-to-ego extrinsics.

For near-vertical rays satisfying $\|\bm{e}_0\times\bm{d}_i\|_2<10^{-4}$, we set the full ray-local transformation to $\bm{P}_i=\bm{I}_4$ to avoid a degenerate basis. This omits both rotation and translation for that token, while retaining its temporal encoding.

Each latent token receives a representative ray at the spatial centre
of its cell. Temporally, the first latent frame uses frame $0$; subsequent
latent frames use the lower middle frame of successive input-frame blocks.
For the LTX~\cite{hacohen2024ltxvideorealtimevideolatent} $57$-frame sequences, the selected indices are
$0,4,12,20,28,36,44,52$, applied separately to the RGB and paired LiDAR
pose sequences. This is a representative-ray convention rather than an
average over the VAE's temporal receptive field.
Corresponding RGB and LiDAR latent frames share the same temporal
RoPE~\cite{Su_2024} index: acquisition offsets affect their ray geometry but are not
encoded as fractional temporal positions.

\subsection{Joint sampling and guidance}
\label[supplement]{sec:supp:guidance}

We specify how the sampling guidance described in \cref{sec:method:training} combines the conditioning signals, and which signals are used in the ablations in \cref{sec:exps:ablation}.

\myparagraph{Classifier-free guidance.}
Unless explicitly ablated, the final JoLI models use text, first-frame, and LiDAR guidance together at scale $1.5$.
These are combined in a single CFG update~\cite{ho2021classifierfree}: the conditional pass uses the caption, the clean initial RGB latent, and LiDAR-to-RGB attention, while the comparison pass uses the negative text prompt, re-noises the initial RGB latent frame at the current noise level, and disables LiDAR-to-RGB attention.
Trajectory conditioning is retained in both passes.

\myparagraph{Guidance settings for the ablations.}
The ablations in \cref{tab:traj-full}, \cref{tab:lidar}, and \cref{tab:components} use text-only guidance: initial-image conditioning and any intermodal attention remain unchanged between the two passes.
The guidance combinations in \cref{tab:lidar-guidance}~(a) are specified row by row; both architectures in \cref{tab:arch}~(c) use all three forms of guidance.
The RGB-only training baseline uses text-only guidance in the ablations above, and text plus first-frame guidance in \cref{tab:lidar-removal}~(b) and the supplementary comparisons in \cref{tab:rgb-only-quality} and \cref{tab:rgb-only-ade}.

\subsection{LiDAR representation and autoencoder}
\label[supplement]{sec:supp:lidar}

We describe the range-image preprocessing and LiDAR autoencoder used in the joint generation model (\cref{fig:joint_generation}), and the construction of the geometric supervision targets compared in \cref{tab:lidar}.

\myparagraph{Range-image preprocessing.}
For nuScenes~\cite{Caesar_2020_CVPR}, the native grid is $32\times1024$; collisions retain the
nearest return and points closer than $1$\,m are discarded.
Valid range $\rho$ in metres and intensity $\iota$ are normalised as
$(\min(\rho,80)-50)/50$ and $2\iota/255-1$, respectively.
Validity is encoded as $+1$ for returns and $-1$ for empty cells,
whose other channels also receive $-1$.
We upsample vertically by nearest-neighbour replication to preserve
multiple beam rows after spatial compression. For LTX~\cite{hacohen2024ltxvideorealtimevideolatent} on nuScenes~\cite{Caesar_2020_CVPR},
$32\to256$ input rows yield eight latent rows instead of one.
\cref{tab:supp:lidar_vae} gives the input sizes for all variants.

\myparagraph{Front-view pseudo-depth supervision.}
For the Depth variant in \cref{tab:lidar},
OccAny+~\cite{Cao_2026_CVPR} predicts a dense depth map for each frame
from the front-camera training video. The maps are resized bilinearly
from $294\times518$ to the RGB resolution of $448\times768$.
Depth $d$ in metres is normalised as $(d-50)/50$ and clamped to $[-1,1]$.
The single channel is replicated three times and encoded with the frozen
RGB autoencoder, giving the depth branch the same spatial token grid as
RGB. This target is inferred entirely from RGB, without measured LiDAR.

\myparagraph{Frustum LiDAR target (main ablation).}
For the LiDAR-frustum variant in \cref{tab:lidar}, we crop
the measured range image to a $20\times179$ window approximating the
front camera's field of view and retain only range.
For a measured return at range $\rho$ in metres, the encoded value is $(\min(\rho,80)-50)/50$.
Cells without a return receive $+1$, corresponding to $100$\,m.
The crop is resized by
nearest-neighbour interpolation to $448\times768$, replicated across
three channels, and encoded with the frozen RGB autoencoder.
Intermodal attention retains the corresponding LiDAR ray directions.

\myparagraph{Front-only LiDAR panorama (supplementary ablation).}
The Front-only panorama variant in \cref{tab:components} preserves the
panoramic grid and its range, intensity, and validity channels, setting
all three channels outside the frontal window to $-1$ (empty cells).
The masked panorama is upsampled to $256\times1024$ and encoded with
the same adapted LiDAR autoencoder as the full-surround variant,
keeping their representation and token grid identical.
Its $22\times185$ frontal window is slightly wider than the main
ablation's crop.

\myparagraph{Autoencoder adaptation.}
All variants fine-tune the full encoder and decoder of their respective
pretrained VAE with circular azimuth padding, using
\begin{equation*}
  \mathcal{L}_{\mathrm{VAE}}
  = \mathcal{L}_{\mathrm{range}}
  + \mathcal{L}_{\mathrm{intensity}}
  + \mathcal{L}_{\mathrm{validity}}
  + 10^{-6}\mathcal{L}_{\mathrm{KL}}.
\end{equation*}
Range and intensity use L1 errors averaged over ground-truth valid cells.
Validity uses binary cross-entropy with logits over all cells, with a
positive-class weight of $0.38$; a positive output logit denotes a return.
The KL divergence to a standard normal prior is averaged over latent elements.
Training uses AdamW with an effective batch size of $32$, a $1\,000$-step
linear warmup, and cosine learning-rate decay.
\cref{tab:supp:lidar_vae} summarises the variant-specific settings.
The LTX~\cite{hacohen2024ltxvideorealtimevideolatent} variant used for PAI~\cite{nvidia2025physicalaiav} is adapted on sequences from that dataset;
Wan~\cite{wan2025wanopenadvancedlargescale} uses random $17$-frame windows from the $57$-frame nuScenes~\cite{Caesar_2020_CVPR} clips.

\begin{table}[htbp]
  \centering
  \footnotesize
  \setlength{\tabcolsep}{2pt}
  \renewcommand{\arraystretch}{1.2}
  \begin{adjustbox}{max width=\columnwidth}
  \begin{tabular}{@{}lccc@{}}
    \hline
    & \multicolumn{2}{c}{LTX-Video 0.9.5~\cite{hacohen2024ltxvideorealtimevideolatent}} & Wan2.1~\cite{wan2025wanopenadvancedlargescale} \\
    \hline
    VAE training data & nuScenes~\cite{Caesar_2020_CVPR} & PAI~\cite{nvidia2025physicalaiav} & nuScenes~\cite{Caesar_2020_CVPR} \\
    Input resolution & $256\times1024$ & $256\times1024$ & $64\times1024$ \\
    Frames per training sample & $57$ & $57$ & $17$ \\
    Optimiser steps & $9\,000$ & $15\,000$ & $9\,000$ \\
    Peak learning rate & $5\times10^{-5}$ & $3\times10^{-5}$ & $5\times10^{-5}$ \\
    \hline
  \end{tabular}
  \end{adjustbox}
  \caption{LiDAR VAE adaptation settings.}
  \label{tab:supp:lidar_vae}
\end{table}

\subsection{Noise schedule}
\label[supplement]{sec:supp:noise_schedule}

We specify the flow-time sampling distributions and the Euler integration grid used for training and inference in \cref{sec:method:training}.

\myparagraph{Training.}
For LTX~\cite{hacohen2024ltxvideorealtimevideolatent}, we reuse the shifted logit-normal timestep sampler provided by
LTX-Video-Trainer~\cite{hacohen2024ltxvideorealtimevideolatent}.
We draw a noise coefficient $\sigma$ and convert it to the flow-time convention,
$s=1-\sigma$. For a stream containing $L$ latent tokens,
\begin{equation*}
  \begin{aligned}
    \sigma &= \operatorname{sigmoid}(\xi+\mu(L)),\\
    \xi &\sim \mathcal{N}(0,1),\\
    \mu(L) &= 0.95+\frac{2.05-0.95}{4096-1024}(L-1024).
  \end{aligned}
\end{equation*}
The reference training recipe mixes four regimes: a shared flow time
for both modalities (probability $0.3$), clean RGB with noisy LiDAR
($0.3$), clean LiDAR with noisy RGB ($0.3$), and independently drawn
times ($0.1$). In the shared regime, both streams use the RGB draw;
otherwise, each noisy stream uses its own draw. Clean conditioning
corresponds to $s=1$ and is excluded from the velocity loss.
Wan~\cite{wan2025wanopenadvancedlargescale} uses the same mixture with fixed logit-normal shifts of $1.546$
for RGB and $1.317$ for LiDAR, independent of token count.

\myparagraph{Inference.}
We reuse the linear-quadratic inference schedule from the LTX-Video
implementation~\cite{hacohen2024ltxvideorealtimevideolatent} for both
backbones, with $K=50$ Euler steps.
Let $\eta_k=k/K$ for $k=0,\ldots,K$, and $\eta_{\mathrm{mid}}=0.025$.
In our paper's convention, the integration grid is
\begin{equation*}
  s_k=
  \begin{cases}
    2\eta_{\mathrm{mid}} \eta_k, & 0\leq \eta_k\leq\tfrac12,\\
    2\eta_{\mathrm{mid}} \eta_k+(1-2\eta_{\mathrm{mid}})(2\eta_k-1)^2, & \tfrac12<\eta_k\leq1.
  \end{cases}
\end{equation*}
Thus $s_0=0$, $s_{25}=0.025$, and $s_{50}=1$; the first half of
the steps is concentrated near the noise endpoint.
The implementation uses the equivalent descending grid
$\sigma_k=1-s_k$, without an additional shift.
For the joint latent state
$\hat{\bm{z}}_k=(\hat{\bm{z}}_{\mathrm{rgb},k},
\hat{\bm{z}}_{\mathrm{lid},k})$, each update is
\begin{equation*}
  \hat{\bm{z}}_{k+1}
  =\hat{\bm{z}}_k+(s_{k+1}-s_k)
    \bm{v}_{\mathrm{guided}}(\hat{\bm{z}}_k,s_k),
\end{equation*}
with conditioning arguments omitted for brevity.

\subsection{Multi-view training and conditioning}
\label[supplement]{sec:supp:multiview}

We detail the six-camera data preparation, inter-camera attention, and fine-tuning recipe used for the multi-view generation experiment in \cref{sec:exps:mw}.

\begin{figure*}[t]
  \centering
  \includegraphics[width=\textwidth]{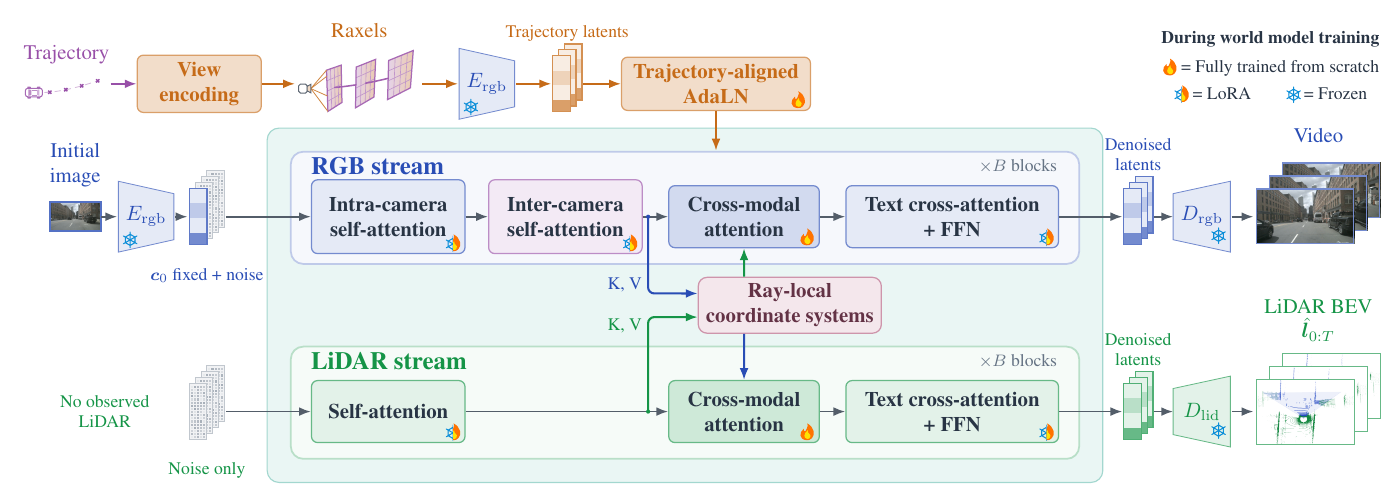}
  \caption{\textbf{Multi-camera architecture.}
  The RGB stream applies intra-camera self-attention followed by inter-camera self-attention (purple).
  The remaining components follow \cref{fig:joint_generation}; all camera views share the RGB-stream weights and a single LiDAR stream.}
  \label{fig:supp:multicamera_architecture}
\end{figure*}

\myparagraph{Data and conditioning.}
We use $6\,106$ complete nuScenes~\cite{Caesar_2020_CVPR} six-view clips,
each containing $57$ frames at $12$\,Hz and $448\times768$, paired with
one $360^{\circ}$ LiDAR sequence. Views are synchronised to the
front-camera timeline by nearest-image selection, retaining their
acquisition poses. RGB and raxel sequences are encoded per camera
using its calibration in the common initial ego frame. All views share
the front-camera caption. Inference conditions on one initial RGB
image per view.

\myparagraph{Architecture.}
Camera views share RGB-stream weights, with self-attention and text
conditioning applied independently per view. Inter-camera attention
uses the same ray-based positional encoding as intermodal attention
and connects each view to itself and its two cyclic neighbours at
latent times $t-1,t,t+1$, clipped at sequence boundaries. Its projections
are initialised from RGB self-attention and adapted with rank-$512$
LoRA~\cite{hu2022lora}, with an initial residual gate of $0.05$.
Intermodal attention densely connects all views to the shared LiDAR stream.

\myparagraph{Adaptation.}
Starting from the $30\,000$-step single-camera \oursltx checkpoint trained
with intermodal drop, we fine-tune for $10\,000$ additional steps with a
fresh AdamW optimiser: $200$ warmup steps to $5\times10^{-5}$, followed
by linear decay to $5\times10^{-6}$. Training uses an effective batch of
$32$ six-view examples across eight GPUs, four accumulation steps,
bfloat16 and ZeRO-2. Other training and sampling settings follow the
single-camera recipe.

\subsection{Evaluation metrics}
\label[supplement]{sec:supp:evaluation}

We detail the metrics introduced in \cref{sec:exps:setup}, the evaluation protocols for single-view, multi-view, and LiDAR generation in \cref{sec:exps:sota}, and the normalized FD score used in \cref{sec:exps:ablation}.

\myparagraph{Trajectory adherence.}
We measure trajectory adherence using average displacement error (ADE),
\begin{equation*}
  \mathrm{ADE}=\frac{1}{N(T+1)}
  \sum_{n=1}^{N}\sum_{t=0}^{T}
  \|\hat{\bm{p}}_{n,t}-\bm{p}_{n,t}\|_2,
\end{equation*}
where $N$ is the number of clips, $T+1$ is the number of frames, and
$\hat{\bm{p}}_{n,t}$ and $\bm{p}_{n,t}$ are the recovered and target
ego positions in the ground plane, respectively. Both trajectories are
expressed relative to the initial ego pose. We recover trajectories
from generated RGB videos using OccAny+~\cite{Cao_2026_CVPR}.
No rotation, translation, or scale alignment is applied before computing
ADE, which is reported in metres.

\myparagraph{Reference sets and preprocessing.}
On nuScenes~\cite{Caesar_2020_CVPR}, the training reference contains $1\,348$ selected clips,
matching the validation set size.
Real references are exported at the generated videos' resolution and
cadence using the same video-writing pipeline, and both sets undergo
the same feature-extraction preprocessing.
For the standard JoLI nuScenes~\cite{Caesar_2020_CVPR} evaluation, this grid is
$448\times768$ at $12$\,Hz.

\myparagraph{FID.}
FID~\cite{NIPS2017_8a1d6947} extracts $2\,048$-dimensional Inception-v3~\cite{szegedy2016rethinking}
features from every evaluated frame, including the initial image, using
\texttt{inception-2015-12-05}. Frames on the generator's grid are resized
and centre-cropped to $256\times448$ with antialiased bicubic interpolation;
the evaluator then resizes to $299\times299$ and normalises its inputs.

\myparagraph{FVD.}
FVD~\cite{unterthiner2019fvd} extracts one $400$-dimensional feature vector
per video using the Kinetics-400 I3D~\cite{carreira2017quovadis} TorchScript
evaluator. It uses the full evaluated prefix ($57$ frames for standard
nuScenes~\cite{Caesar_2020_CVPR} ablations). Frames on the generator's grid
are resized and centre-cropped to $224\times224$ with antialiased bicubic
interpolation, followed by the evaluator's input rescaling.

\myparagraph{cd-FVD.}
Content-Debiased FVD~\cite{Ge_2024_CVPR} uses the \texttt{cd-fvd} evaluator
with VideoMAE-v2~\cite{wang2023videomaev2} ViT-g
(\texttt{vit\_g\_hybrid\_pt\_1200e\_ssv2\_ft}). Each single-camera clip
contributes one $16$-frame window, with an offset determined by its identifier
and seed $42$, shared by real and generated clips. Frames are resized and
centre-cropped to $224\times224$ with antialiased bilinear interpolation.
The shortest multi-view horizon uses the first nine frames per camera.

\myparagraph{FDD.}
FDD~\cite{NEURIPS2023_0bc795af} uses raw $1\,024$-dimensional DINOv2~\cite{oquab2024dinov}
ViT-L/14 CLS embeddings from every evaluated frame, without L2 normalisation.
Images are resized directly to $224\times224$ with antialiased bicubic
interpolation, clamped to $[0,1]$, and normalised using ImageNet~\cite{5206848}
statistics. Feature extraction uses bfloat16 for both real and generated images.

\myparagraph{Fr\'echet estimation and FD aggregation.}
For each feature space, we estimate the empirical mean and covariance
over the real and generated feature sets and compute
\begin{equation*}
  \mathrm{FD}_{\phi}
  =\|\bm{\mu}_{\mathcal G}-\bm{\mu}_{\mathcal V}\|_2^2
  +\operatorname{tr}\!\left(
    \bm{\Sigma}_{\mathcal G}+\bm{\Sigma}_{\mathcal V}
    -2(\bm{\Sigma}_{\mathcal G}\bm{\Sigma}_{\mathcal V})^{1/2}
  \right).
\end{equation*}
These are distances between feature distributions, not averages of
paired image or clip distances. The aggregate FD score is the arithmetic
mean of the four distances normalised by their respective
training-validation distances~\cite{yang2026representationfrechetlossvisual}:
\begin{equation*}
  \mathrm{FD} = \frac{1}{4}\sum_{i=1}^{4}
  \frac{\mathrm{FD}_{\phi_i}(\mathcal{G},\mathcal{V})}
       {\mathrm{FD}_{\phi_i}(\mathcal{T},\mathcal{V})},
\end{equation*}
where $\mathcal{G}$ denotes generated clips, and $\mathcal{T}$ and
$\mathcal{V}$ are the real training and validation references.
The four feature extractors $\phi_i$ are Inception-v3~\cite{szegedy2016rethinking}, I3D~\cite{carreira2017quovadis},
VideoMAE-v2~\cite{wang2023videomaev2}, and DINOv2~\cite{oquab2024dinov}.
Each denominator uses the same feature extractor and preprocessing as
its numerator. FID, FVD, cd-FVD, and FDD in the comparison tables are
reported without this normalisation. Evaluation sizes and horizons are
given in the corresponding tables.

\myparagraph{Multi-view aggregation.}
Each camera video is treated as an independent clip in a single feature
pool, rather than averaging six separately computed distances or
scoring a spatial montage. Thus the $150$ six-view examples in
\cref{tab:multiview-comparison} yield $900$ camera clips per horizon.
These metrics assess the distribution of individual views; they do not
directly measure consistency between cameras.

\myparagraph{LiDAR distributional metrics.}
We compute MMD and JSD with LaGen's evaluation code~\cite{DBLP:journals/corr/abs-2511-21256}.
Scans are projected into $100\times100$ BEV point-count histograms over
$[-50,50]^2$\,m. MMD compares individually normalised scan histograms
using a Gaussian kernel with bandwidth $0.5$ and the matrix spectral norm,
following the released implementation. The reported value is the biased
squared MMD estimate, including diagonal terms. For normalised real
histograms $H_1,\ldots,H_n$ and generated histograms $G_1,\ldots,G_m$,
\begin{equation*}
\begin{aligned}
\mathrm{MMD}_{\mathrm{reported}}
&=\frac{1}{n^2}\sum_{i,i'=1}^{n} k(H_i,H_{i'})
 +\frac{1}{m^2}\sum_{j,j'=1}^{m} k(G_j,G_{j'})\\
&\quad-\frac{2}{nm}\sum_{i=1}^{n}\sum_{j=1}^{m} k(H_i,G_j),\\
k(A,B)&=\exp\!\left(-\frac{\|A-B\|_{\mathrm{op}}^2}{2(0.5)^2}\right),
\end{aligned}
\end{equation*}
where $\|\cdot\|_{\mathrm{op}}$ denotes the matrix spectral norm.
JSD compares histograms
summed over all scans and then normalised; the implementation returns the
square root of the Jensen--Shannon divergence. For the resulting
flattened distributions $p,q$, with $u=(p+q)/2$,
\begin{equation*}
\mathrm{JSD}_{\mathrm{reported}}
=\sqrt{\tfrac12 D_{\mathrm{KL}}(p\|u)+\tfrac12 D_{\mathrm{KL}}(q\|u)},
\end{equation*}
using natural logarithms. Tables scale MMD by $10^4$
and JSD by $10^2$. Evaluation sizes and scan horizons are detailed in
\cref{sec:supp:lidar_horizon}.

\input{tables/supp_components}

\myparagraph{LiDAR temporal consistency.}
We use LiDARCrafter's evaluation code~\cite{Liang_Liu_Yang_Lu_Li_Kong_Zhao_Ooi_2026}
on sequences sampled at $0.5$\,s intervals, discarding points within
$0.2$\,m of the sensor. TTCE compares the translation estimated by
point-to-point ICP~\cite{Besl_1992} (identity initialisation, $2$\,m correspondence threshold)
with the relative translation from sensor poses. It averages absolute
errors over the three translation components and is reported in metres
at gaps of $1.5$ and $2$\,s. For scan pair $(a,b)$,
\begin{equation*}
\mathrm{TTCE}_{a,b}
=\frac{1}{3}\left\|\widehat{\bm{t}}^{\mathrm{ICP}}_{a\to b}
-\bm{t}^{\mathrm{pose}}_{a\to b}\right\|_1.
\end{equation*}
CTC transforms both scans into a common
frame using their sensor poses, then averages the two directional mean
squared nearest-neighbour distances. For transformed point sets $P_a,P_b$,
\begin{equation*}
\begin{aligned}
\mathrm{CTC}_{a,b}
&=\frac{1}{2|P_a|}\sum_{\bm{x}\in P_a}
\min_{\bm{y}\in P_b}\|\bm{x}-\bm{y}\|_2^2\\
&\quad+\frac{1}{2|P_b|}\sum_{\bm{y}\in P_b}
\min_{\bm{x}\in P_a}\|\bm{y}-\bm{x}\|_2^2.
\end{aligned}
\end{equation*}
It is reported in m$^2$ at gaps of
$0.5$, $1$, $1.5$, and $2$\,s. For each gap, scores are averaged over all
valid scan pairs across sequences; lower values are better for both metrics.

\section{Complementary ablation experiments}
\label[supplement]{sec:supp:ablations}

\subsection{Ablation of model components}

\cref{tab:components} extends the geometric-supervision ablation in \cref{tab:lidar}.
Adapting the autoencoder to LiDAR improves both generation quality and trajectory adherence (\cref{tab:components}~(a)).
To isolate the effect of coverage, we encode front-only and full-surround LiDAR with the same adapted autoencoder.
Full-surround coverage improves generation quality and reduces trajectory error, especially on turns (\cref{tab:components}~(b)).

The $(\mathbf{d},t)$-RoPE variant applies rotary positional encoding~\cite{Su_2024}
to the three ray-direction components and the temporal index, whereas
the ray-local coordinate system follows the construction in
\cref{sec:method:attention}.
Both ray-based encodings outperform the token-grid baseline across all metrics (\cref{tab:components}~(c)).
We prioritize adherence to challenging trajectories and therefore favor the ray-local coordinate system, which yields the lowest ADE on turns.

Of the LiDAR loss weights tested, the intermediate weight gives the best generation quality and trajectory adherence (\cref{tab:components}~(d)).

\subsection{RGB-only inference after joint training}
\label[supplement]{sec:supp:rgb-only}

\cref{tab:rgb-only-quality,tab:rgb-only-ade} extend the RGB-only inference
ablation in \cref{tab:lidar-removal}~(b) to additional datasets and model variants.
\cref{tab:rgb-only-quality} compares joint and RGB-only inference on
nuScenes~\cite{Caesar_2020_CVPR} and Waymo~\cite{Sun_2020_CVPR}. On nuScenes, both backbones retain much of their generation quality with the LiDAR branch disabled, although joint inference generally yields better scores.
For \ourspai{}, joint inference improves FID and FDD on nuScenes, while RGB-only inference yields lower FVD and cd-FVD.
On Waymo, joint inference improves all four metrics.

\input{tables/rgb_only_quality}

\cref{tab:rgb-only-ade} compares trajectory adherence on the nuScenes
validation set. Removing the LiDAR branch increases ADE for each jointly
trained model. The nuScenes-trained LTX and Wan variants nevertheless
retain lower ADE than the RGB-only training baseline.

\input{tables/rgb_only_ade}

\subsection{Sensitivity to generation seed}

To assess how generation seed affects the metrics reported in \cref{sec:exps}, we evaluate \oursltx on the same $1\,348$ nuScenes validation clips using three generation seeds ($42$, $43$, and $44$).
The trained checkpoint, conditioning inputs, guidance scale ($1.5$), and evaluation settings remain fixed; only the noise used for generation changes.
\cref{tab:supp:generation_seeds} summarizes the mean and sample standard deviation of each metric across the three runs, with each metric computed separately on the full validation set.

\input{tables/generation_seeds}

\subsection{Trajectory adherence on straight paths and turns}
\label[supplement]{sec:supp:curvature}

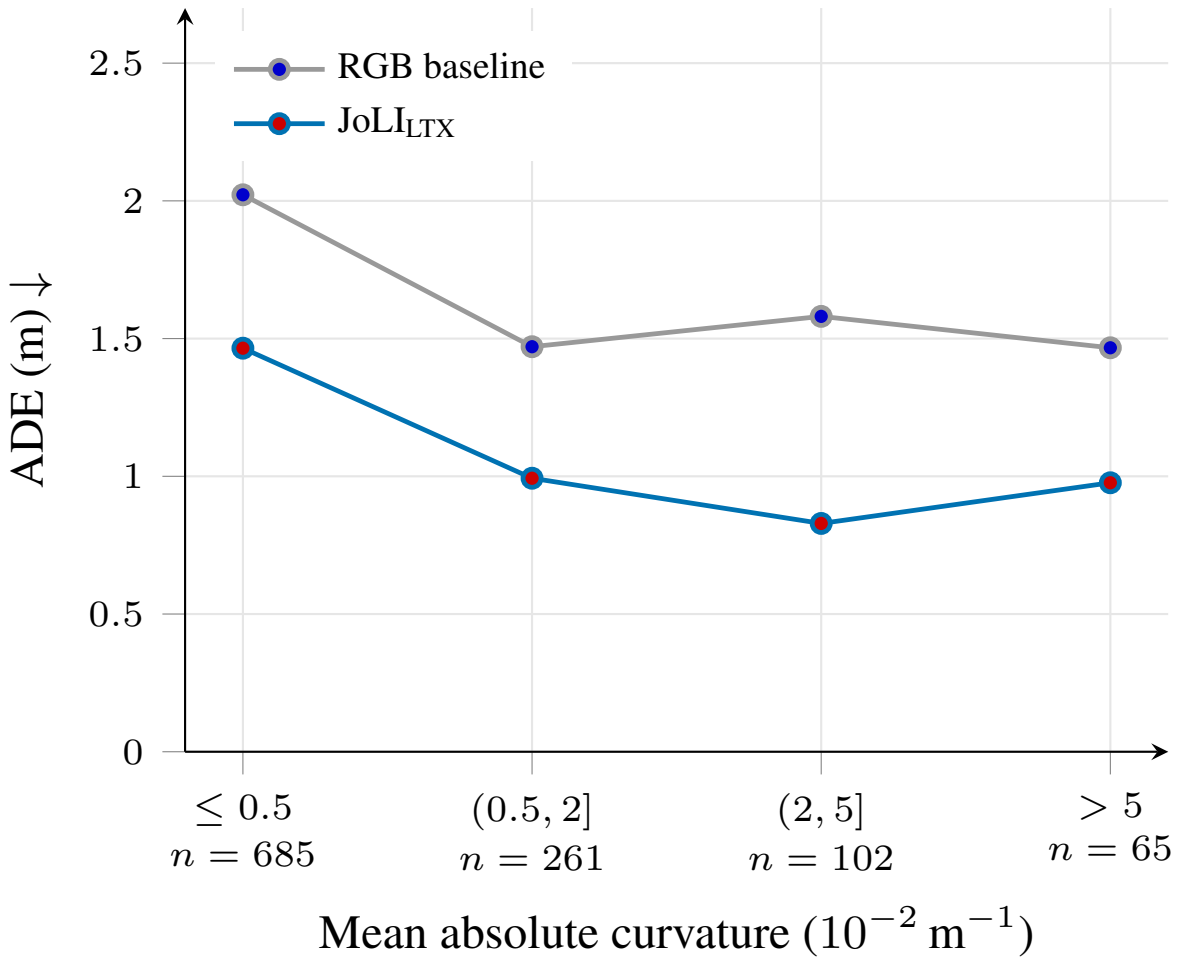
\begin{figure}[t]
    \centering
    \input{figures/curvature_ade}
    \caption{\textbf{Trajectory adherence by curvature.}
    Mean ADE by ground-truth curvature interval. Counts below each interval indicate the number of clips. We exclude 235 clips in which the ego vehicle travels less than 5 m.}
    \label{fig:curvature_ade}
\end{figure}

We break down the comparison between the RGB-only training baseline and joint RGB--LiDAR inference in \cref{tab:lidar-removal}~(b) by ground-truth trajectory curvature. \oursltx's ADE is lower than the RGB baseline's in all four curvature intervals, with the largest gap in the third interval (\cref{fig:curvature_ade}).
Curvature measures absolute heading change per unit arc length on ground-truth paths sampled approximately every $2$\,m; clips travelling less than $5$\,m are excluded.

\subsection{Trajectory adherence with MapAnything}
\label[supplement]{sec:supp:trajectory-recovery}

We repeat the counterfactual trajectory-adherence evaluation in \cref{tab:ade-comparison} using MapAnything~\cite{keetha2026mapanything}
instead of OccAny+~\cite{Cao_2026_CVPR} to recover trajectories from the same generated videos.
Both estimators use the same starting points, driving commands, and evaluation timestamps for each model.
For GEM~\cite{Hassan_2025_CVPR}, Vista~\cite{NEURIPS2024_a6a066fb}, and UniFuture~\cite{DBLP:conf/icra/LiangZZTFLZDTB26}, we compute planar ADE over 47 frames at 10 Hz (0--4.6 s), interpolating the target trajectory to the frame timestamps.
No scale alignment is applied.
\cref{tab:ade-comparison-mapanything} reports the results.
JoLI achieves the lowest mean ADE among the evaluated methods on both
nuScenes~\cite{Caesar_2020_CVPR} and Waymo~\cite{Sun_2020_CVPR} with either trajectory-recovery model.

\input{tables/supp_ade_mapanything}

\subsection{Depth alignment between RGB and LiDAR}
\stephane{To quantify the RGB--LiDAR agreement illustrated in \cref{fig:rgb_lidar_consistency}, we project generated LiDAR points into the front camera and compare their camera-axis depths with OccAny+~\cite{Cao_2026_CVPR} predictions from the generated RGB clip.
Projection accounts for camera calibration, sensor poses, cropping, and resizing to the $294\times518$ depth grid; when several returns occupy a pixel, only the nearest is retained.
Evaluation uses valid projected depths between $0.1$ and $80$\,m, without scale alignment or rejection based on depth disagreement; pixels without a LiDAR return do not contribute.
For predicted depth $d$ and projected LiDAR depth $z$, absolute relative error (AbsRel) averages $|d-z|/z$, while $\delta_1$ measures the fraction satisfying $\max(d/z,z/d)<1.25$.
\cref{tab:rgb_lidar_depth_consistency} also reports mean absolute depth error (L1), defined as the average of $|d-z|$, and root mean squared error (RMSE) in metres.
Each metric is computed per frame, averaged over all 57 frames of each clip, including the initial RGB conditioning frame, and then averaged equally across clips.
These scores measure agreement with a depth estimator rather than ground-truth geometric accuracy; the real RGB--LiDAR reference provides context for the disagreement observed on generated pairs.}

\stephane{For both JoLI variants, the mean absolute discrepancy between projected LiDAR and depth estimated from RGB is close to that observed on real sensor pairs (\cref{tab:rgb_lidar_depth_consistency}).
The two modalities agree more closely for \ourswan{} than for \oursltx{} across all four metrics.
For context, in a separate nuScenes depth evaluation, Rim et al.\footnote{\label{fn:rim-depth}Patrick Rim et al., \emph{Radar-Guided Polynomial Fitting for Metric Depth Estimation}, CVPR 2026, \href{https://openaccess.thecvf.com/content/CVPR2026/supplemental/Rim_Radar-Guided_Polynomial_Fitting_CVPR_2026_supplemental.pdf}{Supplementary Material}, Table 1.} report RMSEs of $4.89$\,m for UniDepth\footnote{\label{fn:unidepth}Luigi Piccinelli et al., \href{https://openaccess.thecvf.com/content/CVPR2024/html/Piccinelli_UniDepth_Universal_Monocular_Metric_Depth_Estimation_CVPR_2024_paper.html}{\emph{UniDepth: Universal Monocular Metric Depth Estimation}}, CVPR 2024.} and $6.60$\,m for Depth Pro.\footnote{\label{fn:depth-pro}Aleksei Bochkovskii et al., \href{https://proceedings.iclr.cc/paper_files/paper/2025/hash/bc8b2058fd96978a4146f18298cb2d39-Abstract-Conference.html}{\emph{Depth Pro: Sharp Monocular Metric Depth in Less Than a Second}}, ICLR 2025.}
The $5.17$--$6.01$\,m RMSE of our generated front-view pairs is of a similar magnitude.}

\input{tables/rgb_lidar_depth_consistency}

\subsection{LiDAR generation across horizons}
\label[supplement]{sec:supp:lidar_horizon}

We extend the LiDAR generation benchmark in \cref{tab:lidar-bev-sota} by evaluating MMD and JSD at multiple forecast horizons.

\begin{figure*}[t]
  \centering
  \begin{minipage}{0.48\textwidth}
    \centering
    \input{figures/lidar_mmd_horizons}
  \end{minipage}\hfill
  \begin{minipage}{0.48\textwidth}
    \centering
    \input{figures/lidar_jsd_horizons}
  \end{minipage}
  \caption{\textbf{LiDAR MMD and JSD across evaluation horizons.}
  Each point compares $1\,000$ generated scans with measured reference scans on nuScenes~\cite{Caesar_2020_CVPR}.
  All three variants generate without initial LiDAR.}
  \label{fig:supp:lidar_mmd_horizons}
\end{figure*}
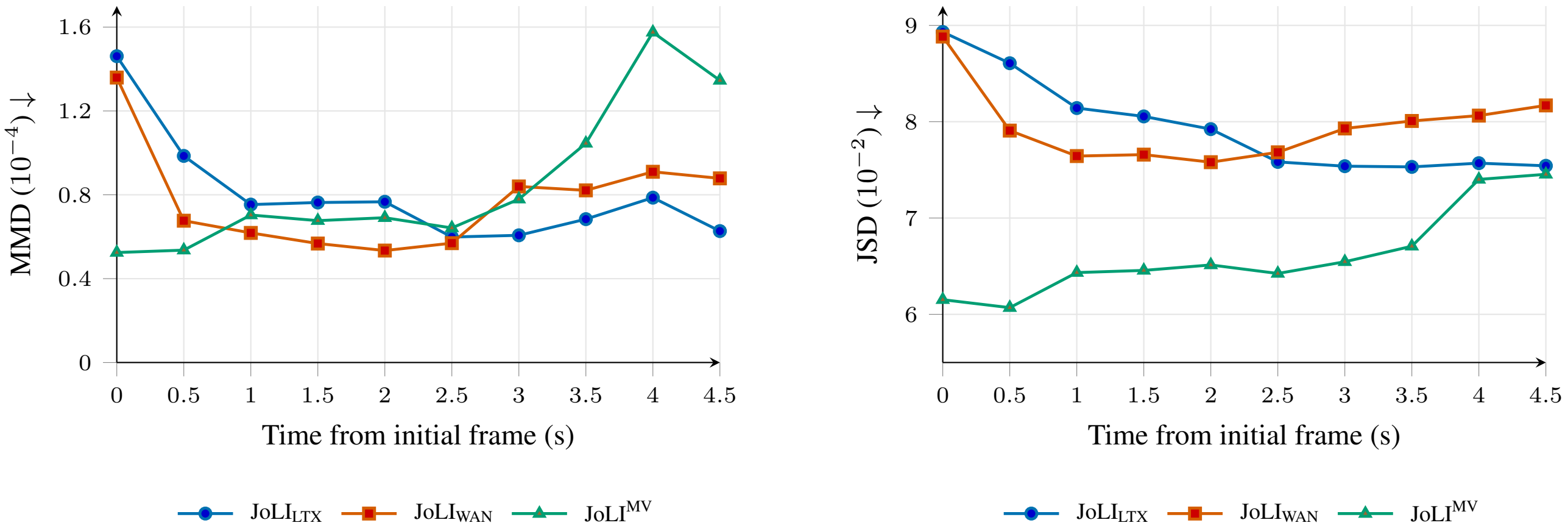

For the benchmark, MMD and JSD are computed on $5\,000$ scans, while temporal consistency is evaluated on $1\,000$ sequences. The MMD and JSD curves in \cref{fig:supp:lidar_mmd_horizons} use $1\,000$ scans per evaluation horizon.

Each point evaluates scans at the indicated time, rather than accumulating scans over the preceding interval.

The initial decrease in MMD and JSD for \oursltx and \ourswan is consistent with their limited visual context: the initial front-camera image does not reveal the scene beside or behind the vehicle. As the vehicle moves forward, previously visible regions enter the lateral and rear sectors, allowing temporal context to support the generated LiDAR scans beyond the current front view. In contrast, \oursmw receives initial images from all six cameras, providing surround-view context from the outset. Its lower initial errors and their subsequent increase are consistent with this initial coverage advantage and growing uncertainty over the prediction horizon.

\section{Compared methods}
\label[supplement]{sec:supp:competitors}

\cref{tab:supp-baselines} summarizes the publication venues, backbones, training data, parameter counts, and native generation formats of the methods compared in \cref{sec:exps:sota}.
Training data include documented visual-tokenizer pretraining; world-model and tokenizer parameter counts are reported separately.
The table distinguishes native generation windows from the evaluation protocols described in \cref{sec:supp:evaluation}.

For MAD~\cite{Rahimi_2026_CVPR}, we count one LTX-Video backbone for motion forecasting and one for video synthesis, for a total of 3.85\,B world-model parameters. The shared VAE is counted once in the tokenizer column.
For \oursltx and \ourswan, we count one backbone per modality plus the learned modules for trajectory conditioning and cross-modal attention, giving 5.05\,B and 3.62\,B world-model parameters, respectively.
These counts for MAD and both JoLI variants treat the LoRA updates as merged into the backbone matrices.

At inference, each JoLI variant keeps a single copy of its frozen backbone in GPU memory. RGB tokens use the RGB LoRA adapter and LiDAR tokens use the LiDAR adapter on the same backbone weights.
Including both adapters and the additional learned modules, \oursltx holds 4.36\,B world-model parameters in memory and \ourswan holds 3.28\,B.
Peak GPU memory during generation is 19.39\,GiB for \oursltx and 17.64\,GiB for \ourswan, compared with 21.25\,GiB for GEM~\cite{Hassan_2025_CVPR} and 21.01\,GiB for MAD (\cref{tab:generation-cost}).
Although \oursmw{} requires about 20\% fewer FLOPs per clip than \ourswan{}, generation takes 8\% longer.
The added inter-camera attention module runs in sequence with intermodal attention, and the decoder processes the six RGB views one at a time, which can explain this behaviour.

Comparing driving world models is challenging due to differences in evaluation protocols, conditioning information, and generation settings. In particular, Epona~\cite{Zhang_2025_ICCV}, Orbis~\cite{mousakhan2025overcoming}, and Orbis 2~\cite{mittal2026orbis2hierarchicalworld} condition on multiple observed frames, providing additional information about object and ego-vehicle motion that is unavailable from a single image. Generation frame rates are relatively consistent across most methods, with GEM~\cite{Hassan_2025_CVPR}, Vista~\cite{NEURIPS2024_a6a066fb}, Orbis 2~\cite{mittal2026orbis2hierarchicalworld}, and UniFuture~\cite{DBLP:conf/icra/LiangZZTFLZDTB26} operating at $10$ FPS and \ours at $12$ FPS. In contrast, MAD~\cite{Rahimi_2026_CVPR} generates videos at a substantially higher rate of $24$ FPS. Whenever feasible, we also reproduce results under a unified evaluation protocol, as in our ADE evaluation. %

\input{tables/supp_baselines_technical_details}

\section{Generation time, peak GPU memory, and FLOPs}
\label[supplement]{sec:supp:efficiency}

We report generation costs for selected methods from the comparisons in \cref{sec:exps:sota} and for the inference and architecture variants ablated in \cref{tab:ablation-vertical}.

We measure generation on a single NVIDIA A100 PCIe 40\,GB GPU,
with a batch size of one. Times are averaged over five generations of
the same clip, after two warm-up generations that are excluded from
the measurements. Peak memory is the maximum PyTorch-allocated GPU
memory observed across these five repetitions.
Timing includes conditioning encoding, denoising, and RGB decoding,
but excludes model loading and video-file writing. For models with a
LiDAR branch, LiDAR latents are denoised but not decoded.
MAD~\cite{Rahimi_2026_CVPR} timing includes both its forecasting and synthesis stages.

In \cref{tab:generation-cost}, total FLOPs count matrix multiplications, convolutions, and attention executed during one complete generation, with two operations per multiply-add.
The count includes conditioning encoders, all denoising and classifier-free guidance passes, intermediate re-encoding, and RGB decoders.
Elementwise operations, model loading, and file operations are excluded; input captions are provided rather than generated.
Each model uses its actual inference token grids, including conditioning tokens and all active modalities and camera views, with 50 sampling steps per window or stage.
GEM~\cite{Hassan_2025_CVPR} and Vista~\cite{NEURIPS2024_a6a066fb} include both 25-frame windows of their 47-frame rollout.
MAD includes ego-motion rendering, forecasting, and video synthesis.
For models with a LiDAR branch, the count includes LiDAR denoising but no LiDAR decoding.

\input{tables/generation_cost}

RGB-only inference approximately halves generation time relative to
joint \oursltx inference.
In our benchmark, the inactive LiDAR weights remain on the GPU in LiDAR-off mode.
Both modes reach the same measured peak GPU memory (\cref{tab:generation-cost}).
The single-branch model uses less peak memory than \oursltx, but does
not reduce generation time: sharing transformer weights still requires
processing both modalities. Multi-view generation produces six camera
sequences, while the other configurations produce one.
The resolutions and sequence lengths in \cref{tab:generation-cost}
differ across methods, so the reported times and FLOPs describe their respective
generation configurations rather than an equal-workload comparison.

\section{More qualitative results}
\label[supplement]{sec:supp:rgb_lidar_consistency}

\subsection{Comparison with other driving world models}

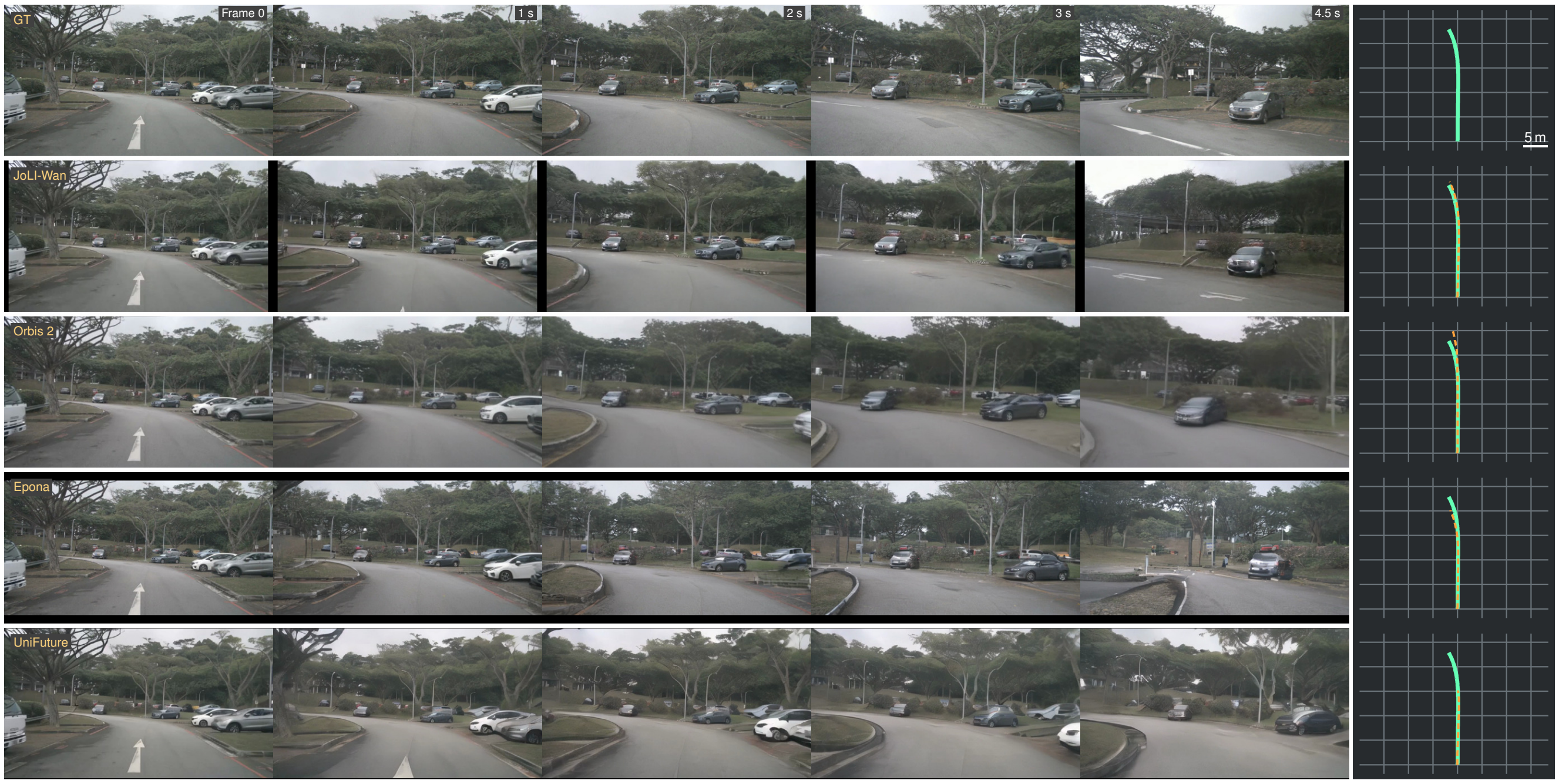
\begin{figure*}[t]
  \centering
  \input{figures/qualitative/competitors/layout_nuscenes}
  \caption{\textbf{Qualitative comparison on nuScenes.}
  A turning sequence conditioned on the ground-truth trajectory.
  Rows show the real video, \ourswan, Orbis 2, Epona, and UniFuture. The first five columns show frames at 0, 1, 2, 3, and 4.5 seconds.
  The last column shows the recorded ego trajectory (solid green) in every row. Each model row also shows the OccAny+ estimate from its generated video (dashed orange).
  The trajectories are viewed from above over the same interval, with forward pointing up and grid lines spaced 5\,m apart.}
  \label{fig:supp:competitors_nuscenes}
\end{figure*}

\begin{figure*}[t]
  \centering
  \input{figures/qualitative/competitors/layout_waymo}
  \caption{\textbf{Qualitative comparison on Waymo.}
  A turning sequence conditioned on the ground-truth trajectory.
  Rows show the real video, \ourspai, Orbis 2, Epona, and UniFuture. The first five columns show frames at 0, 1, 2, 3, and 4.5 seconds.
  The last column shows the recorded ego trajectory (solid green) in every row. Each model row also shows the OccAny+ estimate from its generated video (dashed orange).
  The trajectories are viewed from above over the same interval, with forward pointing up and grid lines spaced 5\,m apart.}
  \label{fig:supp:competitors_waymo}
\end{figure*}
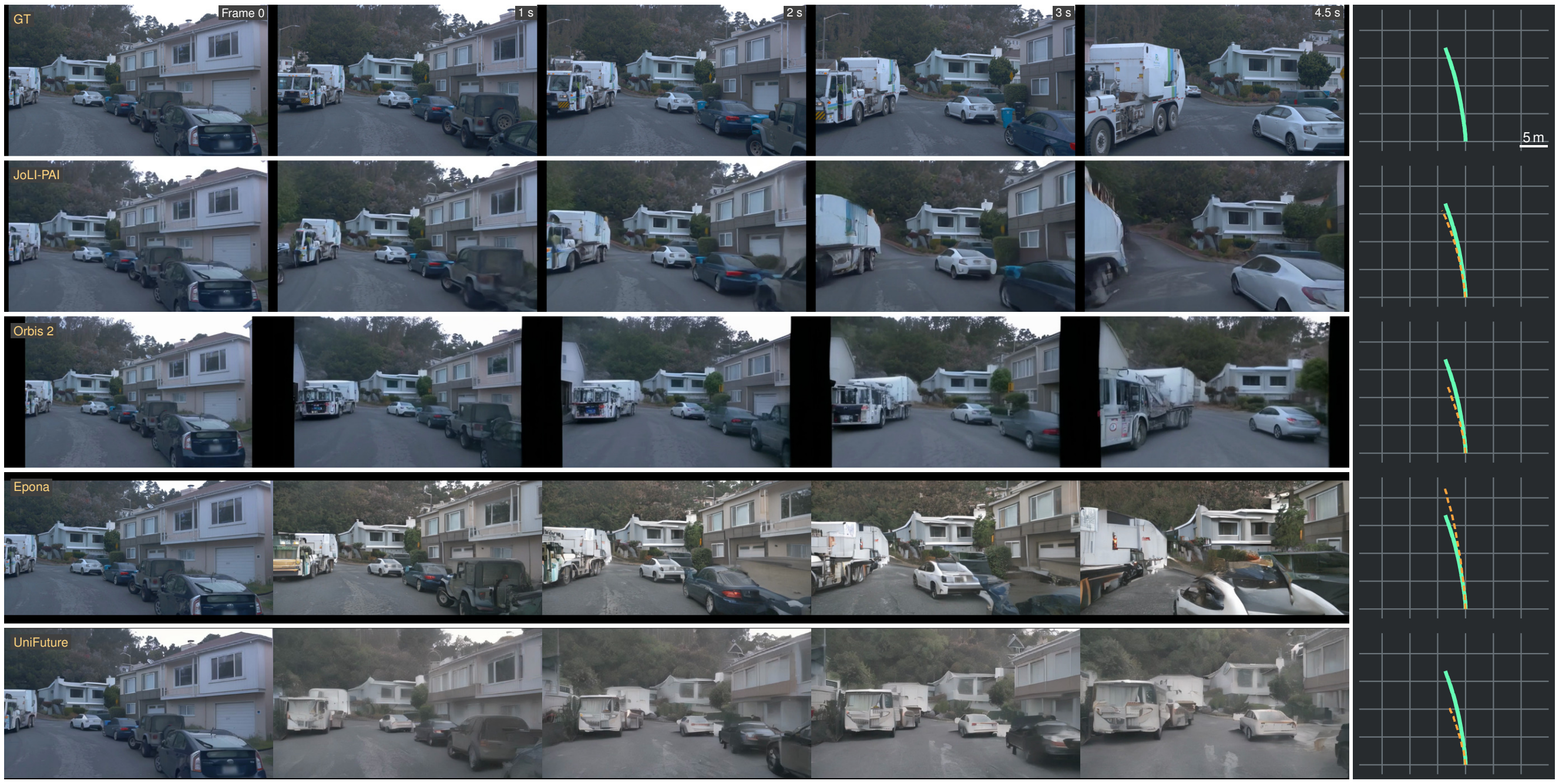

\cref{fig:supp:competitors_nuscenes} and \cref{fig:supp:competitors_waymo} illustrate the original-trajectory setting of the counterfactual benchmark in \cref{tab:ade-comparison}. They compare \ourswan and \ourspai with Orbis 2~\cite{mittal2026orbis2hierarchicalworld}, Epona~\cite{Zhang_2025_ICCV}, and UniFuture~\cite{DBLP:conf/icra/LiangZZTFLZDTB26} on nuScenes~\cite{Caesar_2020_CVPR} and Waymo~\cite{Sun_2020_CVPR}, respectively.
Both examples come from the 100-clip turning evaluation.
The real video appears in the first row, followed by the four generated sequences at matching elapsed times.

\subsection{Counterfactual trajectories}
\label{sec:supp:counterfactual-trajectories}

\begin{figure*}[t]
  \centering
  \includegraphics[width=\textwidth]{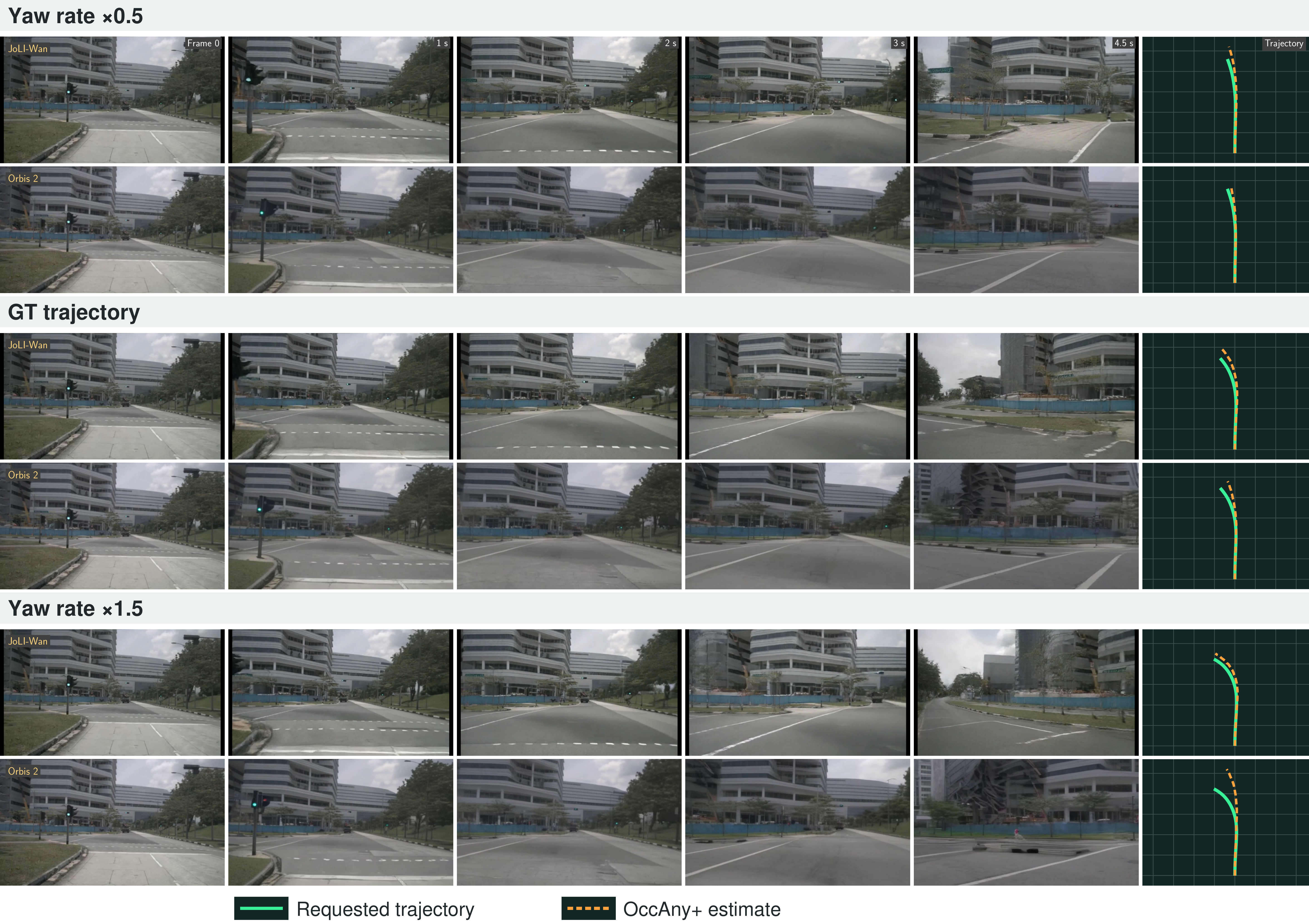}
  \caption{\textbf{Counterfactual trajectories on nuScenes.}
  Each pair shows \ourswan above Orbis 2 for the same yaw-rate command.
  The five image columns show elapsed time from the initial frame.
  The final column shows the requested trajectory (solid green) and the OccAny+ estimate (dashed orange) through 4.5\,s, viewed from above with forward up and grid lines 5\,m apart.}
  \label{fig:supp:counterfactual-nuscenes}
\end{figure*}

\begin{figure*}[t]
  \centering
  \includegraphics[width=\textwidth]{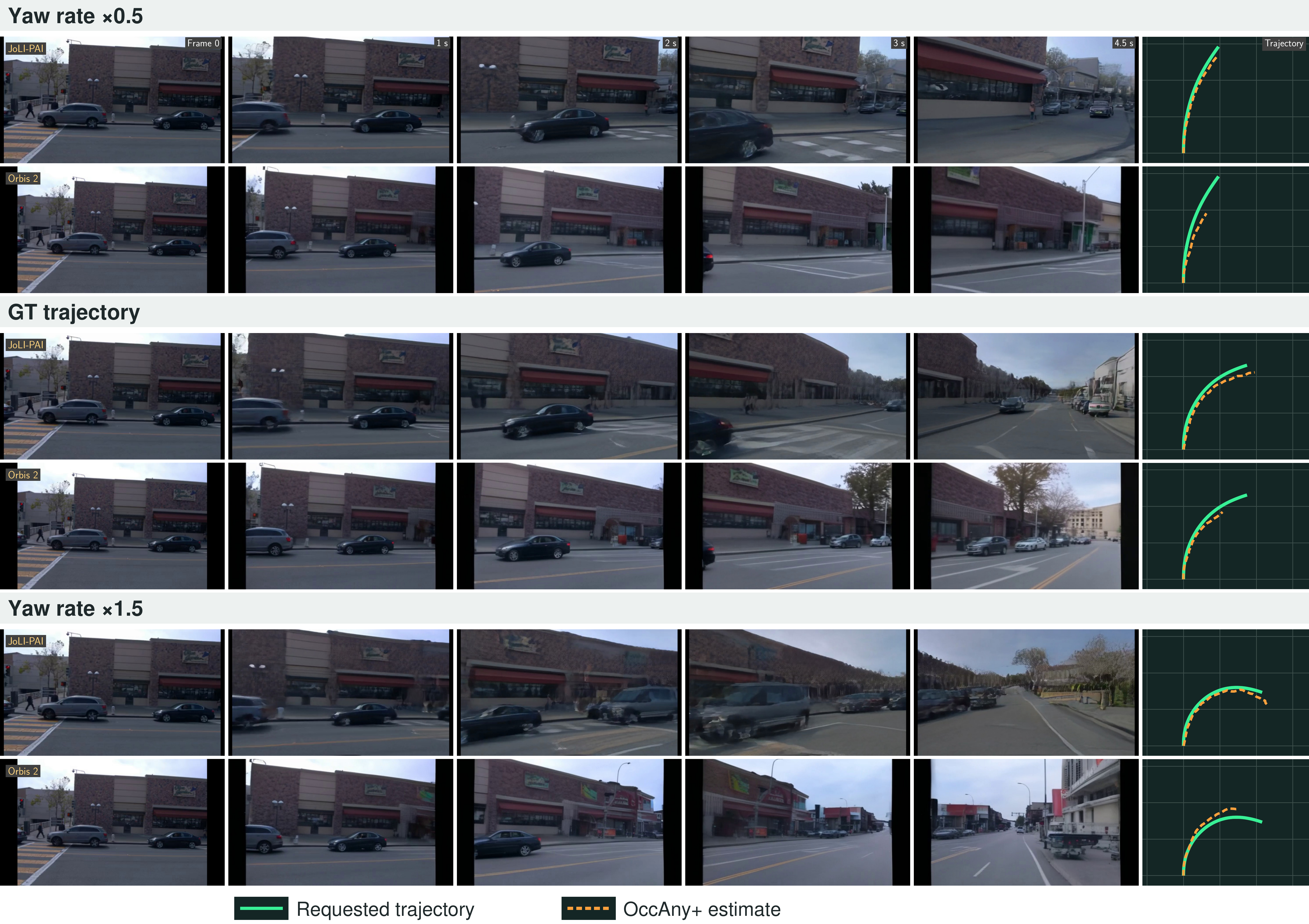}
  \caption{\textbf{Counterfactual trajectories on Waymo.}
  Each pair shows \ourspai above Orbis 2 for the same yaw-rate command.
  The five image columns show elapsed time from the initial frame.
  The final column shows the requested trajectory (solid green) and the OccAny+ estimate (dashed orange) through 4.5\,s, viewed from above with forward up and grid lines 5\,m apart.}
  \label{fig:supp:counterfactual-waymo}
\end{figure*}

\cref{fig:supp:counterfactual-nuscenes,fig:supp:counterfactual-waymo} illustrate the yaw-rate commands evaluated in \cref{tab:ade-comparison}.
For each scene, the three commands share the recorded speed profile and scale the recorded yaw rate by $0.5$, $1$, or $1.5$.
The middle pair of rows shows the original trajectory.
The rightmost column compares each command with the ego trajectory estimated by OccAny+ from the corresponding generated video.

\subsection{Joint RGB-LiDAR generation}

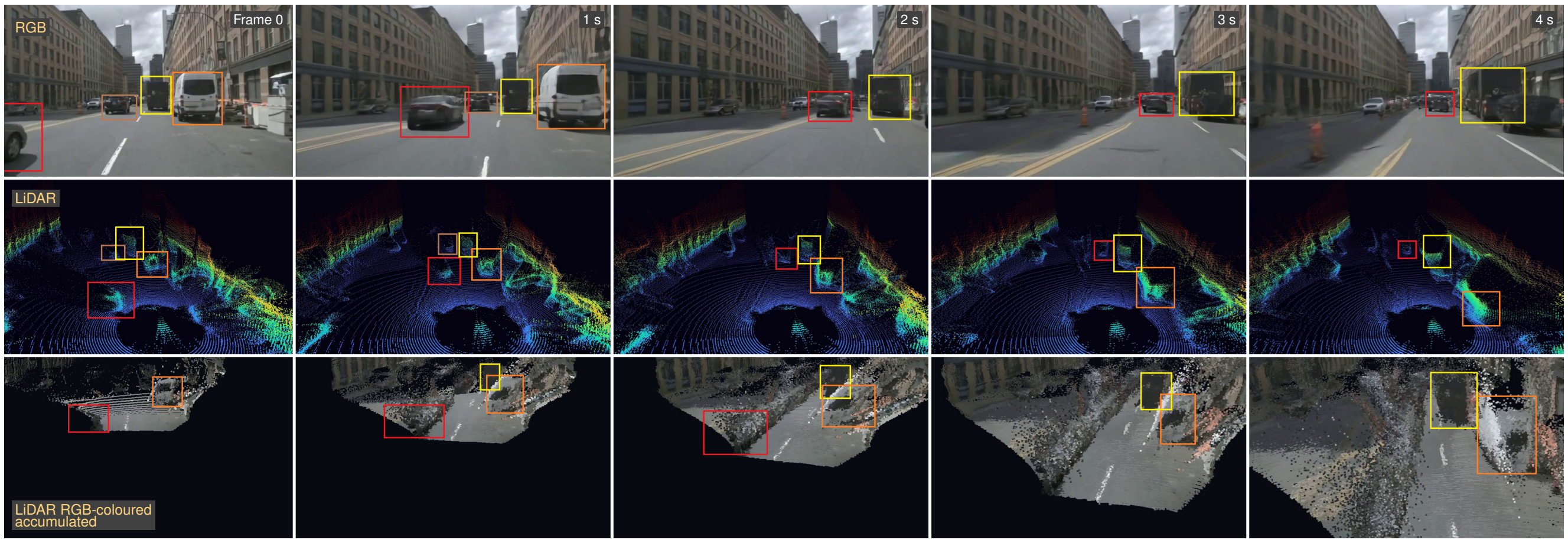
\begin{figure*}[t]
  \centering
  \input{figures/qualitative/layout_pai_row_labels}
  \caption{\textbf{\ourspai on nuScenes.} Matching boxes identify the same vehicles in the camera view, individual scans, and accumulated point clouds.}
  \label{fig:supp:rgb_lidar_pai}
\end{figure*}

\begin{figure*}[t]
  \centering
  \input{figures/qualitative/layout_wan_row_labels}
  \caption{\textbf{\ourswan on nuScenes.} The boxes track vehicles as the ego vehicle proceeds along the street.}
  \label{fig:supp:rgb_lidar_wan}
\end{figure*}
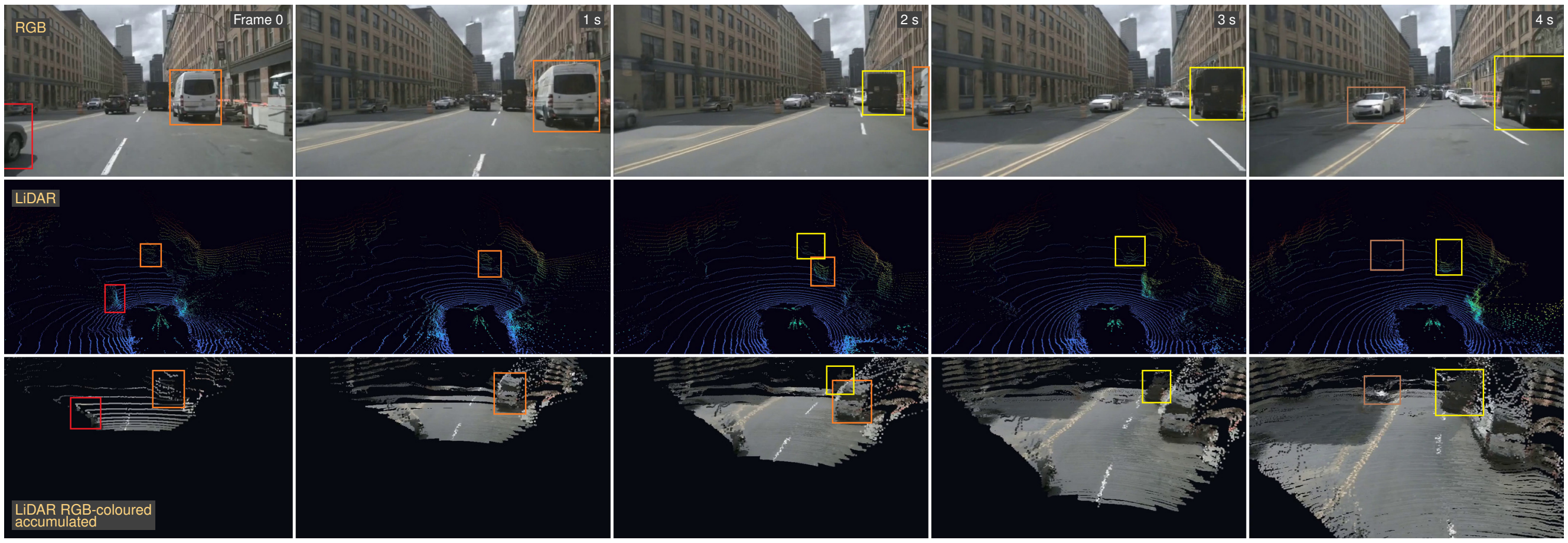

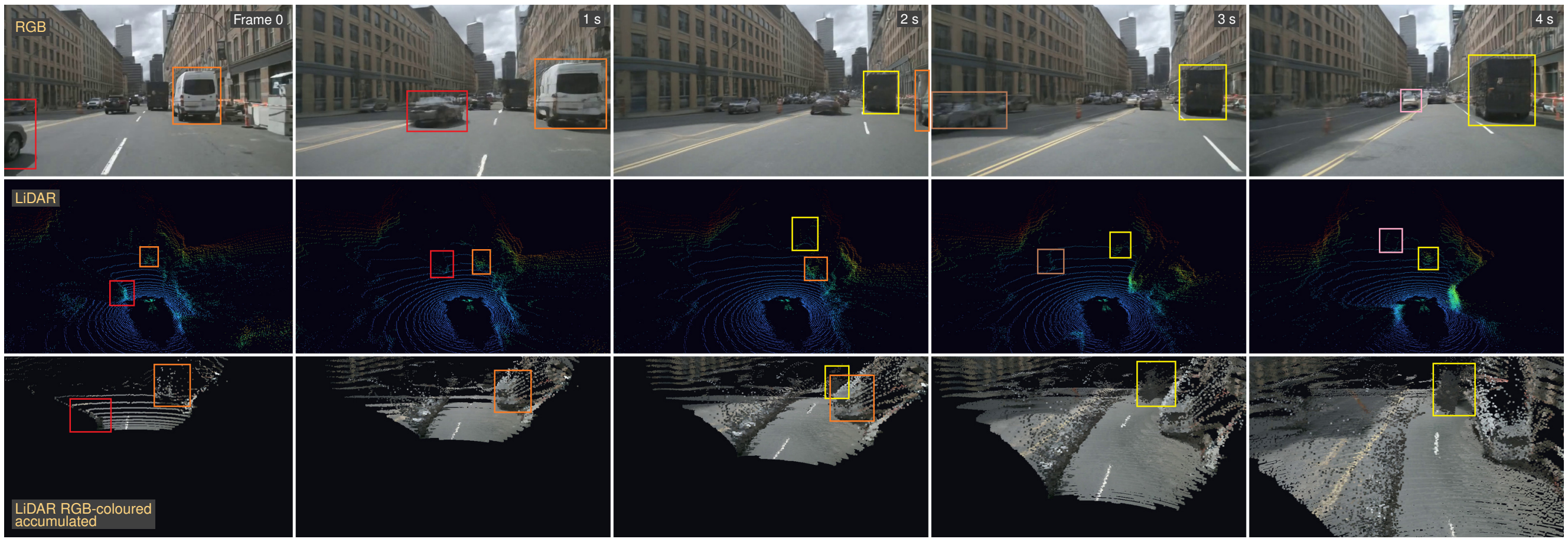
\begin{figure*}[t]
  \centering
  \input{figures/qualitative/layout_ltx_row_labels}
  \caption{\textbf{\oursltx on nuScenes.} At 1 second, the car on the left is marked in red across the three rows.}
  \label{fig:supp:rgb_lidar_ltx}
\end{figure*}

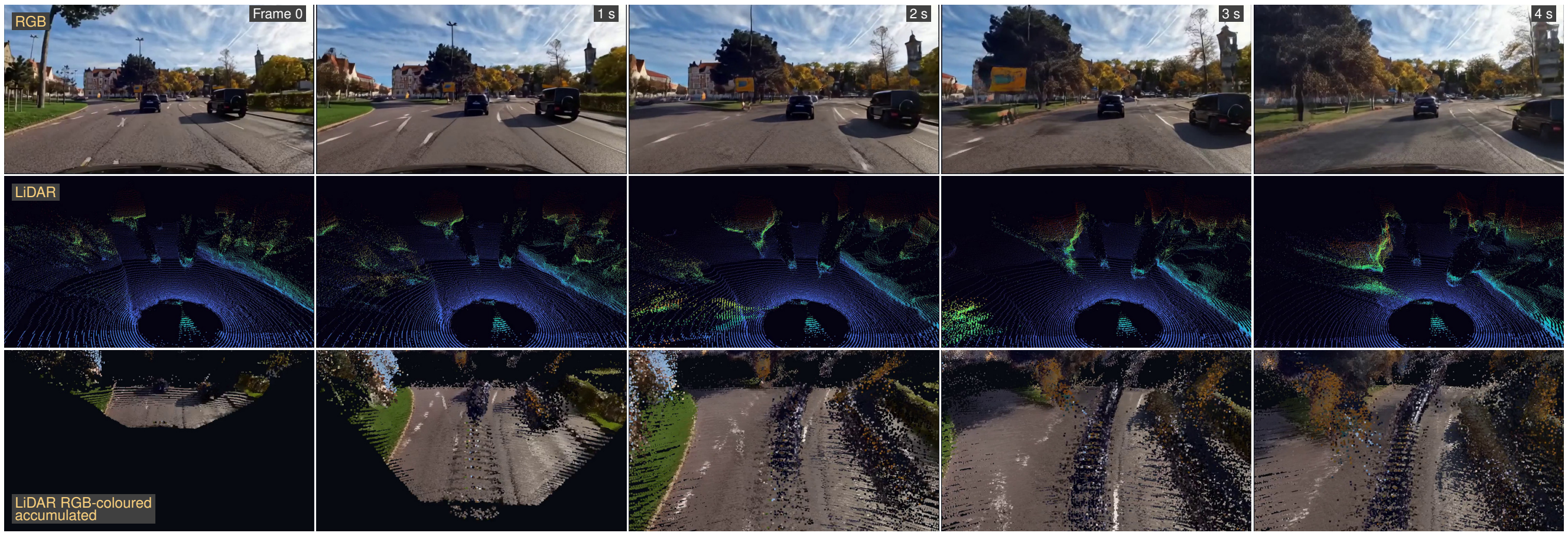
\begin{figure*}[t]
  \centering
  \input{figures/qualitative/PAI/layout_opendv}
  \caption{\textbf{\ourspai on OpenDV, zero-shot.} The accumulated cloud shows the road and the trees along its edge.}
  \label{fig:supp:rgb_lidar_pai_opendv}
\end{figure*}

\begin{figure*}[t]
  \centering
  \input{figures/qualitative/PAI/layout_waymo}
  \caption{\textbf{\ourspai on Waymo, zero-shot.} Vehicles ahead are visible in the camera view and the accumulated cloud as the ego vehicle approaches the intersection.}
  \label{fig:supp:rgb_lidar_pai_waymo}
\end{figure*}
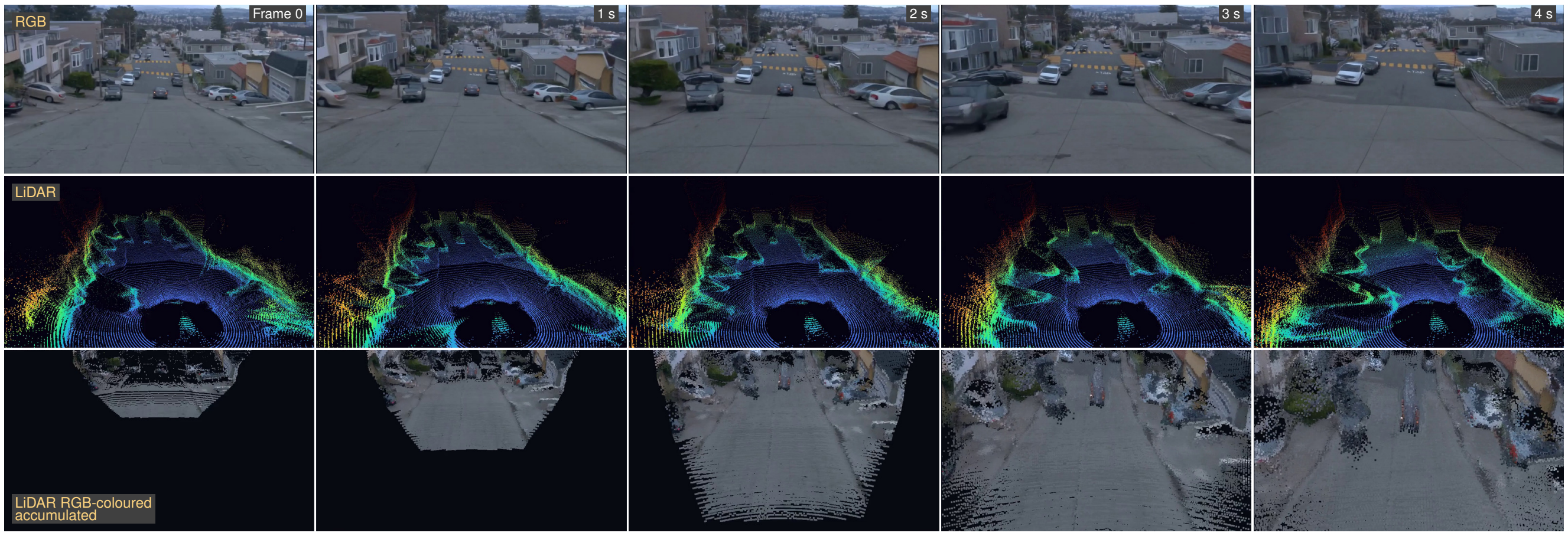

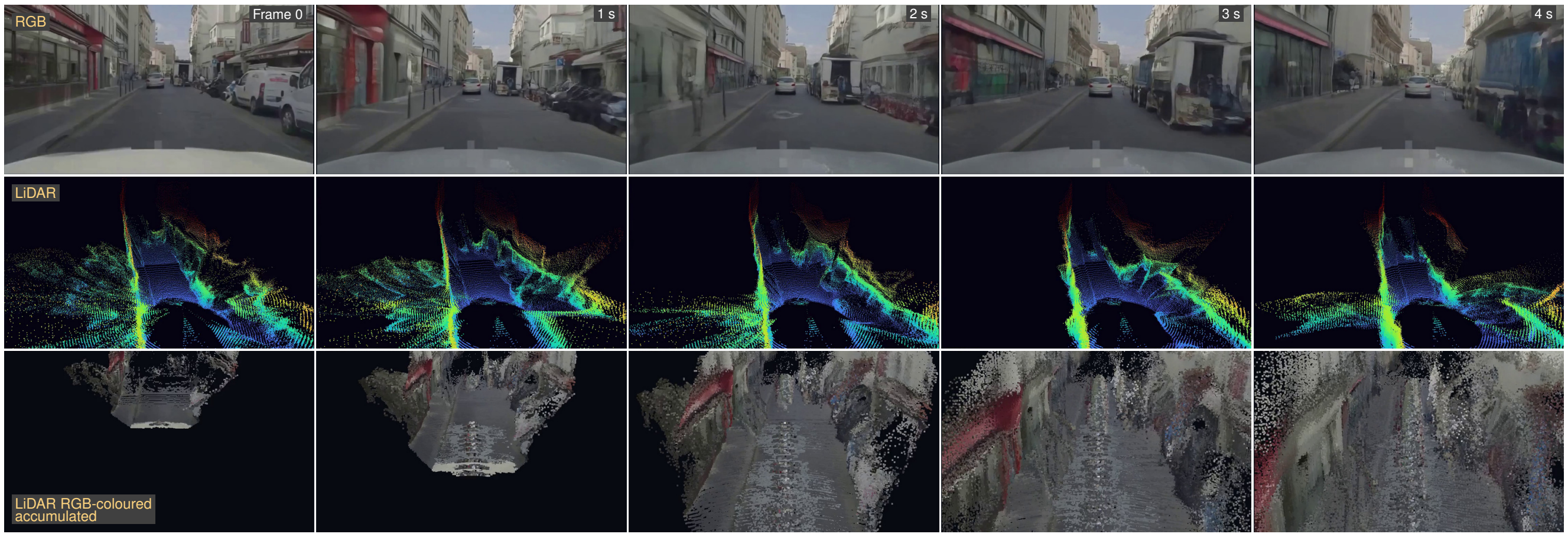
\begin{figure*}[t]
  \centering
  \input{figures/qualitative/PAI/layout_ncore}
  \caption{\textbf{\ourspai on NCore.} The accumulated cloud shows the building fronts along the street.}
  \label{fig:supp:rgb_lidar_pai_ncore}
\end{figure*}

\cref{fig:supp:rgb_lidar_pai} revisits the \ourspai example in \cref{fig:rgb_lidar_consistency}, adding views at 1 and 3 seconds and an accumulated point cloud at each of the five timestamps (0, 1, 2, 3, and 4 seconds).
We complement it with \ourswan and \oursltx on nuScenes~\cite{Caesar_2020_CVPR} (\cref{fig:supp:rgb_lidar_wan} and \cref{fig:supp:rgb_lidar_ltx}).
Additional \ourspai examples cover OpenDV~\cite{Yang_2024_CVPR}, Waymo~\cite{Sun_2020_CVPR}, and NCore~\cite{nvidia_ncore_2026} (\cref{fig:supp:rgb_lidar_pai_opendv}, \cref{fig:supp:rgb_lidar_pai_waymo}, and \cref{fig:supp:rgb_lidar_pai_ncore}).
The accumulated point clouds combine generated LiDAR scans with colors projected from the generated RGB images, allowing visual inspection of their spatial agreement.

\subsection{Alternative ego trajectories}

\begin{figure*}[t]
  \centering
  \input{figures/qualitative/custom_wan/layout_test1}
  \caption{\textbf{Turning and straight driving.}
  Rows show left, straight, and right commands from the same initial image.
  The first five columns show RGB frames at 0, 1, 2, 3, and 4 seconds.
  The sixth column shows the full requested trajectory from above, with forward pointing up and a 5\,m grid shared across rows.}
  \label{fig:supp:custom_wan_turns}
\end{figure*}
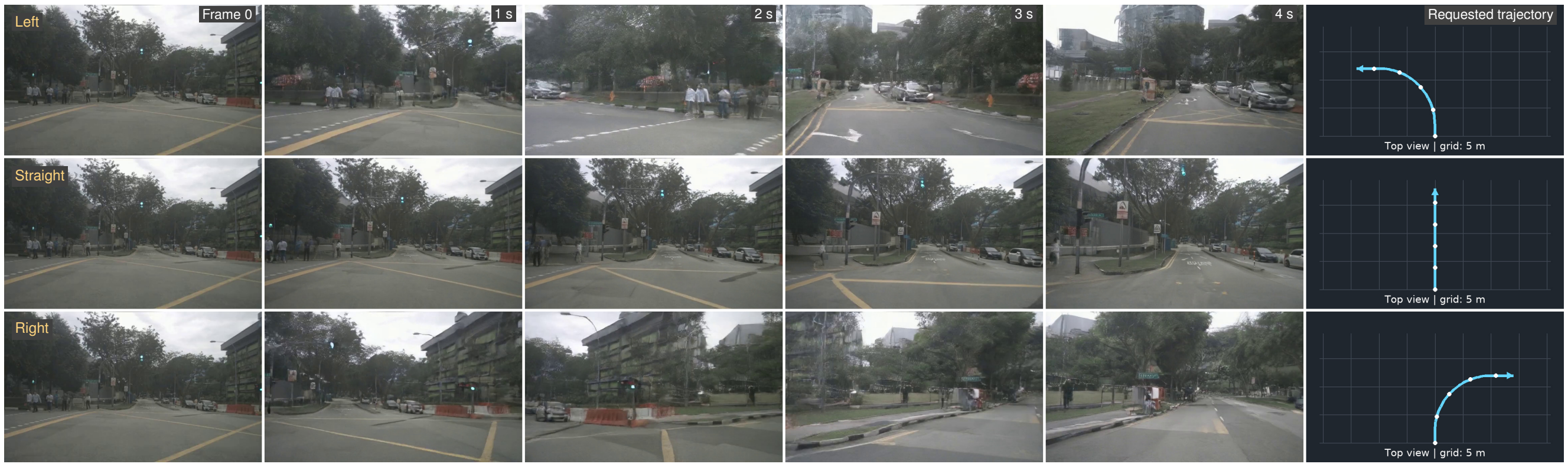

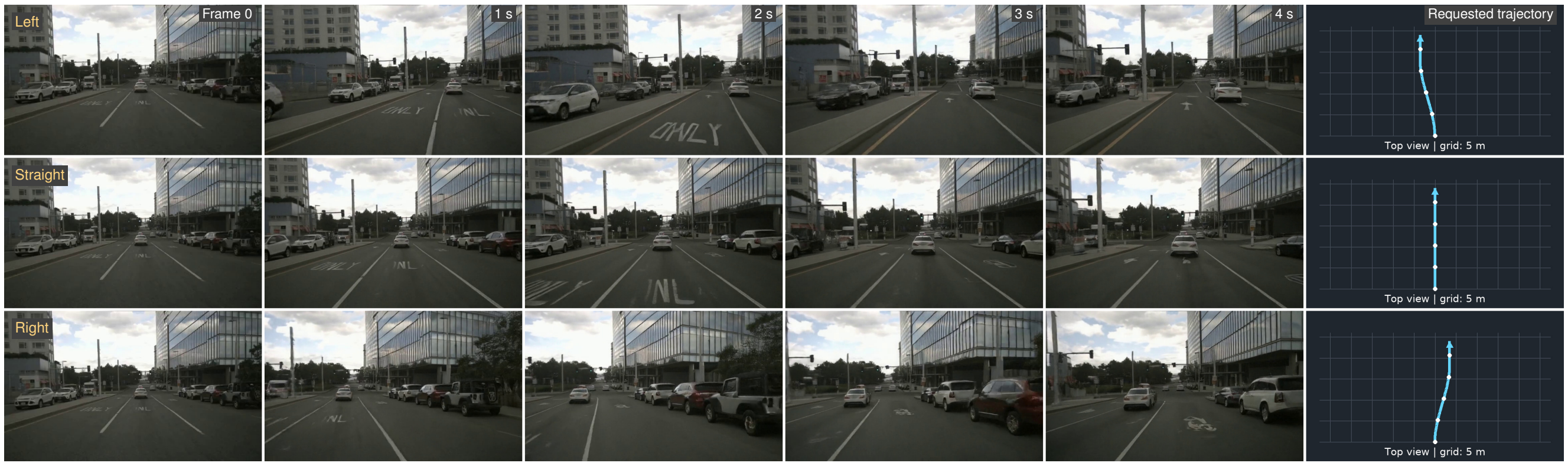
\begin{figure*}[t]
  \centering
  \input{figures/qualitative/custom_wan/layout_test2}
  \caption{\textbf{Lane changes and straight driving.}
  Rows show left lane change, straight driving, and right lane change from the same initial image.
  The first five columns show RGB frames at 0, 1, 2, 3, and 4 seconds.
  The sixth column shows the full requested trajectory from above, with forward pointing up and a 5\,m grid shared across rows.}
  \label{fig:supp:custom_wan_lanes}
\end{figure*}

The counterfactual experiment in \cref{tab:ade-comparison} measures trajectory adherence under changes in speed and yaw rate. We illustrate trajectory control with custom turns and lane changes, conditioning \ourswan on the same initial RGB frame across three commands per scene.
\cref{fig:supp:custom_wan_turns,fig:supp:custom_wan_lanes} show the resulting RGB frames.

\subsection{Multi-view generation}
\label[supplement]{sec:supp:multiview_qualitative}

\cref{fig:supp:multiview_qualitative} illustrates the six-camera generation experiment in \cref{tab:multiview-comparison} with two nuScenes~\cite{Caesar_2020_CVPR} sequences. \oursmw receives the initial RGB image from each of the six cameras and the ego trajectory.

\begin{figure*}[t]
  \centering
  \input{figures/qualitative/multiview/layout}
  \caption{\textbf{Six-camera RGB generation by \oursmw on nuScenes.}
  Each row shows the six synchronized camera views at one instant, starting with the conditioning images, followed by generated frames at 1, 3, and 4 seconds.
  In (a), the white car is visible in both right-facing views at 4 seconds.
  In (b), the rounded building and the blue fence remain recognizable across the forward-facing views during the turn.}
  \label{fig:supp:multiview_qualitative}
\end{figure*}

\clearpage

%% file: tables/supp_components.tex
\begin{table*}[t]
\caption{\textbf{Component ablations.} Each table varies one component of the joint RGB--LiDAR model and reports the FD score, ADE over all clips, and ADE on turns.
The shared reference uses the adapted LiDAR autoencoder, full-surround coverage, RGB-only trajectory conditioning, ray-local positional encoding, and $\lambda_{\mathrm{lid}}=0.5$.
Best values are in \textbf{bold} within each table.}
\label{tab:components}
\centering
\footnotesize
\setlength{\tabcolsep}{3pt}
\captionsetup[subtable]{font=small,justification=raggedright,singlelinecheck=false}
\begin{subtable}[t]{0.48\textwidth}
\centering
\resizebox{\linewidth}{!}{%
\begin{tabular}{l ccc}
\toprule
Variant & FD score $\downarrow$ & ADE (m) $\downarrow$ & ADE turns (m) $\downarrow$ \\
\midrule
Frozen RGB autoencoder & 0.735 & 1.35 & 1.24 \\
Fine-tuned, circular azimuth padding & \textbf{0.704} & \textbf{1.31} & \textbf{1.10} \\
\bottomrule
\end{tabular}%
}
\caption{\textbf{LiDAR autoencoder.} The frozen RGB autoencoder encodes LiDAR without adaptation; the adapted autoencoder is fine-tuned on LiDAR range images with circular padding along azimuth.
Adapting the autoencoder to LiDAR improves both generation quality and trajectory adherence.}
\label{tab:components:autoencoder}
\end{subtable}
\hfill
\begin{subtable}[t]{0.48\textwidth}
\centering
\resizebox{\linewidth}{!}{%
\begin{tabular}{l ccc}
\toprule
Variant & FD score $\downarrow$ & ADE (m) $\downarrow$ & ADE turns (m) $\downarrow$ \\
\midrule
Front-only panorama & 0.733 & 1.46 & 1.32 \\
Full-surround panorama ($360^{\circ}$) & \textbf{0.704} & \textbf{1.31} & \textbf{1.10} \\
\bottomrule
\end{tabular}%
}
\caption{\textbf{LiDAR coverage.} The front-only panorama retains only a frontal window of the panoramic grid, while the full-surround panorama covers $360^\circ$. Both use the same adapted LiDAR autoencoder.
Full-surround coverage improves generation quality and reduces trajectory error, especially on turns.}
\label{tab:components:coverage}
\end{subtable}
\par\medskip
\begin{subtable}[t]{0.48\textwidth}
\centering
\resizebox{\linewidth}{!}{%
\begin{tabular}{l ccc}
\toprule
Variant & FD score $\downarrow$ & ADE (m) $\downarrow$ & ADE turns (m) $\downarrow$ \\
\midrule
Native 3D RoPE & 0.894 & 1.72 & 1.39 \\
$(\mathbf{d},t)$-RoPE & 0.728 & \textbf{1.29} & 1.22 \\
Ray-local coordinate system & \textbf{0.704} & 1.31 & \textbf{1.10} \\
\bottomrule
\end{tabular}%
}
\caption{\textbf{Intermodal positional encoding.} Native 3D RoPE uses token-grid positions; $(\mathbf{d},t)$-RoPE uses the three ray-direction components and time. The ray-local variant expresses attention in local coordinate systems defined by the sensor rays.
Both ray-based encodings outperform the token-grid baseline across all metrics.
We prioritize adherence to challenging trajectories and therefore favor the ray-local coordinate system, which yields the lowest ADE on turns.}
\label{tab:components:position}
\end{subtable}
\hfill
\begin{subtable}[t]{0.48\textwidth}
\centering
\resizebox{\linewidth}{!}{%
\begin{tabular}{l ccc}
\toprule
Variant & FD score $\downarrow$ & ADE (m) $\downarrow$ & ADE turns (m) $\downarrow$ \\
\midrule
$0.1$ & 0.723 & 1.58 & 1.42 \\
$0.5$ & \textbf{0.704} & \textbf{1.31} & \textbf{1.10} \\
$1.0$ & 0.735 & 1.81 & 1.58 \\
\bottomrule
\end{tabular}%
}
\caption{\textbf{LiDAR loss weight.} The coefficient $\lambda_{\mathrm{lid}}\in\{0.1,0.5,1.0\}$ scales the LiDAR flow-matching loss relative to the RGB loss during joint training.
The intermediate loss weight gives the best generation quality and trajectory adherence among the settings tested.}
\label{tab:components:loss}
\end{subtable}
\end{table*}

%% file: tables/rgb_only_quality.tex
\begin{table}[t]
\caption{
\textbf{Generation quality with and without LiDAR at inference.}
We report the Fréchet distances across all four feature spaces used to compute the aggregated FD score.
All models use first-frame guidance. All \ourspai{} results are zero-shot.
RGB-only denotes the model trained with only the RGB branch, while \ours variants are jointly trained with RGB and LiDAR branches. \emph{Inference}: \cmark~=both branches are retained at inference; \xmark~=the LiDAR branch is removed.
}
\label{tab:rgb-only-quality}
\centering
\small
\setlength{\tabcolsep}{3pt}
\renewcommand{\arraystretch}{1.25}
\resizebox{\linewidth}{!}{%
\begin{tabular}{clcrrrr}
\toprule
 & \textbf{Model} & \textbf{Inference} & \textbf{FID} $\downarrow$ & \textbf{FVD} $\downarrow$ & \textbf{cd-FVD} $\downarrow$ & \textbf{FDD} $\downarrow$ \\
\midrule
 
\rowcolor{black!15}\multirow{7}{*}{\rotatebox{90}{\scriptsize\textbf{nuScenes~\cite{Caesar_2020_CVPR}}}} & RGB-only & \xmark & 9.92 & 108.71 & 50.40 & 221.43 \\

\arrayrulecolor{gray!50}
\cmidrule(lr){2-7}
\arrayrulecolor{black}

 & \oursltx & \cmark & 8.59 & 93.10 & 42.69 & 202.59 \\
 & \oursltx & \xmark & 8.45 & 95.04 & 46.98 & 205.08 \\

\arrayrulecolor{gray!50}
\cmidrule(lr){2-7}
\arrayrulecolor{black}

 & \ourswan & \cmark & 6.20 & 81.32 & 40.13 & 133.07 \\
 & \ourswan & \xmark & 6.27 & 89.75 & 42.34 & 127.62 \\

\arrayrulecolor{gray!50}
\cmidrule(lr){2-7}
\arrayrulecolor{black}
 & \ourspai{} & \cmark & 9.66 & 111.45 & 46.64 & 314.39 \\
 & \ourspai{} & \xmark & 10.20 & 107.90 & 46.28 & 317.99 \\
\midrule
\multirow{2}{*}{\rotatebox{90}{\resizebox{20pt}{!}{\textbf{Waymo~\cite{Sun_2020_CVPR}}}}} & \ourspai{} & \cmark & 14.05 & 161.25 & 64.05 & 404.58 \\
 & \ourspai{} & \xmark & 14.16 & 175.87 & 68.53 & 429.63 \\
\bottomrule
\end{tabular}%
}
\end{table}

%% file: tables/rgb_only_ade.tex
\begin{table}[t]
\caption{
\textbf{Trajectory adherence with and without LiDAR at inference.}
ADE comparison of RGB-only inference and joint RGB-LiDAR inference on the nuScenes~\cite{Caesar_2020_CVPR} validation set. RGB-only denotes the model trained with only the RGB branch, while \ours variants are jointly trained with RGB and LiDAR branches. \cmark~indicates that both branches are retained at inference, while \xmark~indicates that the LiDAR branch is removed.
All \ourspai{} results are zero-shot.}

\label{tab:rgb-only-ade}
\centering
\small
\setlength{\tabcolsep}{3pt}
\begin{tblr}{
    colspec={l *{7}{c}},
    colsep=4pt,
    rowsep=3pt,
    column{1}={leftsep=0pt},
    column{8}={rightsep=0pt}
}
\toprule
& \SetCell[r=2]{c,bg=black!15} RGB-only
& \SetCell[c=2]{c} \oursltx &
& \SetCell[c=2]{c} \ourswan &
& \SetCell[c=2]{c} \ourspai{} & \\
\cmidrule{3-4}\cmidrule{5-6}\cmidrule{7-8}
& & \cmark & \xmark
& \cmark & \xmark
& \cmark & \xmark \\
\midrule
\textbf{ADE (m)} $\downarrow$
& \SetCell{bg=black!15} 1.54
& 1.07 & 1.15
& 0.98 & 1.06
& 1.28 & 1.60 \\
\bottomrule
\end{tblr}
\end{table}

%% file: tables/generation_seeds.tex
\begin{table*}[t]
\centering
\small
\setlength{\tabcolsep}{7pt}
\caption{\textbf{Sensitivity to generation seed on nuScenes.}
Each entry reports mean $\pm$ sample standard deviation across three generation seeds for \oursltx, using a fixed trained checkpoint and evaluation protocol.
Lower is better for all metrics.}
\label{tab:supp:generation_seeds}
\begin{tabular}{@{}lcccccc@{}}
\toprule
Model & FID $\downarrow$ & FVD $\downarrow$ & cd-FVD $\downarrow$ & FDD $\downarrow$ & FD score $\downarrow$ & ADE (m) $\downarrow$ \\
\midrule
\oursltx & $8.64 \pm 0.27$ & $99.00 \pm 5.95$ & $42.05 \pm 0.79$ & $205.39 \pm 2.43$ & $0.7565 \pm 0.0161$ & $1.0627 \pm 0.0242$ \\
\bottomrule
\end{tabular}
\end{table*}

%% file: figures/curvature_ade.tex
\begin{tikzpicture}
\begin{axis}[
width=0.97\linewidth, height=0.78\linewidth,
xlabel={Mean absolute curvature ($10^{-2}$\,m$^{-1}$)},
ylabel={ADE (m) $\downarrow$},
xmin=-0.2, xmax=3.2, ymin=0, ymax=2.7,
xtick={0,1,2,3},
xticklabels={{\shortstack{$\leq0.5$\\$n=685$}},{\shortstack{$(0.5,2]$\\$n=261$}},{\shortstack{$(2,5]$\\$n=102$}},{\shortstack{$>5$\\$n=65$}}},
ytick={0,0.5,...,2.5},
tick label style={font=\scriptsize},
label style={font=\small},
axis lines=left, tick align=outside,
grid=major, grid style={gray!20},
legend style={at={(0.03,0.97)},anchor=north west,draw=none,font=\scriptsize},
legend cell align=left
]
\addplot+[color=gray!80,mark=*,line width=0.9pt,mark size=1.7pt] coordinates {
(0,2.022060985097637)
(1,1.4704827999385344)
(2,1.5806445643157865)
(3,1.4666087999389426)
};
\addlegendentry{RGB baseline}
\addplot+[color={rgb,255:red,0;green,114;blue,178},mark=*,line width=0.9pt,mark size=1.7pt] coordinates {
(0,1.4650914503729082)
(1,0.9929670420644032)
(2,0.8288765442971529)
(3,0.9765575060521342)
};
\addlegendentry{\oursltx}
\end{axis}
\end{tikzpicture}

%% file: tables/supp_ade_mapanything.tex
\begin{table}[t]
\caption{\textbf{Trajectory adherence with MapAnything~\cite{keetha2026mapanything}.}
Same protocol as \cref{tab:ade-comparison}, with MapAnything~\cite{keetha2026mapanything} for trajectory recovery.
Values are ADE (m); lower is better.
\emph{All evaluations on WOD are zero-shot, as are MAD and \ourspai{} on nuScenes.}}
\vspace{-2mm}
\label{tab:ade-comparison-mapanything}
\centering
\footnotesize
\setlength{\tabcolsep}{3pt}
\resizebox{\linewidth}{!}{%
\begin{tabular}{@{}c l c c cc cc c}
\toprule
 & & \multirow{3}{*}{\shortstack{\textbf{\# of cond.}\\\textbf{frames}}}  & & \multicolumn{2}{c}{\textbf{Speed}} & \multicolumn{2}{c}{\textbf{Yaw rate}} & \textbf{Mean} \\
\cmidrule(lr){5-6}\cmidrule(lr){7-8}
& \textbf{Model} & & \textbf{Org.} &  {\boldmath$\times 0.5$} & {\boldmath$\times 1.5$} & {\boldmath$\times 0.5$} & {\boldmath$\times 1.5$} & \textbf{ADE(m)} \\
\midrule
\multirow{9}{*}{\rotatebox{90}{\relax{nuScenes~\cite{Caesar_2020_CVPR}}}}
& VISTA~\cite{NEURIPS2024_a6a066fb} & 1 & 4.82 & 2.29 & 7.26 & 5.08 & 4.71 & 4.83 \\
& GEM~\cite{Hassan_2025_CVPR} & 1  & 3.62 & 3.68 & 5.90 & 4.13 & 3.93 & 4.25 \\
& UniFuture~\cite{DBLP:conf/icra/LiangZZTFLZDTB26} & 1 & 3.62 & 2.21 & 5.48 & 3.78 & 3.68 & 3.75 \\
& MAD~\cite{Rahimi_2026_CVPR} & 1 & 6.12 & 5.13 & 8.72 & 6.35 & 6.78 & 6.62 \\
& Epona~\cite{Zhang_2025_ICCV} & 10 & 1.66 & {\underline{0.95}} & 3.06 & 2.41 & {\underline{1.70}} & 1.95 \\
& Orbis 2~\cite{mittal2026orbis2hierarchicalworld} & $5+5$ & 1.89 & 1.23 & 4.35 & 2.32 & 2.09 & 2.37 \\
\rowcolor{myblue!10} &  \oursltx & 1 & {\underline{1.56}} & 1.09 & {\underline{2.95}} & \textbf{1.91} & 1.91 & {\underline{1.88}} \\
\rowcolor{myblue!10} & \ourswan & 1 & \textbf{1.39} & \textbf{0.87} & \textbf{2.56} & {\underline{2.05}} & \textbf{1.55} & \textbf{1.68} \\
\arrayrulecolor{gray!50}
\midrule
\arrayrulecolor{black}
\rowcolor{myblue!10} & \ourspai{} & 1 & 1.58 & 0.96 & 3.14 & 2.20 & 1.81 & 1.94 \\
\midrule
\multirow{7}{*}{\rotatebox{90}{\relax{WOD~\cite{Sun_2020_CVPR} }}}
&VISTA~\cite{NEURIPS2024_a6a066fb} & 1 & 5.21 & 2.35 & 8.28 & 5.36 & 5.11 & 5.26 \\
&GEM~\cite{Hassan_2025_CVPR} & 1  & 4.81 & 4.13 & 6.59 & 5.18 & 5.00 & 5.14 \\
& UniFuture~\cite{DBLP:conf/icra/LiangZZTFLZDTB26} & 1 & 3.99 & 2.36 & 6.20 & 4.21 & 4.70 & 4.29 \\
&MAD~\cite{Rahimi_2026_CVPR} & 1 & 7.47 & 5.53 & 10.25 & 6.57 & 7.10 & 7.38 \\
&Epona~\cite{Zhang_2025_ICCV} & 10 & \textbf{2.14} & {\underline{1.53}} & {\underline{3.69}} & \textbf{2.34} & {\underline{2.61}} & {\underline{2.46}} \\
&Orbis 2~\cite{mittal2026orbis2hierarchicalworld} & $5+5$ & 4.92 & 2.92 & 8.24 & 4.78 & 4.83 & 5.14 \\
\rowcolor{myblue!10} & \ourspai{} & 1 & {\underline{2.16}} & \textbf{1.17} & \textbf{3.66} & {\underline{2.40}} & \textbf{2.41} & \textbf{2.36} \\
\bottomrule
\end{tabular}%
}

\end{table}

%% file: tables/rgb_lidar_depth_consistency.tex
\begin{table}[t]
\centering
\small
\setlength{\tabcolsep}{4pt}
\caption{\stephane{\textbf{RGB--LiDAR depth consistency on nuScenes.}
Scores compare projected LiDAR with OccAny+ depth from the paired RGB, without scale alignment.
All rows use 1,348 clips and all 57 frames per clip, including the initial frame. RMSE denotes the mean of per-frame RMSE values.
GT denotes real videos paired with measured LiDAR.
For context, in a separate nuScenes depth evaluation, Rim et al.\textsuperscript{\ref{fn:rim-depth}} report RMSEs of $4.89$\,m for UniDepth\textsuperscript{\ref{fn:unidepth}} and $6.60$\,m for Depth Pro.\textsuperscript{\ref{fn:depth-pro}}}}
\label{tab:rgb_lidar_depth_consistency}
\begin{adjustbox}{max width=\columnwidth}
\begin{tabular}{@{}lrrrr@{}}
\toprule
Model & AbsRel $\downarrow$ & $\delta_1$ (\%) $\uparrow$ & L1 (m) $\downarrow$ & RMSE (m) $\downarrow$ \\
\midrule
\rowcolor{gray!15}
GT & 0.130 & 84.95 & 2.94 & 6.25 \\
\oursltx & 0.162 & 81.59 & 3.08 & 6.01 \\
\ourswan & 0.138 & 85.99 & 2.62 & 5.17 \\
\bottomrule
\end{tabular}
\end{adjustbox}
\end{table}

%% file: figures/lidar_mmd_horizons.tex
\begin{tikzpicture}
\begin{axis}[
  width=0.97\linewidth,
  height=0.65\linewidth,
  xlabel={Time from initial frame (s)},
  ylabel={MMD ($10^{-4}$) $\downarrow$},
  xmin=0, xmax=4.5, ymin=0, ymax=1.7,
  xtick={0,0.5,...,4.5},
  ytick={0,0.4,...,1.6},
  tick label style={font=\scriptsize},
  label style={font=\small},
  axis lines=left,
  tick align=outside,
  grid=major,
  grid style={gray!20},
  legend style={at={(0.5,-0.35)},anchor=north,draw=none,
    font=\scriptsize,legend columns=3,column sep=3pt},
  legend cell align=left,
  clip=false
]
\addplot+[color={rgb,255:red,0;green,114;blue,178},mark=*,line width=0.9pt,mark size=1.7pt] coordinates {
(0.0,1.4611579027090649) (0.5,0.985475856074558) (1.0,0.7533279485727462) (1.5,0.7631975237254451) (2.0,0.7666815070317412) (2.5,0.5986090696152857) (3.0,0.606711002200111) (3.5,0.6838754255600321) (4.0,0.7863690593423733) (4.5,0.6269068228692554)
};
\addlegendentry{\oursltx}
\addplot+[color={rgb,255:red,213;green,94;blue,0},mark=square*,line width=0.9pt,mark size=1.7pt] coordinates {
(0.0,1.3592602660472686) (0.5,0.6763952555344233) (1.0,0.618160078527108) (1.5,0.567551163608293) (2.0,0.5339938954662671) (2.5,0.5693178695143075) (3.0,0.8397796587900075) (3.5,0.8211586366391188) (4.0,0.9097796984014472) (4.5,0.8783705585480028)
};
\addlegendentry{\ourswan}
\addplot+[color={rgb,255:red,0;green,158;blue,115},mark=triangle*,line width=0.9pt,mark size=1.7pt] coordinates {
(0.0,0.5246103588474327) (0.5,0.5359185524311805) (1.0,0.7035141970401781) (1.5,0.6767169942323292) (2.0,0.6905809819279796) (2.5,0.64184536630707) (3.0,0.7792211990187425) (3.5,1.0454303790741193) (4.0,1.5752419182968325) (4.5,1.3456925378130258)
};
\addlegendentry{\oursmw}
\end{axis}
\end{tikzpicture}

%% file: figures/lidar_jsd_horizons.tex
\begin{tikzpicture}
\begin{axis}[
  width=0.97\linewidth,
  height=0.65\linewidth,
  xlabel={Time from initial frame (s)},
  ylabel={JSD ($10^{-2}$) $\downarrow$},
  xmin=0, xmax=4.5, ymin=5.5, ymax=9.2,
  xtick={0,0.5,...,4.5},
  ytick={6,7,8,9},
  tick label style={font=\scriptsize},
  label style={font=\small},
  axis lines=left,
  tick align=outside,
  grid=major,
  grid style={gray!20},
  legend style={at={(0.5,-0.35)},anchor=north,draw=none,
    font=\scriptsize,legend columns=3,column sep=3pt},
  legend cell align=left,
  clip=false
]
\addplot+[color={rgb,255:red,0;green,114;blue,178},mark=*,line width=0.9pt,mark size=1.7pt] coordinates {
(0.0,8.931415720770724) (0.5,8.607160858334693) (1.0,8.141840774976025) (1.5,8.054939637314511) (2.0,7.922997175005872) (2.5,7.582482426729734) (3.0,7.538270644158364) (3.5,7.530840130058457) (4.0,7.569535535656059) (4.5,7.542226535438555)
};
\addlegendentry{\oursltx}
\addplot+[color={rgb,255:red,213;green,94;blue,0},mark=square*,line width=0.9pt,mark size=1.7pt] coordinates {
(0.0,8.883867570745693) (0.5,7.907786450257268) (1.0,7.643296144041178) (1.5,7.658229709570703) (2.0,7.579761119214831) (2.5,7.6821904621090304) (3.0,7.929860474942734) (3.5,8.007776474515524) (4.0,8.063406130967989) (4.5,8.169227752856836)
};
\addlegendentry{\ourswan}
\addplot+[color={rgb,255:red,0;green,158;blue,115},mark=triangle*,line width=0.9pt,mark size=1.7pt] coordinates {
(0.0,6.152147030831583) (0.5,6.069433484756883) (1.0,6.433661167821341) (1.5,6.4561304880176165) (2.0,6.512825065437785) (2.5,6.424302201332345) (3.0,6.545958807017025) (3.5,6.707197903077111) (4.0,7.400866030134079) (4.5,7.453983615309494)
};
\addlegendentry{\oursmw}
\end{axis}
\end{tikzpicture}

%% file: tables/supp_baselines_technical_details.tex
\begin{table*}[t]
\centering
\caption{\textbf{Compared methods and native generation formats.}
Resolutions are width $\times$ height, per camera for RGB.
\ourspai{} is evaluated zero-shot.}
\label{tab:supp-baselines}
\label{tab:supp-baselines-ours}
\scriptsize
\setlength{\tabcolsep}{1pt}
\renewcommand{\arraystretch}{0.95}
\begin{tabular}{@{}>{\raggedright\arraybackslash}p{.135\textwidth}>{\raggedright\arraybackslash}p{.085\textwidth}>{\raggedright\arraybackslash}p{.10\textwidth}>{\raggedleft\arraybackslash}p{.065\textwidth}>{\raggedleft\arraybackslash}p{.068\textwidth}>{\raggedright\arraybackslash}p{.205\textwidth}>{\centering\arraybackslash}p{.04\textwidth}>{\raggedright\arraybackslash}p{.135\textwidth}>{\centering\arraybackslash}p{.055\textwidth}>{\centering\arraybackslash}p{.062\textwidth}@{}}
\toprule
\textbf{Method} & \textbf{Venue} & \makecell[l]{\textbf{Pretrained}\\\textbf{backbone}} & \makecell{\textbf{Params.}\\\textbf{World}\\\textbf{model}} & \makecell{\textbf{Params.}\\\textbf{Tokenizer}} & \textbf{Training set} & \textbf{FPS} & \textbf{Resolution} & \makecell{\textbf{Native}\\\textbf{frames}} & \makecell{\textbf{Native}\\\textbf{horizon}\\\textbf{(s)}} \\
\midrule
\multicolumn{10}{l}{\textit{Single-view world models}} \\
Vista~\cite{NEURIPS2024_a6a066fb} & NeurIPS~'24 & SVD~\cite{blattmann2023stablevideodiffusionscaling} & 2.28 B & 181.4 M & nuScenes~\cite{Caesar_2020_CVPR}, OpenDV-YouTube~\cite{Yang_2024_CVPR} & 10 & $1024\times576$ & 25 & 2.50 \\
\arrayrulecolor{black!20}\specialrule{0.2pt}{0.5pt}{0.5pt}\arrayrulecolor{black}
GEM~\cite{Hassan_2025_CVPR} & CVPR~'25 & SVD~\cite{blattmann2023stablevideodiffusionscaling} & 1.81 B & 181.4 M & OpenDV~\cite{Yang_2024_CVPR}, BDD100K~\cite{Yu_2020_CVPR}, nuScenes~\cite{Caesar_2020_CVPR}, DrivingDojo~\cite{NEURIPS2024_178f4666}, HDD~\cite{Ramanishka_2018_CVPR}, HAD~\cite{Kim_2019_CVPR}, Drive360~\cite{DBLP:conf/eccv/HeckerDG18}, D2City~\cite{che2019d2citylargescaledashcamvideo}, DoTA~\cite{9712446}, CarCrashDataset~\cite{Bao_2020} & 10 & $1024\times576$ & 25 & 2.50 \\
\arrayrulecolor{black!20}\specialrule{0.2pt}{0.5pt}{0.5pt}\arrayrulecolor{black}
UniFuture~\cite{DBLP:conf/icra/LiangZZTFLZDTB26} & ICRA~'26 & Vista~\cite{NEURIPS2024_a6a066fb} & 2.45 B & 181.4 M & nuScenes~\cite{Caesar_2020_CVPR} & 10 & $576\times320$ & 25 & 2.50 \\
\arrayrulecolor{black!20}\specialrule{0.2pt}{0.5pt}{0.5pt}\arrayrulecolor{black}
MAD~\cite{Rahimi_2026_CVPR} & CVPR~'26 & LTX-Video 2B 0.9.6~\cite{hacohen2024ltxvideorealtimevideolatent} & 3.85 B & 1.25 B & OpenDV~\cite{Yang_2024_CVPR} & 24 & $1056\times704$ & 121 & 5.04 \\
\arrayrulecolor{black!20}\specialrule{0.2pt}{0.5pt}{0.5pt}\arrayrulecolor{black}
Epona~\cite{Zhang_2025_ICCV} & ICCV~'25 & From scratch & 2.59 B & 323.4 M & nuScenes~\cite{Caesar_2020_CVPR}, nuPlan~\cite{nuplan}, ImageNet~\cite{5206848}, SA-1B~\cite{Kirillov_2023}, Mapillary Vistas~\cite{Neuhold_2017}, FFHQ~\cite{Karras_2019} & 5 / 10 & $1024\times512$ & $1^{\dagger}$ & {\na} \\
\arrayrulecolor{black!20}\specialrule{0.2pt}{0.5pt}{0.5pt}\arrayrulecolor{black}
Orbis~\cite{mousakhan2025overcoming} & NeurIPS~'25 & From scratch & 469 M & 234 M & OpenDV~\cite{Yang_2024_CVPR}, BDD100K~\cite{Yu_2020_CVPR}, Honda HAD~\cite{Kim_2019_CVPR}, Honda HDD~\cite{Ramanishka_2018_CVPR}, ONCE~\cite{mao2021millionscenesautonomousdriving}, nuScenes~\cite{Caesar_2020_CVPR}, nuPlan~\cite{nuplan} & 5 & $512\times288$ & $1^{\dagger}$ & {\na} \\
\arrayrulecolor{black!20}\specialrule{0.2pt}{0.5pt}{0.5pt}\arrayrulecolor{black}
Orbis 2~\cite{mittal2026orbis2hierarchicalworld} & arXiv~'26 & From scratch & 1.07 B & 354 M & OpenDV~\cite{Yang_2024_CVPR}, BDD100K~\cite{Yu_2020_CVPR}, PhysicalAI-AV~\cite{nvidia2025physicalaiav}, NATIX~\cite{natix2026_multi_camera_driving_dataset}, Honda HAD~\cite{Kim_2019_CVPR}, Honda HDD~\cite{Ramanishka_2018_CVPR}, ONCE~\cite{mao2021millionscenesautonomousdriving}, nuScenes~\cite{Caesar_2020_CVPR}, nuPlan~\cite{nuplan}& 10 & $512\times288$ & $5^{\dagger}$ & {\na} \\
\midrule
\multicolumn{10}{l}{\textit{Multiview world models}} \\
WoVoGen~\cite{DBLP:conf/eccv/LuHYZZ24} & ECCV~'24 & Stable Diffusion~\cite{Rombach_2022_CVPR} & -- & -- & nuScenes~\cite{Caesar_2020_CVPR} & -- & $448\times256$ & 6 & -- \\
\arrayrulecolor{black!20}\specialrule{0.2pt}{0.5pt}{0.5pt}\arrayrulecolor{black}
GenieDrive (S)~\cite{Yang_2026_CVPR} & CVPR~'26 & Wan2.1-1.3B~\cite{wan2025wanopenadvancedlargescale} & 2.28 B & 128.6 M & nuScenes~\cite{Caesar_2020_CVPR} & 12 & $512\times256$ & 8 & 0.67 \\
\arrayrulecolor{black!20}\specialrule{0.2pt}{0.5pt}{0.5pt}\arrayrulecolor{black}
GenieDrive (M)~\cite{Yang_2026_CVPR} & CVPR~'26 & Wan2.1-1.3B~\cite{wan2025wanopenadvancedlargescale} & 2.28 B & 128.6 M & nuScenes~\cite{Caesar_2020_CVPR} & 12 & $512\times256$ & 37 & 3.08 \\
\midrule
\multicolumn{10}{l}{\textit{LiDAR-only world models}} \\
U4D~\cite{Xu_2026_CVPR} & CVPR~'26 & From scratch & -- & {\na} & nuScenes~\cite{Caesar_2020_CVPR} & 2 & $1024\times32$ LiDAR & 6 & -- \\
\arrayrulecolor{black!20}\specialrule{0.2pt}{0.5pt}{0.5pt}\arrayrulecolor{black}
GEM (LiDAR)~\cite{Wu_2026_CVPR} & CVPR~'26 & -- & -- & -- & nuScenes~\cite{Caesar_2020_CVPR} & -- & -- & -- & -- \\
\midrule
\multicolumn{10}{l}{\textit{Ours}} \\
\oursltx & {\na} & LTX-Video 2B 0.9.6 & 5.05 B & 1.25 B$^{*}$ & nuScenes~\cite{Caesar_2020_CVPR} & 12 & \makecell[l]{$768\times448$ RGB\\$1024\times256$ LiDAR} & 57 & 4.75 \\
\arrayrulecolor{black!20}\specialrule{0.2pt}{0.5pt}{0.5pt}\arrayrulecolor{black}
\makecell[l]{\oursltx\\LiDAR-off} & {\na} & LTX-Video 2B 0.9.6 & 2.19 B & 1.25 B & nuScenes~\cite{Caesar_2020_CVPR} & 12 & $768\times448$ RGB & 57 & 4.75 \\
\arrayrulecolor{black!20}\specialrule{0.2pt}{0.5pt}{0.5pt}\arrayrulecolor{black}
\ourswan & {\na} & Wan2.1-T2V-1.3B & 3.62 B & 126.9 M$^{*}$ & nuScenes~\cite{Caesar_2020_CVPR} & 12 & \makecell[l]{$768\times448$ RGB\\$1024\times64$ LiDAR} & 57 & 4.75 \\
\arrayrulecolor{black!20}\specialrule{0.2pt}{0.5pt}{0.5pt}\arrayrulecolor{black}
\makecell[l]{\ourswan\\LiDAR-off} & {\na} & Wan2.1-T2V-1.3B & 1.63 B & 126.9 M & nuScenes~\cite{Caesar_2020_CVPR} & 12 & $768\times448$ RGB & 57 & 4.75 \\
\arrayrulecolor{black!20}\specialrule{0.2pt}{0.5pt}{0.5pt}\arrayrulecolor{black}
\ourspai{} & {\na} & LTX-Video 2B 0.9.6 & 5.05 B & 1.25 B$^{*}$ & PhysicalAI-AV~\cite{nvidia2025physicalaiav} & 12 & \makecell[l]{$768\times448$ RGB\\$1024\times256$ LiDAR} & 57 & 4.75 \\
\arrayrulecolor{black!20}\specialrule{0.2pt}{0.5pt}{0.5pt}\arrayrulecolor{black}
\makecell[l]{\ourspai{}\\LiDAR-off} & {\na} & LTX-Video 2B 0.9.6 & 2.19 B & 1.25 B & PhysicalAI-AV~\cite{nvidia2025physicalaiav} & 12 & $768\times448$ RGB & 57 & 4.75 \\
\arrayrulecolor{black!20}\specialrule{0.2pt}{0.5pt}{0.5pt}\arrayrulecolor{black}
\oursmw & {\na} & \oursltx & 5.52 B & 1.25 B$^{*}$ & nuScenes~\cite{Caesar_2020_CVPR} & 12 & \makecell[l]{$768\times448$ RGB\\$1024\times256$ LiDAR} & 57 & 4.75 \\
\bottomrule
\end{tabular}
\par\vspace{2pt}
\begin{minipage}{\textwidth}
\scriptsize
--: unverified; {\na}: not applicable.
Datasets include tokenizer training, excluding generic diffusion pretraining.
Parameter counts exclude text encoders and auxiliary training networks.
MAD and joint JoLI count two backbones plus added modules, excluding LoRA~\cite{hu2022lora} factors. $^{*}$Per modality.
Horizons use $(T+1)/\mathrm{FPS}$.
$^{\dagger}$New frames per autoregressive step (Orbis 2: detail predictor).
Epona: 5/10 Hz on nuPlan/nuScenes.
\end{minipage}
\end{table*}

%% file: tables/generation_cost.tex
\begin{table*}[t]
\caption{\textbf{Generation time, peak GPU memory, and total generation FLOPs.}
Resolution (width $\times$ height) and frame counts are per camera.
FPS denotes the frame rate of the generated video.
FLOPs are reported in trillions for one complete generation, including conditioning encoders, all denoising and classifier-free guidance passes, and RGB decoders.
GEM and Vista generate 47 frames through two successive 25-frame windows with three overlapping frames; both windows are included.}
\label{tab:generation-cost}
\centering
\footnotesize
\setlength{\tabcolsep}{5pt}
\adjustbox{max width=\textwidth}{%
\begin{tabular}{@{}l c r r r r r@{}}
\toprule
Model & Resolution & Frames & FPS & \shortstack{Mean time\\(s)}
& \shortstack{Peak GPU memory\\(GiB)} & \shortstack{Total\\TFLOPs} \\
\midrule
GEM~\cite{Hassan_2025_CVPR} & $1024\times576$ & 47 & 10 & 492.30 & 21.25 & 36452 \\
Vista~\cite{NEURIPS2024_a6a066fb} & $1024\times576$ & 47 & 10 & 236.93 & 35.33 & 16756 \\
MAD~\cite{Rahimi_2026_CVPR} & $1056\times704$ & 121 & 24 & 231.94 & 21.01 & 25832 \\
\midrule
Single shared transformer & $768\times448$ & 57 & 12 & 45.35 & 17.37 & 3324 \\
\rowcolor{myblue!10}
\oursltx (ours) & $768\times448$ & 57 & 12 & 43.21 & 19.39 & 3324 \\
\rowcolor{myblue!10}
\oursltx (LiDAR-off) (ours) & $768\times448$ & 57 & 12 & 21.82 & 19.39 & 1609 \\
\rowcolor{myblue!10}
\oursmw (ours) & $768\times448$ & 57 & 12 & 217.65 & 19.85 & 17171 \\
\rowcolor{myblue!10}
\ourswan (ours) & $768\times448$ & 57 & 12 & 202.25 & 17.64 & 21532 \\
\bottomrule
\end{tabular}
}
\end{table*}

%% file: figures/qualitative/competitors/layout_nuscenes.tex
\begingroup%
\setlength{\unitlength}{1bp}%
\setlength{\fboxsep}{4.95bp}%
\resizebox{\textwidth}{!}{%
\begin{picture}(2768,1382)
\put(2408,0){\includegraphics[width=360bp,height=1382bp]{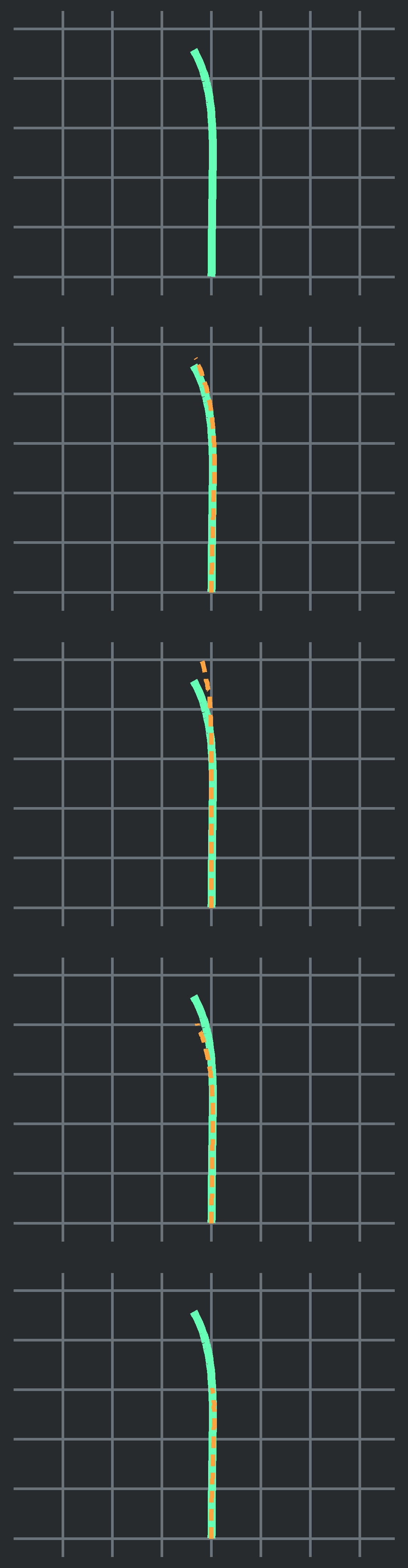}}
\put(2711.33,1128){\color{white}\rule{43.67bp}{4bp}}
\put(2733.17,1137){\makebox(0,0)[b]{\color{white}\sffamily\fontsize{25}{28}\selectfont 5\,m}}
\put(0,0){\includegraphics[width=2400bp]{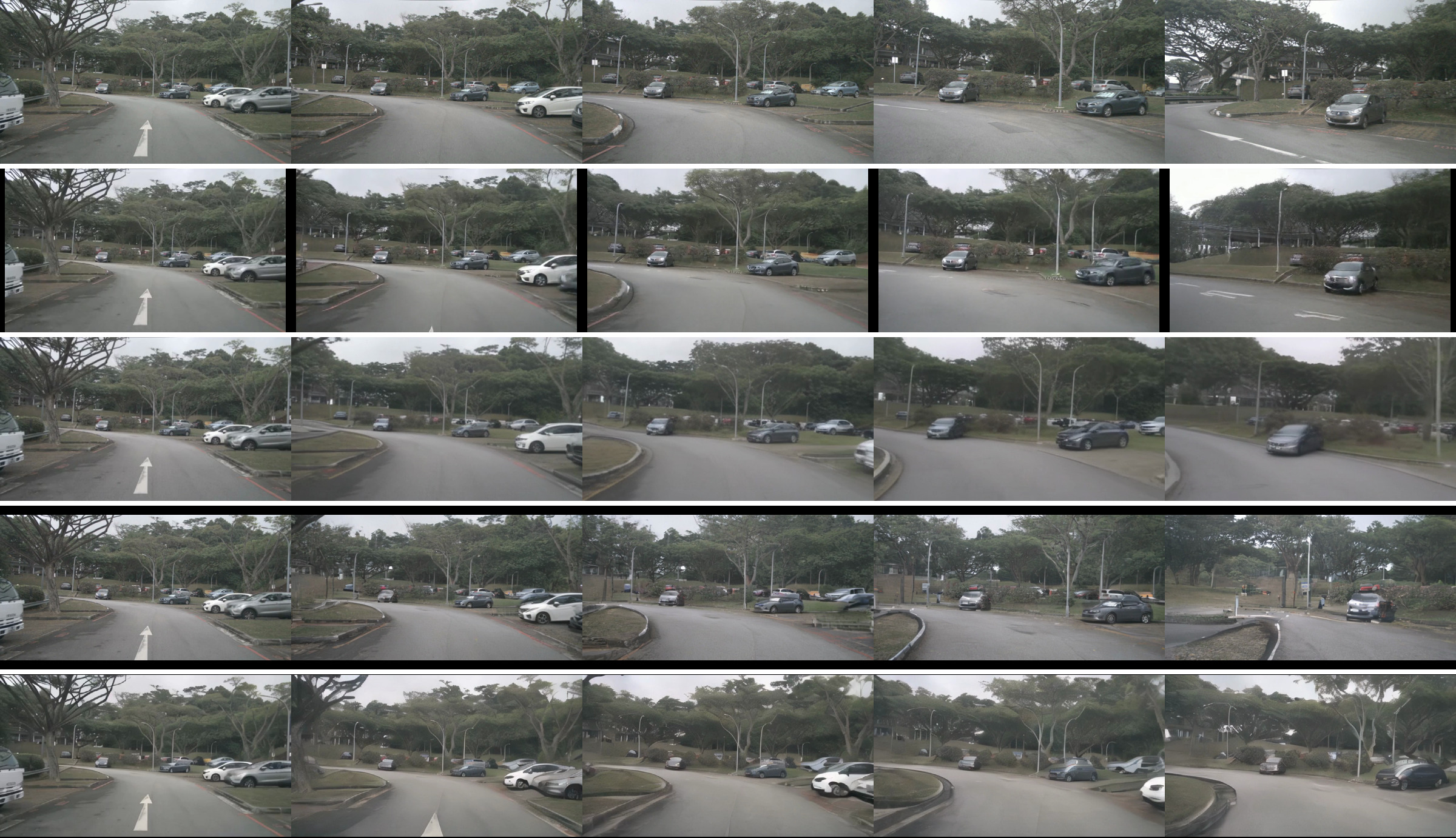}}
\put(12,1370){\makebox(0,0)[tl]{\colorbox{black!75}{\color[HTML]{FFD580}\sffamily\fontsize{22.33}{25.31}\selectfont GT}}}
\put(12,1092){\makebox(0,0)[tl]{\colorbox{black!75}{\color[HTML]{FFD580}\sffamily\fontsize{22.33}{25.31}\selectfont JoLI-Wan}}}
\put(12,814){\makebox(0,0)[tl]{\colorbox{black!75}{\color[HTML]{FFD580}\sffamily\fontsize{22.33}{25.31}\selectfont Orbis 2}}}
\put(12,536){\makebox(0,0)[tl]{\colorbox{black!75}{\color[HTML]{FFD580}\sffamily\fontsize{22.33}{25.31}\selectfont Epona}}}
\put(12,258){\makebox(0,0)[tl]{\colorbox{black!75}{\color[HTML]{FFD580}\sffamily\fontsize{22.33}{25.31}\selectfont UniFuture}}}
\put(470,1381){\makebox(0,0)[tr]{\colorbox{black!75}{\color{white}\sffamily\fontsize{21.03}{23.52}\selectfont Frame 0}}}
\put(950,1381){\makebox(0,0)[tr]{\colorbox{black!75}{\color{white}\sffamily\fontsize{21.03}{23.52}\selectfont 1 s}}}
\put(1430,1381){\makebox(0,0)[tr]{\colorbox{black!75}{\color{white}\sffamily\fontsize{21.03}{23.52}\selectfont 2 s}}}
\put(1910,1381){\makebox(0,0)[tr]{\colorbox{black!75}{\color{white}\sffamily\fontsize{21.03}{23.52}\selectfont 3 s}}}
\put(2390,1381){\makebox(0,0)[tr]{\colorbox{black!75}{\color{white}\sffamily\fontsize{21.03}{23.52}\selectfont 4.5 s}}}
\end{picture}%
}%
\endgroup%

%% file: figures/qualitative/competitors/layout_waymo.tex
\begingroup%
\setlength{\unitlength}{1bp}%
\setlength{\fboxsep}{4.95bp}%
\resizebox{\textwidth}{!}{%
\begin{picture}(2768,1382)
\put(2408,0){\includegraphics[width=360bp,height=1382bp]{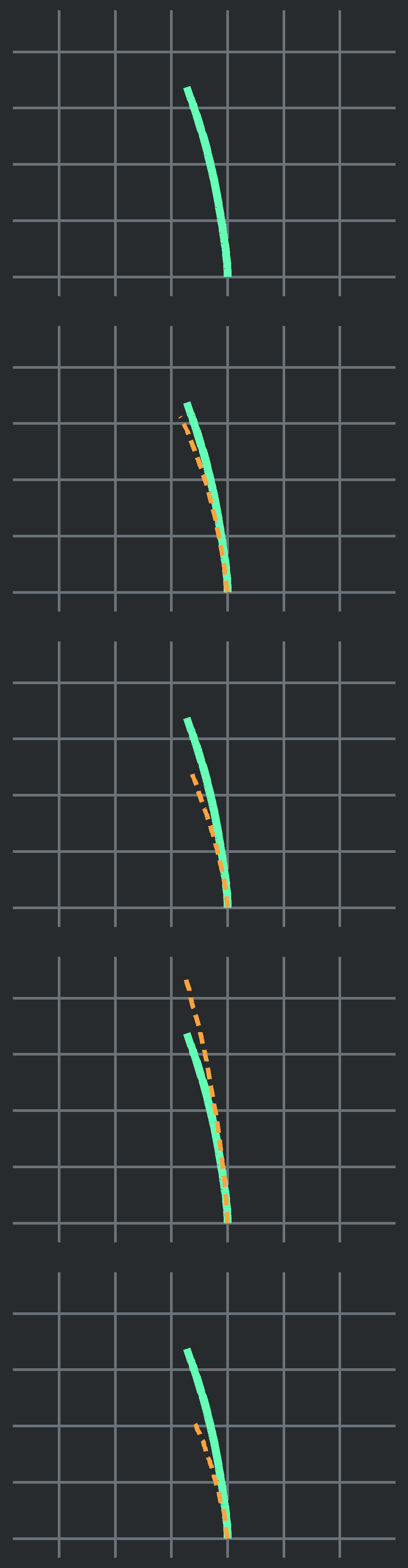}}
\put(2705.33,1128){\color{white}\rule{49.67bp}{4bp}}
\put(2730.165,1137){\makebox(0,0)[b]{\color{white}\sffamily\fontsize{25}{28}\selectfont 5\,m}}
\put(0,0){\includegraphics[width=2400bp]{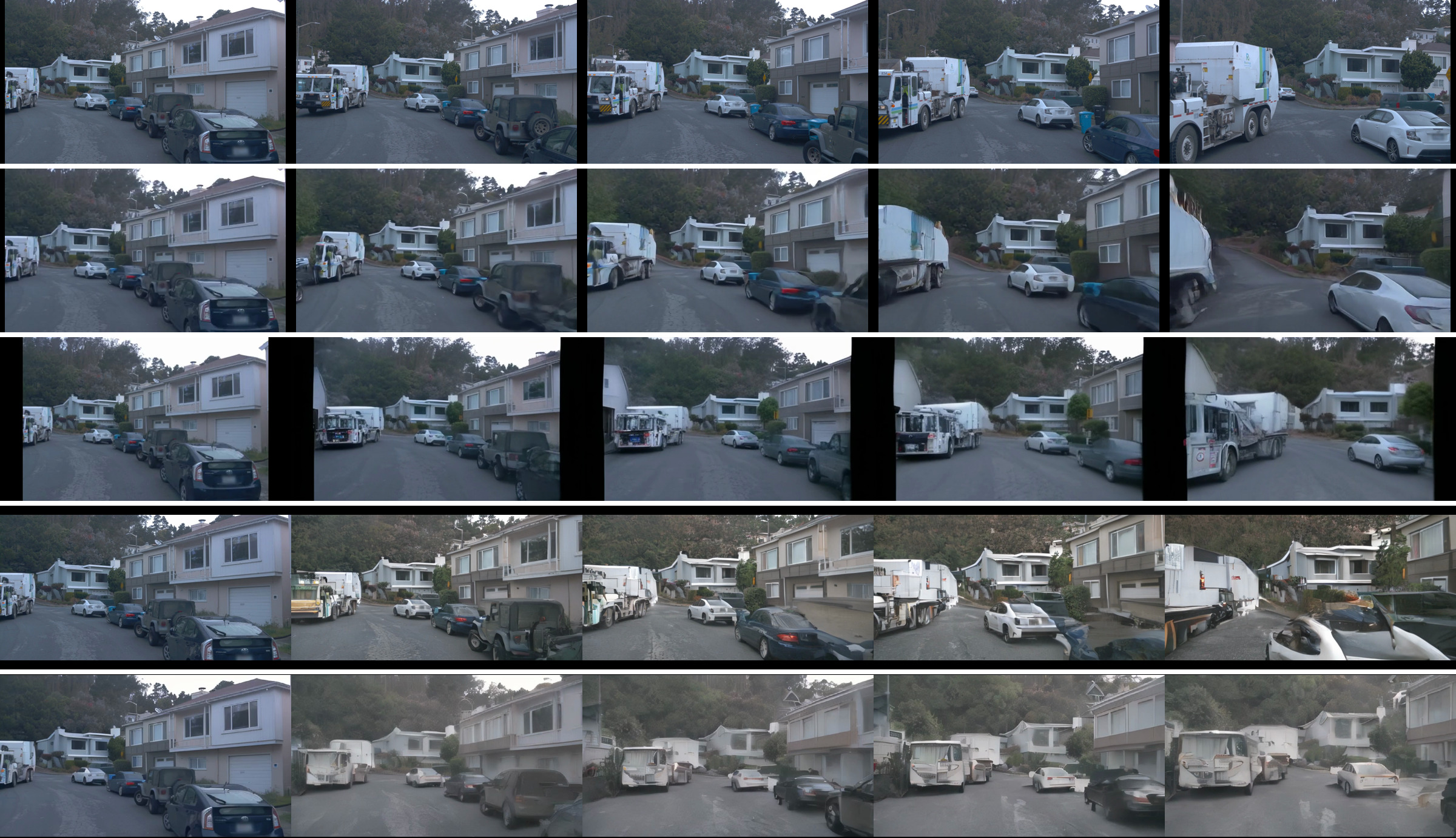}}
\put(12,1370){\makebox(0,0)[tl]{\colorbox{black!75}{\color[HTML]{FFD580}\sffamily\fontsize{22.33}{25.31}\selectfont GT}}}
\put(12,1092){\makebox(0,0)[tl]{\colorbox{black!75}{\color[HTML]{FFD580}\sffamily\fontsize{22.33}{25.31}\selectfont JoLI-PAI}}}
\put(12,814){\makebox(0,0)[tl]{\colorbox{black!75}{\color[HTML]{FFD580}\sffamily\fontsize{22.33}{25.31}\selectfont Orbis 2}}}
\put(12,536){\makebox(0,0)[tl]{\colorbox{black!75}{\color[HTML]{FFD580}\sffamily\fontsize{22.33}{25.31}\selectfont Epona}}}
\put(12,258){\makebox(0,0)[tl]{\colorbox{black!75}{\color[HTML]{FFD580}\sffamily\fontsize{22.33}{25.31}\selectfont UniFuture}}}
\put(470,1381){\makebox(0,0)[tr]{\colorbox{black!75}{\color{white}\sffamily\fontsize{21.03}{23.52}\selectfont Frame 0}}}
\put(950,1381){\makebox(0,0)[tr]{\colorbox{black!75}{\color{white}\sffamily\fontsize{21.03}{23.52}\selectfont 1 s}}}
\put(1430,1381){\makebox(0,0)[tr]{\colorbox{black!75}{\color{white}\sffamily\fontsize{21.03}{23.52}\selectfont 2 s}}}
\put(1910,1381){\makebox(0,0)[tr]{\colorbox{black!75}{\color{white}\sffamily\fontsize{21.03}{23.52}\selectfont 3 s}}}
\put(2390,1381){\makebox(0,0)[tr]{\colorbox{black!75}{\color{white}\sffamily\fontsize{21.03}{23.52}\selectfont 4.5 s}}}
\end{picture}%
}%
\endgroup%

%% file: figures/qualitative/layout_pai_row_labels.tex
\begingroup%
\ifdefined\pdfimageresolution\pdfimageresolution=72\fi%
\setlength{\unitlength}{1bp}%
\setlength{\fboxsep}{6.65bp}%
\resizebox{\textwidth}{!}{%
\begin{picture}(3224,1089)
\put(0,0){\includegraphics[width=3224bp,trim={158bp 19bp 0bp 0bp},clip]{figures/qualitative/lidar-rgb_PAI.jpg}}
\put(16,1073){\makebox(0,0)[tl]{\colorbox{black!75}{\color[HTML]{FFD580}\sffamily\fontsize{30}{34}\selectfont RGB}}}
\put(16,719){\makebox(0,0)[tl]{\colorbox{black!75}{\color[HTML]{FFD580}\sffamily\fontsize{30}{34}\selectfont LiDAR}}}
\put(16,16){\makebox(0,0)[bl]{\colorbox{black!75}{\color[HTML]{FFD580}\sffamily\fontsize{30}{34}\selectfont\shortstack[l]{LiDAR RGB-coloured\\accumulated}}}}
\put(584,1088){\makebox(0,0)[tr]{\colorbox{black!75}{\color{white}\sffamily\fontsize{28.25}{31.6}\selectfont Frame 0}}}
\put(1241,1088){\makebox(0,0)[tr]{\colorbox{black!75}{\color{white}\sffamily\fontsize{28.25}{31.6}\selectfont 1 s}}}
\put(1898,1088){\makebox(0,0)[tr]{\colorbox{black!75}{\color{white}\sffamily\fontsize{28.25}{31.6}\selectfont 2 s}}}
\put(2554,1088){\makebox(0,0)[tr]{\colorbox{black!75}{\color{white}\sffamily\fontsize{28.25}{31.6}\selectfont 3 s}}}
\put(3211,1088){\makebox(0,0)[tr]{\colorbox{black!75}{\color{white}\sffamily\fontsize{28.25}{31.6}\selectfont 4 s}}}
\end{picture}%
}%
\endgroup%

%% file: figures/qualitative/layout_wan_row_labels.tex
\begingroup%
\ifdefined\pdfimageresolution\pdfimageresolution=72\fi%
\setlength{\unitlength}{1bp}%
\setlength{\fboxsep}{6.65bp}%
\resizebox{\textwidth}{!}{%
\begin{picture}(3224,1089)
\put(0,0){\includegraphics[width=3224bp,trim={158bp 19bp 0bp 0bp},clip]{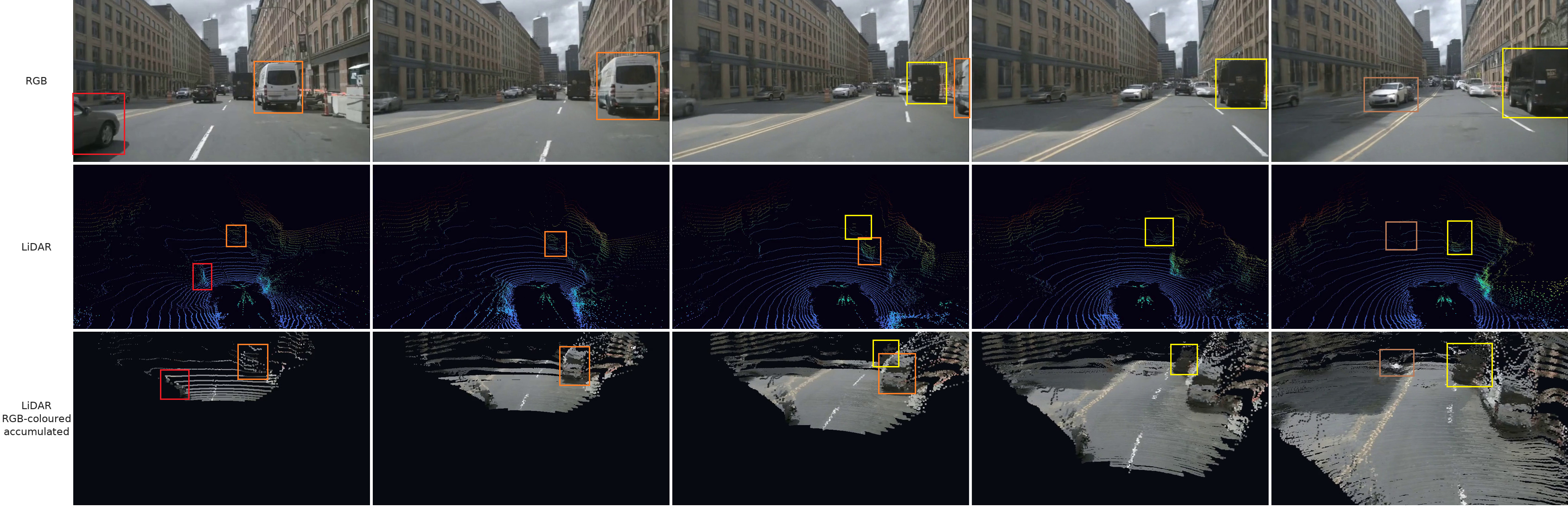}}
\put(16,1073){\makebox(0,0)[tl]{\colorbox{black!75}{\color[HTML]{FFD580}\sffamily\fontsize{30}{34}\selectfont RGB}}}
\put(16,719){\makebox(0,0)[tl]{\colorbox{black!75}{\color[HTML]{FFD580}\sffamily\fontsize{30}{34}\selectfont LiDAR}}}
\put(16,16){\makebox(0,0)[bl]{\colorbox{black!75}{\color[HTML]{FFD580}\sffamily\fontsize{30}{34}\selectfont\shortstack[l]{LiDAR RGB-coloured\\accumulated}}}}
\put(584,1088){\makebox(0,0)[tr]{\colorbox{black!75}{\color{white}\sffamily\fontsize{28.25}{31.6}\selectfont Frame 0}}}
\put(1241,1088){\makebox(0,0)[tr]{\colorbox{black!75}{\color{white}\sffamily\fontsize{28.25}{31.6}\selectfont 1 s}}}
\put(1898,1088){\makebox(0,0)[tr]{\colorbox{black!75}{\color{white}\sffamily\fontsize{28.25}{31.6}\selectfont 2 s}}}
\put(2554,1088){\makebox(0,0)[tr]{\colorbox{black!75}{\color{white}\sffamily\fontsize{28.25}{31.6}\selectfont 3 s}}}
\put(3211,1088){\makebox(0,0)[tr]{\colorbox{black!75}{\color{white}\sffamily\fontsize{28.25}{31.6}\selectfont 4 s}}}
\end{picture}%
}%
\endgroup%

%% file: figures/qualitative/layout_ltx_row_labels.tex
\begingroup%
\ifdefined\pdfimageresolution\pdfimageresolution=72\fi%
\setlength{\unitlength}{1bp}%
\setlength{\fboxsep}{6.65bp}%
\resizebox{\textwidth}{!}{%
\begin{picture}(3224,1089)
\put(0,0){\includegraphics[width=3224bp,trim={158bp 19bp 0bp 0bp},clip]{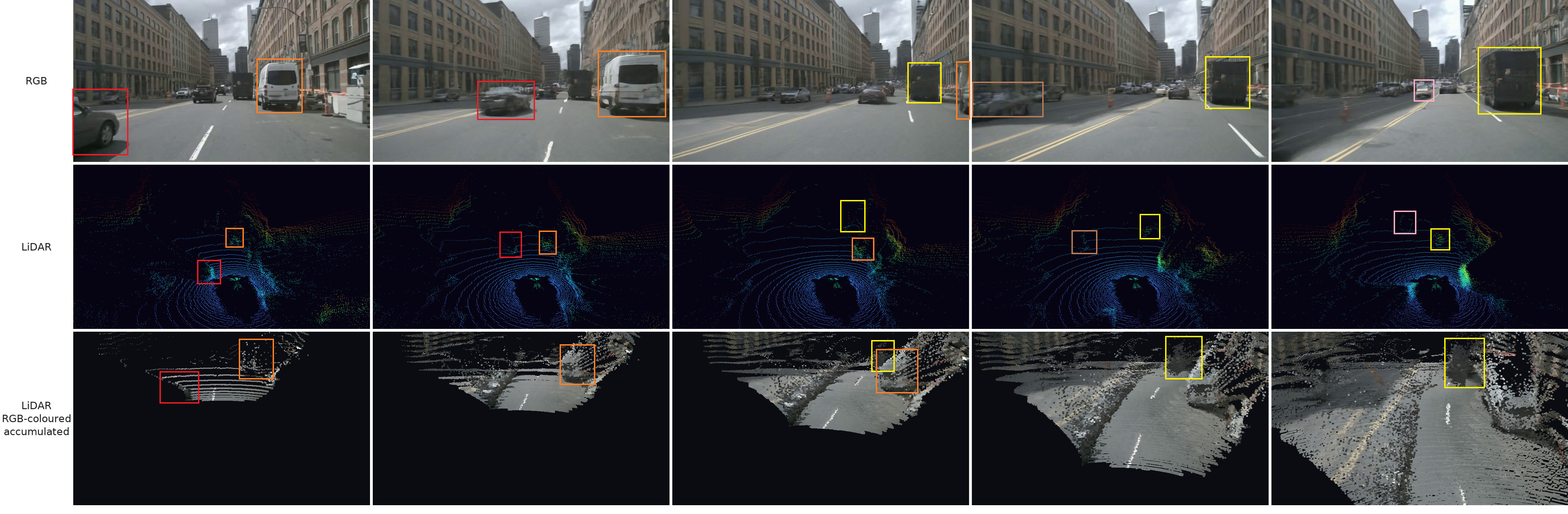}}
\put(16,1073){\makebox(0,0)[tl]{\colorbox{black!75}{\color[HTML]{FFD580}\sffamily\fontsize{30}{34}\selectfont RGB}}}
\put(16,719){\makebox(0,0)[tl]{\colorbox{black!75}{\color[HTML]{FFD580}\sffamily\fontsize{30}{34}\selectfont LiDAR}}}
\put(16,16){\makebox(0,0)[bl]{\colorbox{black!75}{\color[HTML]{FFD580}\sffamily\fontsize{30}{34}\selectfont\shortstack[l]{LiDAR RGB-coloured\\accumulated}}}}
\put(584,1088){\makebox(0,0)[tr]{\colorbox{black!75}{\color{white}\sffamily\fontsize{28.25}{31.6}\selectfont Frame 0}}}
\put(1241,1088){\makebox(0,0)[tr]{\colorbox{black!75}{\color{white}\sffamily\fontsize{28.25}{31.6}\selectfont 1 s}}}
\put(1898,1088){\makebox(0,0)[tr]{\colorbox{black!75}{\color{white}\sffamily\fontsize{28.25}{31.6}\selectfont 2 s}}}
\put(2554,1088){\makebox(0,0)[tr]{\colorbox{black!75}{\color{white}\sffamily\fontsize{28.25}{31.6}\selectfont 3 s}}}
\put(3211,1088){\makebox(0,0)[tr]{\colorbox{black!75}{\color{white}\sffamily\fontsize{28.25}{31.6}\selectfont 4 s}}}
\end{picture}%
}%
\endgroup%

%% file: figures/qualitative/PAI/layout_opendv.tex
\begingroup
\ifdefined\pdfimageresolution\pdfimageresolution=72\fi
\setlength{\unitlength}{1bp}
\setlength{\fboxsep}{6.65bp}
\resizebox{\textwidth}{!}{%
\begin{picture}(3224,1089)
\put(0,740){\includegraphics[width=640bp,trim={230bp 820bp 2600bp 124bp},clip]{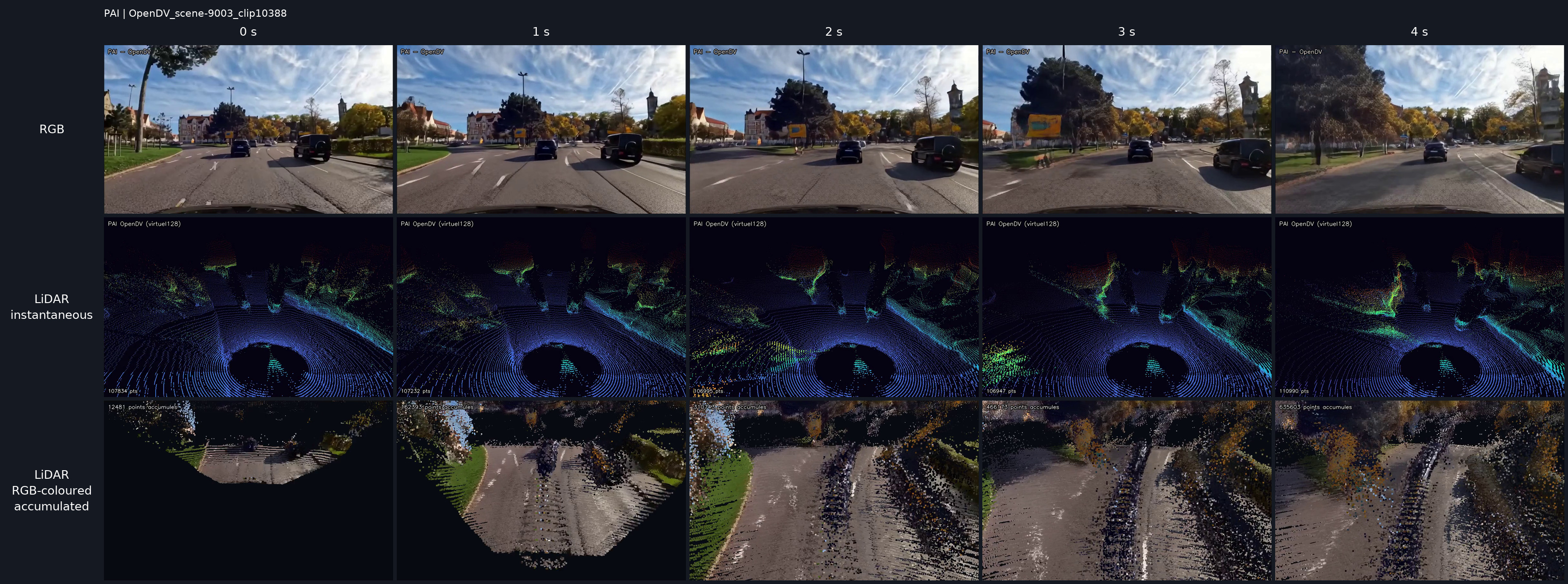}}
\put(646,740){\includegraphics[width=640bp,trim={878bp 820bp 1952bp 124bp},clip]{figures/qualitative/PAI/OpenDV_scene-9003_clip10388_rgb_lidar_time_grid.jpg}}
\put(1292,740){\includegraphics[width=640bp,trim={1526bp 820bp 1304bp 124bp},clip]{figures/qualitative/PAI/OpenDV_scene-9003_clip10388_rgb_lidar_time_grid.jpg}}
\put(1938,740){\includegraphics[width=640bp,trim={2174bp 820bp 656bp 124bp},clip]{figures/qualitative/PAI/OpenDV_scene-9003_clip10388_rgb_lidar_time_grid.jpg}}
\put(2584,740){\includegraphics[width=640bp,trim={2822bp 820bp 8bp 124bp},clip]{figures/qualitative/PAI/OpenDV_scene-9003_clip10388_rgb_lidar_time_grid.jpg}}
\put(0,380){\includegraphics[width=640bp,trim={230bp 434bp 2600bp 505bp},clip]{figures/qualitative/PAI/OpenDV_scene-9003_clip10388_rgb_lidar_time_grid.jpg}}
\put(646,380){\includegraphics[width=640bp,trim={878bp 434bp 1952bp 505bp},clip]{figures/qualitative/PAI/OpenDV_scene-9003_clip10388_rgb_lidar_time_grid.jpg}}
\put(1292,380){\includegraphics[width=640bp,trim={1526bp 434bp 1304bp 505bp},clip]{figures/qualitative/PAI/OpenDV_scene-9003_clip10388_rgb_lidar_time_grid.jpg}}
\put(1938,380){\includegraphics[width=640bp,trim={2174bp 434bp 656bp 505bp},clip]{figures/qualitative/PAI/OpenDV_scene-9003_clip10388_rgb_lidar_time_grid.jpg}}
\put(2584,380){\includegraphics[width=640bp,trim={2822bp 434bp 8bp 505bp},clip]{figures/qualitative/PAI/OpenDV_scene-9003_clip10388_rgb_lidar_time_grid.jpg}}
\put(0,0){\includegraphics[width=640bp,trim={230bp 8bp 2600bp 911bp},clip]{figures/qualitative/PAI/OpenDV_scene-9003_clip10388_rgb_lidar_time_grid.jpg}}
\put(646,0){\includegraphics[width=640bp,trim={878bp 8bp 1952bp 911bp},clip]{figures/qualitative/PAI/OpenDV_scene-9003_clip10388_rgb_lidar_time_grid.jpg}}
\put(1292,0){\includegraphics[width=640bp,trim={1526bp 8bp 1304bp 911bp},clip]{figures/qualitative/PAI/OpenDV_scene-9003_clip10388_rgb_lidar_time_grid.jpg}}
\put(1938,0){\includegraphics[width=640bp,trim={2174bp 8bp 656bp 911bp},clip]{figures/qualitative/PAI/OpenDV_scene-9003_clip10388_rgb_lidar_time_grid.jpg}}
\put(2584,0){\includegraphics[width=640bp,trim={2822bp 8bp 8bp 911bp},clip]{figures/qualitative/PAI/OpenDV_scene-9003_clip10388_rgb_lidar_time_grid.jpg}}
\put(16,1073){\makebox(0,0)[tl]{\colorbox{black!75}{\color[HTML]{FFD580}\sffamily\fontsize{30}{34}\selectfont RGB}}}
\put(16,719){\makebox(0,0)[tl]{\colorbox{black!75}{\color[HTML]{FFD580}\sffamily\fontsize{30}{34}\selectfont LiDAR}}}
\put(16,16){\makebox(0,0)[bl]{\colorbox{black!75}{\color[HTML]{FFD580}\sffamily\fontsize{30}{34}\selectfont\shortstack[l]{LiDAR RGB-coloured\\accumulated}}}}
\put(624,1088){\makebox(0,0)[tr]{\colorbox{black!75}{\color{white}\sffamily\fontsize{28.25}{31.6}\selectfont Frame 0}}}
\put(1270,1088){\makebox(0,0)[tr]{\colorbox{black!75}{\color{white}\sffamily\fontsize{28.25}{31.6}\selectfont 1 s}}}
\put(1916,1088){\makebox(0,0)[tr]{\colorbox{black!75}{\color{white}\sffamily\fontsize{28.25}{31.6}\selectfont 2 s}}}
\put(2562,1088){\makebox(0,0)[tr]{\colorbox{black!75}{\color{white}\sffamily\fontsize{28.25}{31.6}\selectfont 3 s}}}
\put(3208,1088){\makebox(0,0)[tr]{\colorbox{black!75}{\color{white}\sffamily\fontsize{28.25}{31.6}\selectfont 4 s}}}
\end{picture}%
}
\endgroup

%% file: figures/qualitative/PAI/layout_waymo.tex
\begingroup
\ifdefined\pdfimageresolution\pdfimageresolution=72\fi
\setlength{\unitlength}{1bp}
\setlength{\fboxsep}{6.65bp}
\resizebox{\textwidth}{!}{%
\begin{picture}(3224,1089)
\put(0,740){\includegraphics[width=640bp,trim={230bp 820bp 2600bp 124bp},clip]{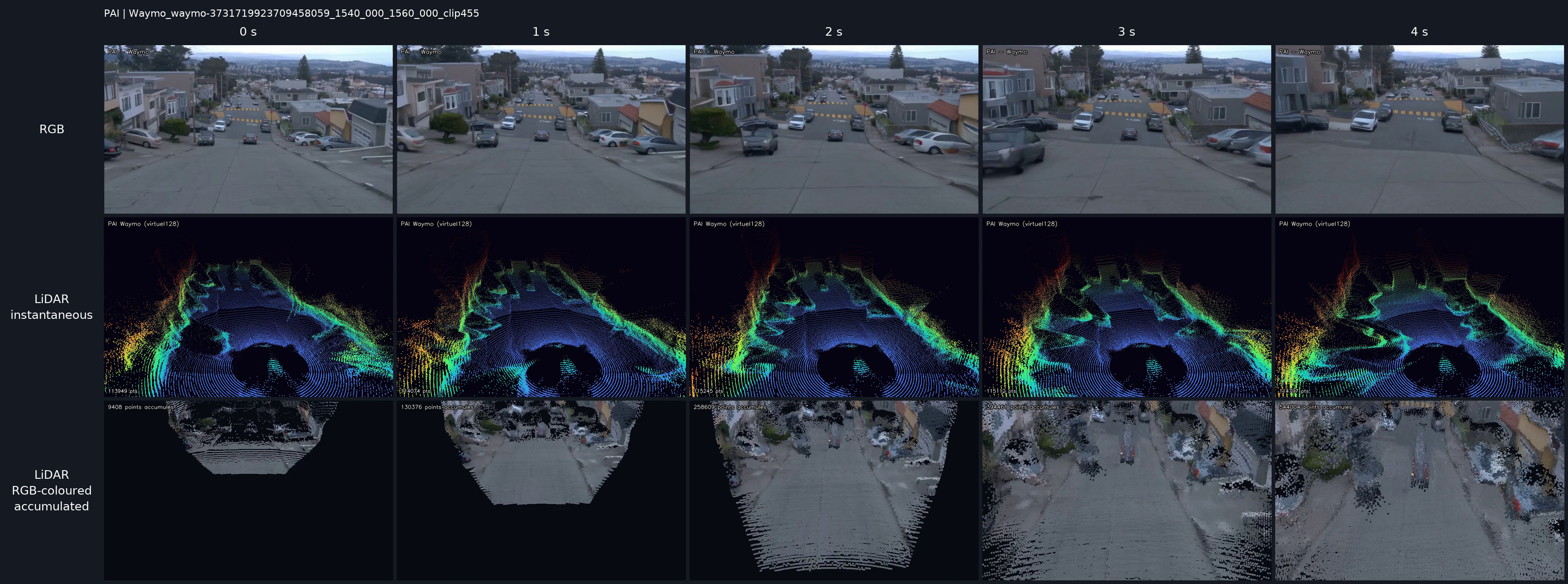}}
\put(646,740){\includegraphics[width=640bp,trim={878bp 820bp 1952bp 124bp},clip]{figures/qualitative/PAI/Waymo_waymo-3731719923709458059_1540_000_1560_000_clip455_rgb_lidar_time_grid.jpg}}
\put(1292,740){\includegraphics[width=640bp,trim={1526bp 820bp 1304bp 124bp},clip]{figures/qualitative/PAI/Waymo_waymo-3731719923709458059_1540_000_1560_000_clip455_rgb_lidar_time_grid.jpg}}
\put(1938,740){\includegraphics[width=640bp,trim={2174bp 820bp 656bp 124bp},clip]{figures/qualitative/PAI/Waymo_waymo-3731719923709458059_1540_000_1560_000_clip455_rgb_lidar_time_grid.jpg}}
\put(2584,740){\includegraphics[width=640bp,trim={2822bp 820bp 8bp 124bp},clip]{figures/qualitative/PAI/Waymo_waymo-3731719923709458059_1540_000_1560_000_clip455_rgb_lidar_time_grid.jpg}}
\put(0,380){\includegraphics[width=640bp,trim={230bp 434bp 2600bp 505bp},clip]{figures/qualitative/PAI/Waymo_waymo-3731719923709458059_1540_000_1560_000_clip455_rgb_lidar_time_grid.jpg}}
\put(646,380){\includegraphics[width=640bp,trim={878bp 434bp 1952bp 505bp},clip]{figures/qualitative/PAI/Waymo_waymo-3731719923709458059_1540_000_1560_000_clip455_rgb_lidar_time_grid.jpg}}
\put(1292,380){\includegraphics[width=640bp,trim={1526bp 434bp 1304bp 505bp},clip]{figures/qualitative/PAI/Waymo_waymo-3731719923709458059_1540_000_1560_000_clip455_rgb_lidar_time_grid.jpg}}
\put(1938,380){\includegraphics[width=640bp,trim={2174bp 434bp 656bp 505bp},clip]{figures/qualitative/PAI/Waymo_waymo-3731719923709458059_1540_000_1560_000_clip455_rgb_lidar_time_grid.jpg}}
\put(2584,380){\includegraphics[width=640bp,trim={2822bp 434bp 8bp 505bp},clip]{figures/qualitative/PAI/Waymo_waymo-3731719923709458059_1540_000_1560_000_clip455_rgb_lidar_time_grid.jpg}}
\put(0,0){\includegraphics[width=640bp,trim={230bp 8bp 2600bp 911bp},clip]{figures/qualitative/PAI/Waymo_waymo-3731719923709458059_1540_000_1560_000_clip455_rgb_lidar_time_grid.jpg}}
\put(646,0){\includegraphics[width=640bp,trim={878bp 8bp 1952bp 911bp},clip]{figures/qualitative/PAI/Waymo_waymo-3731719923709458059_1540_000_1560_000_clip455_rgb_lidar_time_grid.jpg}}
\put(1292,0){\includegraphics[width=640bp,trim={1526bp 8bp 1304bp 911bp},clip]{figures/qualitative/PAI/Waymo_waymo-3731719923709458059_1540_000_1560_000_clip455_rgb_lidar_time_grid.jpg}}
\put(1938,0){\includegraphics[width=640bp,trim={2174bp 8bp 656bp 911bp},clip]{figures/qualitative/PAI/Waymo_waymo-3731719923709458059_1540_000_1560_000_clip455_rgb_lidar_time_grid.jpg}}
\put(2584,0){\includegraphics[width=640bp,trim={2822bp 8bp 8bp 911bp},clip]{figures/qualitative/PAI/Waymo_waymo-3731719923709458059_1540_000_1560_000_clip455_rgb_lidar_time_grid.jpg}}
\put(16,1073){\makebox(0,0)[tl]{\colorbox{black!75}{\color[HTML]{FFD580}\sffamily\fontsize{30}{34}\selectfont RGB}}}
\put(16,719){\makebox(0,0)[tl]{\colorbox{black!75}{\color[HTML]{FFD580}\sffamily\fontsize{30}{34}\selectfont LiDAR}}}
\put(16,16){\makebox(0,0)[bl]{\colorbox{black!75}{\color[HTML]{FFD580}\sffamily\fontsize{30}{34}\selectfont\shortstack[l]{LiDAR RGB-coloured\\accumulated}}}}
\put(624,1088){\makebox(0,0)[tr]{\colorbox{black!75}{\color{white}\sffamily\fontsize{28.25}{31.6}\selectfont Frame 0}}}
\put(1270,1088){\makebox(0,0)[tr]{\colorbox{black!75}{\color{white}\sffamily\fontsize{28.25}{31.6}\selectfont 1 s}}}
\put(1916,1088){\makebox(0,0)[tr]{\colorbox{black!75}{\color{white}\sffamily\fontsize{28.25}{31.6}\selectfont 2 s}}}
\put(2562,1088){\makebox(0,0)[tr]{\colorbox{black!75}{\color{white}\sffamily\fontsize{28.25}{31.6}\selectfont 3 s}}}
\put(3208,1088){\makebox(0,0)[tr]{\colorbox{black!75}{\color{white}\sffamily\fontsize{28.25}{31.6}\selectfont 4 s}}}
\end{picture}%
}
\endgroup

%% file: figures/qualitative/PAI/layout_ncore.tex
\begingroup
\ifdefined\pdfimageresolution\pdfimageresolution=72\fi
\setlength{\unitlength}{1bp}
\setlength{\fboxsep}{6.65bp}
\resizebox{\textwidth}{!}{%
\begin{picture}(3224,1089)
\put(0,740){\includegraphics[width=640bp,trim={230bp 820bp 2600bp 124bp},clip]{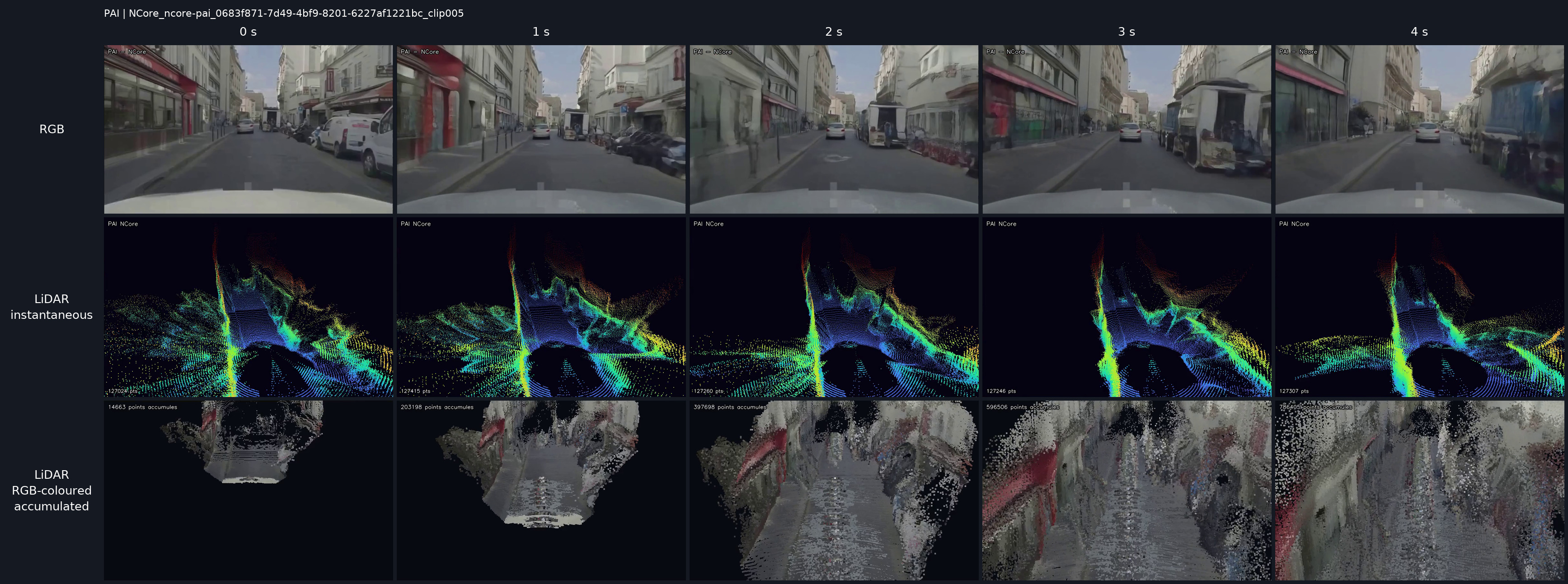}}
\put(646,740){\includegraphics[width=640bp,trim={878bp 820bp 1952bp 124bp},clip]{figures/qualitative/PAI/NCore_ncore-pai_0683f871-7d49-4bf9-8201-6227af1221bc_clip005_rgb_lidar_time_grid.jpg}}
\put(1292,740){\includegraphics[width=640bp,trim={1526bp 820bp 1304bp 124bp},clip]{figures/qualitative/PAI/NCore_ncore-pai_0683f871-7d49-4bf9-8201-6227af1221bc_clip005_rgb_lidar_time_grid.jpg}}
\put(1938,740){\includegraphics[width=640bp,trim={2174bp 820bp 656bp 124bp},clip]{figures/qualitative/PAI/NCore_ncore-pai_0683f871-7d49-4bf9-8201-6227af1221bc_clip005_rgb_lidar_time_grid.jpg}}
\put(2584,740){\includegraphics[width=640bp,trim={2822bp 820bp 8bp 124bp},clip]{figures/qualitative/PAI/NCore_ncore-pai_0683f871-7d49-4bf9-8201-6227af1221bc_clip005_rgb_lidar_time_grid.jpg}}
\put(0,380){\includegraphics[width=640bp,trim={230bp 434bp 2600bp 505bp},clip]{figures/qualitative/PAI/NCore_ncore-pai_0683f871-7d49-4bf9-8201-6227af1221bc_clip005_rgb_lidar_time_grid.jpg}}
\put(646,380){\includegraphics[width=640bp,trim={878bp 434bp 1952bp 505bp},clip]{figures/qualitative/PAI/NCore_ncore-pai_0683f871-7d49-4bf9-8201-6227af1221bc_clip005_rgb_lidar_time_grid.jpg}}
\put(1292,380){\includegraphics[width=640bp,trim={1526bp 434bp 1304bp 505bp},clip]{figures/qualitative/PAI/NCore_ncore-pai_0683f871-7d49-4bf9-8201-6227af1221bc_clip005_rgb_lidar_time_grid.jpg}}
\put(1938,380){\includegraphics[width=640bp,trim={2174bp 434bp 656bp 505bp},clip]{figures/qualitative/PAI/NCore_ncore-pai_0683f871-7d49-4bf9-8201-6227af1221bc_clip005_rgb_lidar_time_grid.jpg}}
\put(2584,380){\includegraphics[width=640bp,trim={2822bp 434bp 8bp 505bp},clip]{figures/qualitative/PAI/NCore_ncore-pai_0683f871-7d49-4bf9-8201-6227af1221bc_clip005_rgb_lidar_time_grid.jpg}}
\put(0,0){\includegraphics[width=640bp,trim={230bp 8bp 2600bp 911bp},clip]{figures/qualitative/PAI/NCore_ncore-pai_0683f871-7d49-4bf9-8201-6227af1221bc_clip005_rgb_lidar_time_grid.jpg}}
\put(646,0){\includegraphics[width=640bp,trim={878bp 8bp 1952bp 911bp},clip]{figures/qualitative/PAI/NCore_ncore-pai_0683f871-7d49-4bf9-8201-6227af1221bc_clip005_rgb_lidar_time_grid.jpg}}
\put(1292,0){\includegraphics[width=640bp,trim={1526bp 8bp 1304bp 911bp},clip]{figures/qualitative/PAI/NCore_ncore-pai_0683f871-7d49-4bf9-8201-6227af1221bc_clip005_rgb_lidar_time_grid.jpg}}
\put(1938,0){\includegraphics[width=640bp,trim={2174bp 8bp 656bp 911bp},clip]{figures/qualitative/PAI/NCore_ncore-pai_0683f871-7d49-4bf9-8201-6227af1221bc_clip005_rgb_lidar_time_grid.jpg}}
\put(2584,0){\includegraphics[width=640bp,trim={2822bp 8bp 8bp 911bp},clip]{figures/qualitative/PAI/NCore_ncore-pai_0683f871-7d49-4bf9-8201-6227af1221bc_clip005_rgb_lidar_time_grid.jpg}}
\put(16,1073){\makebox(0,0)[tl]{\colorbox{black!75}{\color[HTML]{FFD580}\sffamily\fontsize{30}{34}\selectfont RGB}}}
\put(16,719){\makebox(0,0)[tl]{\colorbox{black!75}{\color[HTML]{FFD580}\sffamily\fontsize{30}{34}\selectfont LiDAR}}}
\put(16,16){\makebox(0,0)[bl]{\colorbox{black!75}{\color[HTML]{FFD580}\sffamily\fontsize{30}{34}\selectfont\shortstack[l]{LiDAR RGB-coloured\\accumulated}}}}
\put(624,1088){\makebox(0,0)[tr]{\colorbox{black!75}{\color{white}\sffamily\fontsize{28.25}{31.6}\selectfont Frame 0}}}
\put(1270,1088){\makebox(0,0)[tr]{\colorbox{black!75}{\color{white}\sffamily\fontsize{28.25}{31.6}\selectfont 1 s}}}
\put(1916,1088){\makebox(0,0)[tr]{\colorbox{black!75}{\color{white}\sffamily\fontsize{28.25}{31.6}\selectfont 2 s}}}
\put(2562,1088){\makebox(0,0)[tr]{\colorbox{black!75}{\color{white}\sffamily\fontsize{28.25}{31.6}\selectfont 3 s}}}
\put(3208,1088){\makebox(0,0)[tr]{\colorbox{black!75}{\color{white}\sffamily\fontsize{28.25}{31.6}\selectfont 4 s}}}
\end{picture}%
}
\endgroup

%% file: figures/qualitative/custom_wan/layout_test1.tex
\begingroup%
\ifdefined\pdfimageresolution\pdfimageresolution=72\fi%
\setlength{\unitlength}{1bp}%
\setlength{\fboxsep}{9.59bp}%
\resizebox{\textwidth}{!}{%
\begin{picture}(4648,1360)
\put(0,0){\includegraphics[width=4648bp]{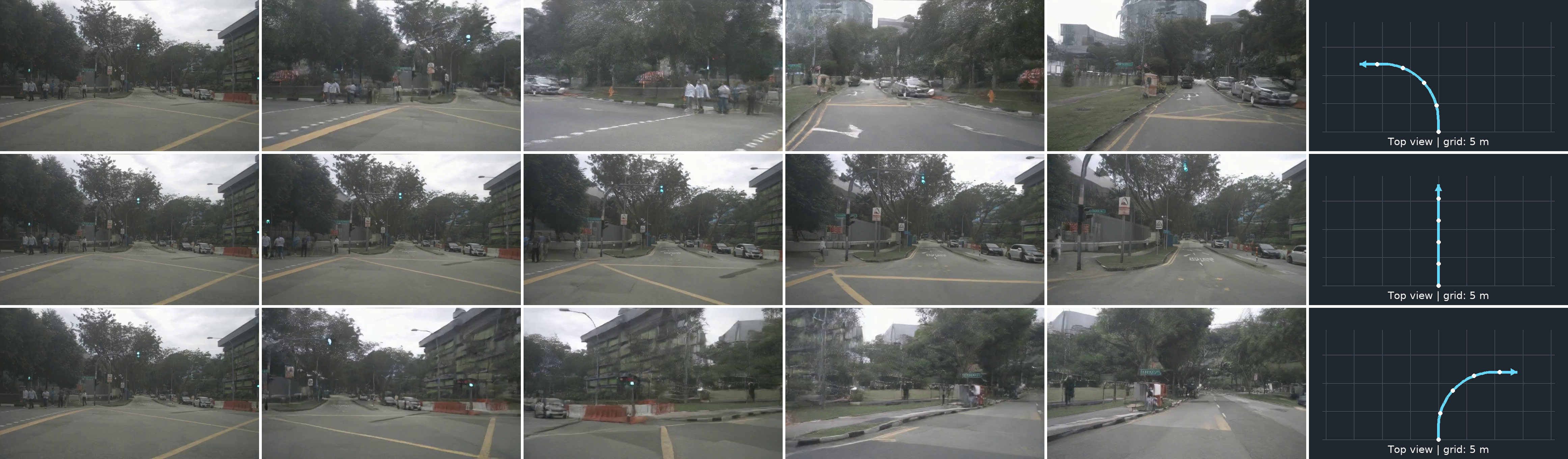}}
\put(23.07,1336.93){\makebox(0,0)[tl]{\colorbox{black!75}{\color[HTML]{FFD580}\sffamily\fontsize{43.25}{49.02}\selectfont Left}}}
\put(23.07,880.93){\makebox(0,0)[tl]{\colorbox{black!75}{\color[HTML]{FFD580}\sffamily\fontsize{43.25}{49.02}\selectfont Straight}}}
\put(23.07,424.93){\makebox(0,0)[tl]{\colorbox{black!75}{\color[HTML]{FFD580}\sffamily\fontsize{43.25}{49.02}\selectfont Right}}}
\put(749.26,1359.00){\makebox(0,0)[tr]{\colorbox{black!75}{\color{white}\sffamily\fontsize{40.73}{45.56}\selectfont Frame 0}}}
\put(1525.26,1359.00){\makebox(0,0)[tr]{\colorbox{black!75}{\color{white}\sffamily\fontsize{40.73}{45.56}\selectfont 1 s}}}
\put(2301.26,1359.00){\makebox(0,0)[tr]{\colorbox{black!75}{\color{white}\sffamily\fontsize{40.73}{45.56}\selectfont 2 s}}}
\put(3077.26,1359.00){\makebox(0,0)[tr]{\colorbox{black!75}{\color{white}\sffamily\fontsize{40.73}{45.56}\selectfont 3 s}}}
\put(3853.26,1359.00){\makebox(0,0)[tr]{\colorbox{black!75}{\color{white}\sffamily\fontsize{40.73}{45.56}\selectfont 4 s}}}
\put(4629.26,1359.00){\makebox(0,0)[tr]{\colorbox{black!75}{\color{white}\sffamily\fontsize{40.73}{45.56}\selectfont Requested trajectory}}}
\end{picture}%
}%
\endgroup%

%% file: figures/qualitative/custom_wan/layout_test2.tex
\begingroup%
\ifdefined\pdfimageresolution\pdfimageresolution=72\fi%
\setlength{\unitlength}{1bp}%
\setlength{\fboxsep}{9.59bp}%
\resizebox{\textwidth}{!}{%
\begin{picture}(4648,1360)
\put(0,0){\includegraphics[width=4648bp]{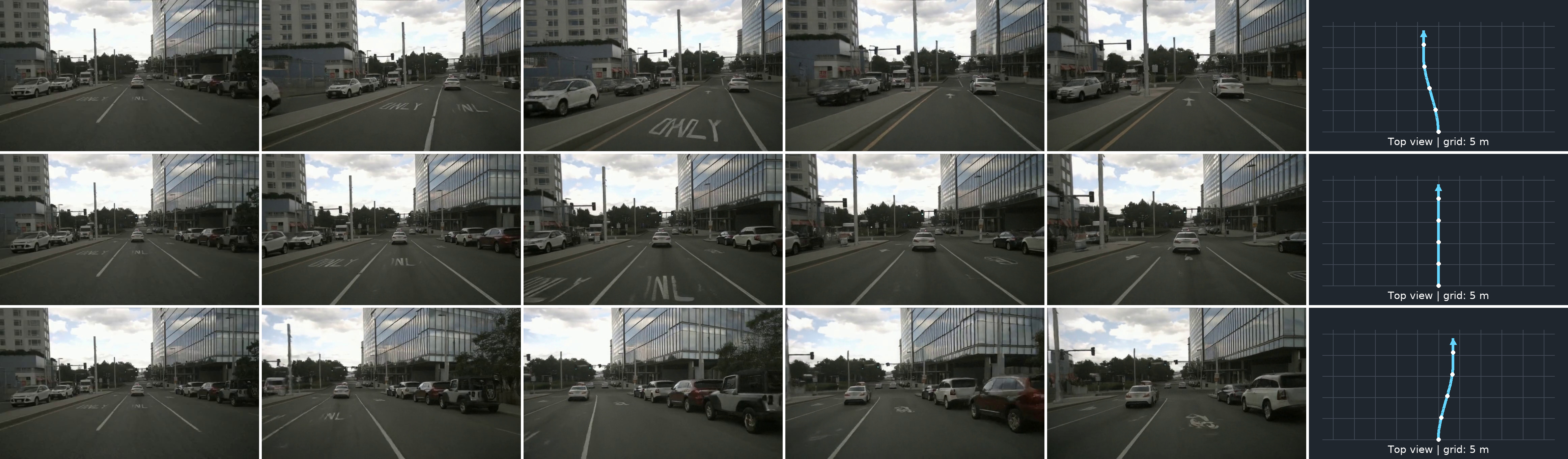}}
\put(23.07,1336.93){\makebox(0,0)[tl]{\colorbox{black!75}{\color[HTML]{FFD580}\sffamily\fontsize{43.25}{49.02}\selectfont Left}}}
\put(23.07,880.93){\makebox(0,0)[tl]{\colorbox{black!75}{\color[HTML]{FFD580}\sffamily\fontsize{43.25}{49.02}\selectfont Straight}}}
\put(23.07,424.93){\makebox(0,0)[tl]{\colorbox{black!75}{\color[HTML]{FFD580}\sffamily\fontsize{43.25}{49.02}\selectfont Right}}}
\put(749.26,1359.00){\makebox(0,0)[tr]{\colorbox{black!75}{\color{white}\sffamily\fontsize{40.73}{45.56}\selectfont Frame 0}}}
\put(1525.26,1359.00){\makebox(0,0)[tr]{\colorbox{black!75}{\color{white}\sffamily\fontsize{40.73}{45.56}\selectfont 1 s}}}
\put(2301.26,1359.00){\makebox(0,0)[tr]{\colorbox{black!75}{\color{white}\sffamily\fontsize{40.73}{45.56}\selectfont 2 s}}}
\put(3077.26,1359.00){\makebox(0,0)[tr]{\colorbox{black!75}{\color{white}\sffamily\fontsize{40.73}{45.56}\selectfont 3 s}}}
\put(3853.26,1359.00){\makebox(0,0)[tr]{\colorbox{black!75}{\color{white}\sffamily\fontsize{40.73}{45.56}\selectfont 4 s}}}
\put(4629.26,1359.00){\makebox(0,0)[tr]{\colorbox{black!75}{\color{white}\sffamily\fontsize{40.73}{45.56}\selectfont Requested trajectory}}}
\end{picture}%
}%
\endgroup%

%% file: figures/qualitative/multiview/layout.tex
\begingroup%
\ifdefined\pdfimageresolution\pdfimageresolution=72\fi%
\setlength{\unitlength}{1bp}%
\setlength{\fboxsep}{9.59bp}%
\newcommand{\multiviewrowlabel}[2]{%
  \put(23.07,#1){\makebox(0,0)[tl]{\colorbox{black!75}{\color[HTML]{FFD580}\sffamily\fontsize{43.25}{49.02}\selectfont #2}}}%
}%
\newcommand{\multiviewcolumnlabel}[2]{%
  \put(#1,1815){\makebox(0,0)[tr]{\colorbox{black!75}{\color{white}\sffamily\fontsize{40.73}{45.56}\selectfont #2}}}%
}%
\newcommand{\multiviewpanel}[1]{%
  \resizebox{\textwidth}{!}{%
    \begin{picture}(4648,1816)
      \put(0,0){\includegraphics[width=4648bp]{figures/qualitative/multiview/#1.jpg}}
      \multiviewrowlabel{1792.93}{Frame 0}
      \multiviewrowlabel{1336.93}{1 s}
      \multiviewrowlabel{880.93}{3 s}
      \multiviewrowlabel{424.93}{4 s}
      \multiviewcolumnlabel{749.26}{Back left}
      \multiviewcolumnlabel{1525.26}{Front left}
      \multiviewcolumnlabel{2301.26}{Front}
      \multiviewcolumnlabel{3077.26}{Front right}
      \multiviewcolumnlabel{3853.26}{Back right}
      \multiviewcolumnlabel{4629.26}{Back}
    \end{picture}%
  }%
}%
\multiviewpanel{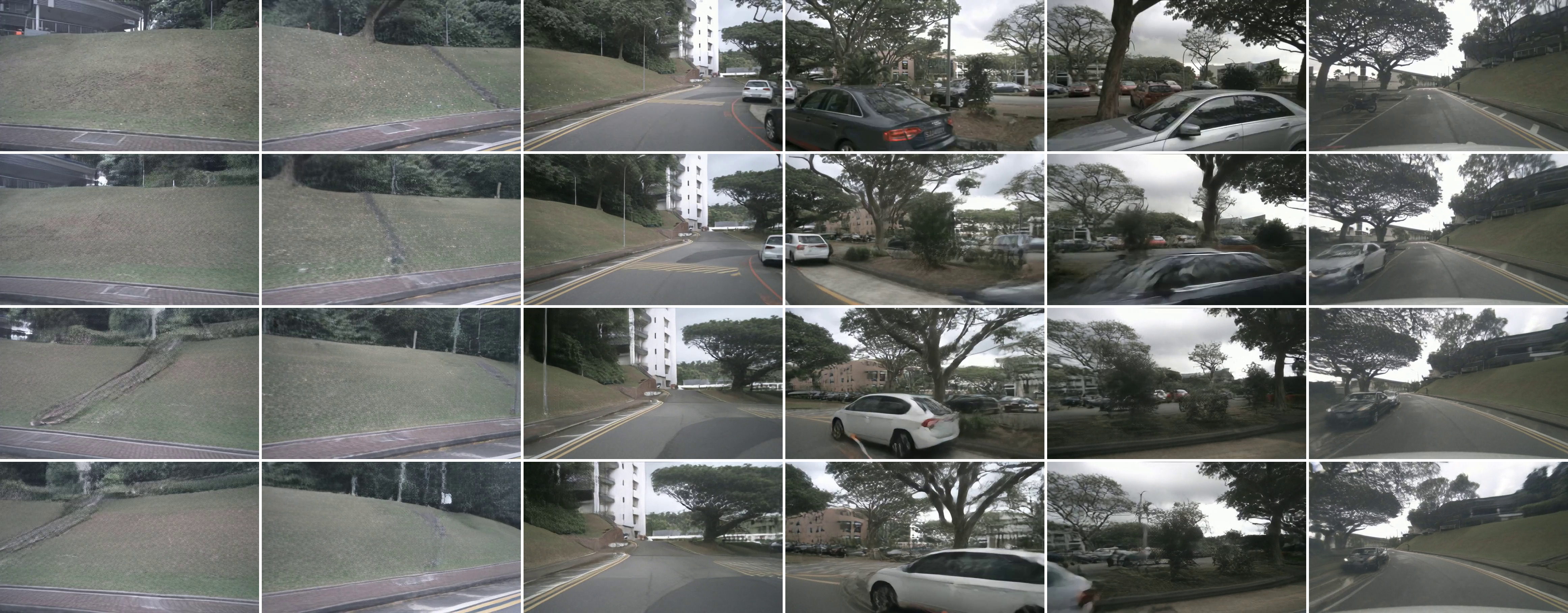}\par
{\small (a)}\par\smallskip
\multiviewpanel{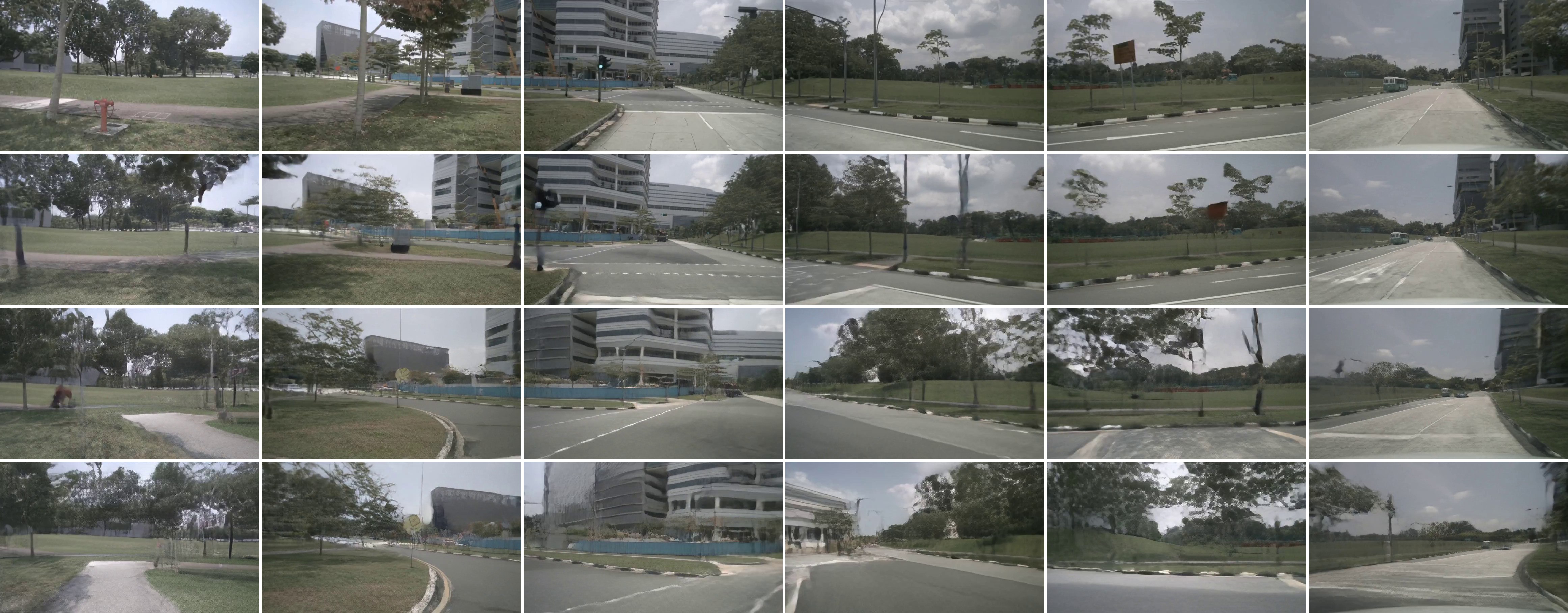}\par
{\small (b)}\par
\endgroup%